%% file: main.tex
\documentclass[11pt]{article}
\usepackage[T1]{fontenc}
\usepackage{lmodern}
\usepackage[margin=1in]{geometry}
\usepackage{microtype}
\usepackage{graphicx}
\usepackage{booktabs}
\usepackage{enumitem}
\usepackage{amsmath,amssymb,amsthm}
\usepackage[round]{natbib}
\usepackage{xcolor}
\usepackage{hyperref}
\definecolor{linkblue}{rgb}{0,0.08,0.45}
\hypersetup{colorlinks=true,linkcolor=linkblue,citecolor=linkblue,urlcolor=linkblue,
  pdfauthor={Yuxin Zhang},
  pdftitle={Interpolation and Separability Thresholds of Bradley--Terry Regression on Comparison Graphs}}
\graphicspath{{figures/}}
\newtheorem{theorem}{Theorem}
\newtheorem{proposition}[theorem]{Proposition}
\newtheorem{corollary}[theorem]{Corollary}
\newtheorem{lemma}[theorem]{Lemma}
\theoremstyle{definition}
\newtheorem{definition}{Definition}[section]
\theoremstyle{plain}
\newtheorem*{restated}{\restatedname}
\newcommand{\restatedname}{}
\newenvironment{restate}[1]{\renewcommand{\restatedname}{#1 (restated)}\begin{restated}}{\end{restated}}
\newcommand{\R}{\mathbb R}
\newcommand{\E}{\mathbb E}
\newcommand{\col}{\operatorname{col}}
\newcommand{\tr}{\operatorname{tr}}
\newcommand{\rank}{\operatorname{rank}}
\newcommand{\diag}{\operatorname{diag}}
\newcommand{\norm}[1]{\lVert#1\rVert}
\newcommand{\wh}{\hat w}
\newcommand{\ind}{\mathbf 1}

\title{Interpolation and Separability Thresholds\\ of Bradley--Terry Regression on Comparison Graphs}
\author{Yuxin Zhang\\ \texttt{zyx0030412@gmail.com}}
\date{}

\begin{document}
\maketitle

\input{body}

\bibliographystyle{plainnat}
\bibliography{references}

\clearpage
\appendix
\input{app_soft}
\input{app_cone}
\input{app_teacher}
\input{app_motif}
\input{app_ridge}
\input{app_benchmark}
\input{app_votes}
\input{app_mtbench}
\input{app_human}
\input{app_related}

\end{document}

%% file: body.tex
\begin{abstract}
Bradley--Terry heads on fixed features are fitted to pairwise comparisons in ranking and in reward modeling. For linear models, classical theory predicts two thresholds: the test error of the unregularized fit peaks when the number of parameters reaches the number of samples, and the logistic maximum-likelihood estimate ceases to exist beyond a critical ratio of parameters to samples. For comparison data, the number of samples is unclear. We represent a comparison dataset as a graph, with the items as nodes and the comparisons as edges, and find that the sample size depends on the labels. A comparison reveals only the difference of two scores, and differences add along paths, so the number of independent differences is the rank of this graph. With soft labels this rank is the sample size: for Gaussian features, we prove that the expected test loss diverges exactly when the number of parameters equals this rank, unless the preferences cancel around cycles, and on frozen language-model features the rank located all 72 loss peaks. With hard labels, no count plays this role: the threshold depends on how the votes are oriented, and graphs with equal counts and rank can have different thresholds. We give its exact distribution and prove a phase transition for repeated motifs that extends the threshold of Cand\`es and Sur to shared items.
\end{abstract}

\smallskip\noindent Code and results: \url{https://github.com/zyx0030412-commits/comparison-graph-thresholds}

\begin{figure*}[t]
\centering
\includegraphics[width=.84\linewidth]{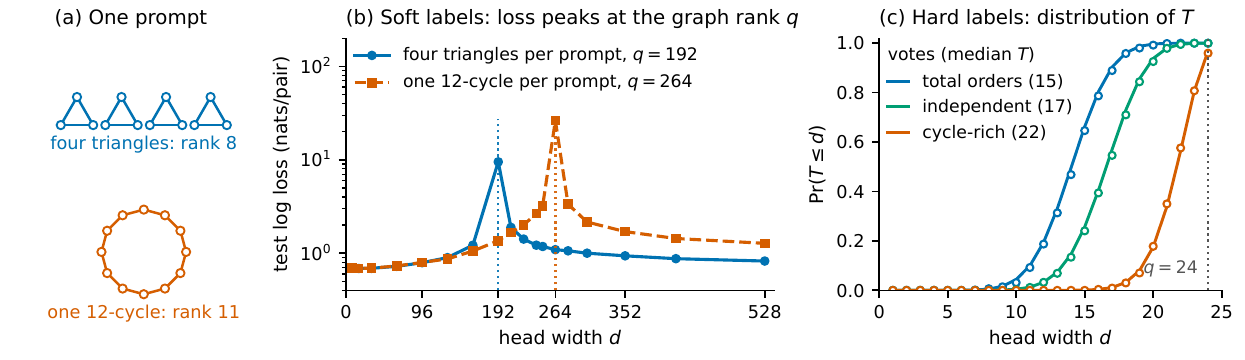}
\caption{\textbf{At equal counts, the arrangement of the comparisons and the orientation of the votes set the thresholds.} (a) The twelve comparisons of one prompt, as four triangles (rank 8) or one twelve-cycle (rank 11). (b) Soft labels: unregularized linear heads on frozen Qwen2.5-0.5B features, trained on 24 such prompts. The test loss peaks at the graph rank $q$ of each design (dotted lines). (c) Hard labels: twelve triangles with Gaussian features ($q=24$). The graph and the probability of each vote are fixed, and only the probability $\rho\in\{0,\tfrac14,\tfrac34\}$ that a triangle is cyclic changes; the separability width $T$ grows with $\rho$. Lines show the exact distribution of $T$ from Theorem~\ref{thm:hard}, and circles the frequencies observed over 769 designs.}
\label{fig:primary}
\end{figure*}

\section{Introduction}\label{sec:intro}
Pairwise comparisons are the basic data of ranking and of reward modeling. In the statistics of paired comparisons, the Bradley--Terry score of an item is often modeled as a linear function of its covariates \citep{bradley1952paired,kosmidis2021jeffreys,fan2024care}. In the alignment of language models, reward models are trained on comparisons of responses \citep{christiano2017deep,ouyang2022training}, and many of them are linear Bradley--Terry heads on fixed representations: linear probes, reward heads on frozen embeddings, and personal heads on a shared basis \citep{zhu2023principled,shen2025active,poddar2024vpl}.

For linear models, two thresholds are well understood, and both are stated in terms of the number of samples. Without regularization, the test error peaks at the interpolation threshold, where the number of parameters reaches the number of samples \citep{belkin2020two,nakkiran2020deep,hastie2022surprises}. With hard labels, the logistic maximum-likelihood estimate exists only while the ratio of parameters to samples stays below a sharp threshold \citep{candes2020phase}. In comparison data, a prompt usually has several candidate responses, and the same response appears in several comparisons \citep{cui2024ultrafeedback,miranda2025hybrid,kirk2024prism}, so neither the number of comparisons nor the number of responses is the right count. What, then, is the sample size of a comparison dataset? We represent a comparison dataset as a graph, with the items as nodes and the comparisons as edges, and find that the answer depends on the labels: with soft labels it is the rank of the graph, and with hard labels the threshold also depends on how the votes are oriented.

Consider two training sets with 288 comparisons on the same 288 responses, in which every response is compared with exactly two others. They differ only in how the comparisons are arranged: in the first set, the twelve responses of each prompt form four triangles, and in the second they form one cycle of length twelve (Figure~\ref{fig:primary}(a)). We fit unregularized linear heads of increasing width, that is, with an increasing number of parameters, to soft labels, which are targets strictly between 0 and 1, such as smoothed votes. The test loss peaks at width 192 for the first set and at width 264 for the second (Figure~\ref{fig:primary}(b)). The cycles account for the difference: a comparison reveals only the difference of two scores, and differences add along paths, so a comparison that closes a cycle adds no new difference. A triangle therefore provides three comparisons but two independent differences, and a twelve-cycle twelve comparisons but eleven. Over the 24 prompts this gives 192 and 264, the ranks of the two graphs.

When each comparison carries a hard label, such as a single vote, a second threshold appears. Beyond some width the maximum-likelihood estimate ceases to exist, because along some direction of the head no vote is fitted worse and some are fitted better, so the training loss keeps decreasing toward a value that no head attains. Whether such a direction exists depends on how the votes are oriented as well as on the graph. If the votes on a triangle form a directed cycle, scores that agree with all three votes must be equal, and no such direction exists. In Figure~\ref{fig:primary}(c) we keep the graph and the probability of each vote fixed and change only how often a triangle is cyclic, and the median width at which the estimate is lost moves from 15 to 22, a shift that no count can predict.

\paragraph{Why the thresholds matter.}
Both thresholds concern heads with few comparisons per parameter, such as minimum-norm probes and personal reward heads \citep{poddar2024vpl,bose2025lore}. Near the threshold the unregularized fit is unstable: in Figure~\ref{fig:primary}(b), the loss at the peak is 9.5 and 26 nats per pair, more than ten times the loss of the same heads at small widths. We find that a tuned ridge removes the losses at both thresholds. With any ridge, a head fitted to the comparisons varies in at most $q$ directions, so a target with more directions is never fully learned. On our benchmark, with precise labels, a twelve-cycle had a lower tuned loss than four triangles with the same numbers of pairs and items (\S\ref{sec:tunedrank}), and the rank is known before any label is collected.

\paragraph{Our approach.}
With soft labels, the logistic fit reduces to a linear system in coordinates attached to the comparison graph, with one equation per independent score difference, and random-matrix arguments apply at every finite width. With hard labels, the estimate fails to exist exactly when a random subspace meets a polyhedral cone determined by the directed graph of the votes, which we call the order cone.

Our contributions are as follows:

\begin{itemize}\setlength{\itemsep}{2pt}\setlength{\parskip}{0pt}
\item \textbf{An exact finite-sample law places the interpolation threshold at the graph rank (\S\ref{sec:soft}).} With soft labels, we derive the exact law of the head norm at every width, below the rank as well as above it: the expected test loss is infinite only at the rank, and the singularity disappears when the preferences cancel around cycles.
\item \textbf{The joint distribution of the votes moves the existence threshold (\S\ref{sec:hard}).} With hard labels, we give the exact distribution of the width at which the estimate ceases to exist, through the intrinsic volumes of the order cone. For independent fair votes, this distribution is given by the Tutte polynomial of the graph.
\item \textbf{Graphs with equal counts and rank can have different phase transitions (\S\ref{sec:motif}).} For many copies of a small graph, we prove a sharp transition in the ratio of width to rank, extending \citet{candes2020phase} to items shared between comparisons. For fair votes the critical ratio is the expected rank of a random half of the comparisons, relative to the rank.
\item \textbf{Tests on simulated and human comparisons (\S\ref{sec:frozen}, \S\ref{sec:hardtests}, \S\ref{sec:human}, \S\ref{sec:mtbench}).} The graph rank located the loss peak in all 72 frozen-feature instances and, with a median error of zero, for personal heads on PRISM. On MT-Bench, changing only the votes on fixed pairs moved the separability width in the direction that the order cone predicts.
\end{itemize}

\section{Setup}\label{sec:setup}

We consider $n$ items, such as the responses to a set of prompts, and $m$ comparisons among them. Each comparison $e$ involves two distinct items listed in a fixed order, and its target $y_e\in[0,1]$ is the probability that the first item is preferred. A target is \emph{soft} if $0<y_e<1$, as for a smoothed vote or an average of several judgments, and \emph{hard} if $y_e\in\{0,1\}$, as for a single vote or a majority vote.

\begin{definition}[Comparison graph and graph rank]\label{def:graph}
The \emph{comparison graph} has the $n$ items as nodes and one edge for each comparison. Its \emph{incidence matrix} $B\in\R^{m\times n}$ has one row per comparison: if comparison $e$ involves items $i$ and $j$, with $i$ listed first, row $e$ has $+1$ in column $i$, $-1$ in column $j$ and zeros elsewhere. The \emph{graph rank} is $q=\rank B$.
\end{definition}

For item scores $s\in\R^n$, the entry $(Bs)_e=s_i-s_j$ is the score difference of comparison $e$. The differences vanish exactly when $s$ is constant on each connected component, so the null space of $B$ has one dimension per component and $q=n-c$, where $c$ counts the components, isolated items included. In words, $q$ is the number of score differences that the comparisons determine independently. A path on three items and a triangle both have rank two, because the third difference of a triangle is the sum of the other two, and comparing the same pair a second time leaves the rank unchanged.

\begin{definition}[Linear Bradley--Terry head]\label{def:head}
A fixed feature map assigns a vector to each item, and row $i$ of $X_d\in\R^{n\times d}$ holds the first $d$ coordinates of the vector of item $i$. A head $w\in\R^d$ assigns the scores $X_dw$, and the logit of comparison $e$ is its score difference, the $e$-th entry of $A_dw$ with $A_d=BX_d$. With the logistic loss $\ell(z,y)=\log(1+e^z)-yz$ and a ridge penalty $\lambda\ge0$, the fitted head is
\begin{equation}\label{eq:fit}
\wh_{\lambda,d}\in\arg\min_{w\in\R^d}\ \frac1m\sum_{e=1}^m\ell\big((A_dw)_e,y_e\big)+\frac\lambda2\norm w^2 ,
\end{equation}
and at $\lambda=0$ we take the minimum-norm minimizer whenever a minimizer exists.
\end{definition}

In words, the head scores each item by a linear function of its first $d$ features, and the logit of a comparison is the difference of the two scores. We call $d$ the \emph{width} of the head. Widths are nested: increasing $d$ appends columns to $X_d$.

For the theory we take item features with independent standard normal entries, as in random-design analyses of double descent \citep{hastie2022surprises}. A test pair of two new items then has feature difference $x\sim N(0,2I_d)$, and the \emph{test risk} $R(w)=\E_x\,\ell(x^\top w,y(x))$ of a head is its log loss on such a pair when the first item is preferred with probability $y(x)$. We measure instability by the \emph{null risk} $R_0(w)$, the test risk on a pair whose items are equally preferred ($y\equiv1/2$). It depends on the head only through its norm,
\begin{equation}\label{eq:nullsandwich}
\frac{\norm w}{\sqrt\pi}\le R_0(w)\le\frac{\norm w}{\sqrt\pi}+\log2
\end{equation}
(Appendix~\ref{app:soft}), so a head of large norm predicts confidently on pairs with no preferred item, at a loss that grows linearly in its norm.

\section{Soft labels: interpolation at the graph rank}\label{sec:soft}

With soft labels, the expected test loss of an unregularized head is infinite exactly when its width equals the graph rank. The reason is that a soft target is fitted best at a finite logit. The fitted logits therefore stay bounded, and a head of very large norm can arise only when the map from heads to logits is nearly singular. We show that this map is a square Gaussian matrix exactly at the graph rank. The proofs are in Appendix~\ref{app:soft}.

\subsection{Separating the graph from the features}

The training loss depends on the scores only through their differences on the compared pairs, and these do not change when a constant is added on a connected component. The loss therefore depends only on the \emph{centered} part of the scores, their projection onto the $q$-dimensional space of score vectors that sum to zero on each component; for a triangle this space is a plane. The thin singular value decomposition $B=USV^\top$ gives an orthonormal basis of this space, the columns of $V\in\R^{n\times q}$. We write centered scores as $Vu$ and call $u\in\R^q$ their \emph{contrast vector}.

Fitting a head now splits into two questions: which contrast vector fits the comparisons best, and which heads produce it.

\begin{definition}[Graph optimum and contrast coordinates]\label{def:optimum}
The \emph{graph optimum} $a\in\R^q$ is the contrast vector of the centered scores that minimize the training loss over all score vectors. The \emph{contrast coordinates} of the features are $G=V^\top X_d\in\R^{q\times d}$.
\end{definition}

The graph optimum is the Bradley--Terry fit with a free score for each item, so no head attains a smaller training loss, and with soft targets it is unique. It is zero when equal scores fit best. A triangle with the target $0.8$ on each edge in the cyclic direction is an example: its preferences contradict each other around the cycle, and no ranking fits better than a tie. The singularity studied below requires $a\ne0$.

A head $w$ produces the contrast vector $Gw$, so it attains the graph optimum exactly when
\begin{equation}\label{eq:system}
Gw=a,
\end{equation}
a system of $q$ equations in $d$ unknowns. Because $V$ has orthonormal columns, $G$ has independent standard normal entries, although comparisons that share items make the rows of $A_d=USG$ dependent; the dependence sits in the fixed factor $US$. Below the rank, a head reaches only a $d$-dimensional subspace of contrast vectors and fits the best point in it. Above the rank, many heads attain $a$, and the one of minimum norm shrinks as $d$ grows. At the rank, the solution $w=G^{-1}a$ is unique, and its norm is set by the smallest singular value of a square Gaussian matrix, which is occasionally very small. This is the interpolation threshold of ridgeless least squares, with the graph rank in place of the number of samples.

\subsection{The finite-sample law}

The next theorem gives the exact law of the head norm at every width.

\begin{theorem}[Finite-sample soft-label law]\label{thm:soft}
Fix the graph and targets in $(0,1)$ that are independent of $G$, and let $\lambda=0$ and $a\ne0$. Then
\begin{equation}\label{eq:pivot}
\norm{\wh_{0,d}}^2\ \overset{\mathcal D}{=}\ \frac{H_d}{\chi^2_{|d-q|+1}},
\end{equation}
where the chi-square variable is independent of $H_d$. For $d\ge q$, $H_d=\norm a^2$. For $d<q$, $H_d$ is the squared norm of the contrast vector that minimizes the training loss within the column space of $G$, and it is bounded and positive. The expected null risk $\E R_0(\wh_{0,d})$ is finite for every $d\ne q$ and infinite at $d=q$.
\end{theorem}

The squared norm is a bounded quantity divided by an independent chi-square variable whose degrees of freedom measure the distance of the width from the rank. The graph therefore enters the law in two places. The rank sets \emph{where} the threshold lies, so designs with the same number of pairs but different ranks reach it at different widths. The graph optimum sets \emph{how high} the peak is, and there is no peak when the targets cancel around cycles and $a=0$.

\paragraph{Proof idea.}
The proof reduces the head norm to the distance between a Gaussian vector and an independent subspace. For $d\ge q$ the minimum-norm head that attains the graph optimum is $\wh_{0,d}=G^\top(GG^\top)^{-1}a$, so $\norm{\wh_{0,d}}^2=a^\top(GG^\top)^{-1}a$. A rotation that takes $a$ to $\norm a e_1$ leaves the law of $G$ unchanged, and the Schur complement formula then gives
\[
\norm{\wh_{0,d}}^2\overset{\mathcal D}{=}\frac{\norm a^2}{\operatorname{dist}^2\big(g_1,\operatorname{span}\{g_2,\dots,g_q\}\big)},
\]
where $g_1,\dots,g_q\in\R^d$ are the rows of $G$. The squared distance of a standard Gaussian vector to an independent subspace of dimension $q-1$ has the law $\chi^2_{d-q+1}$. Below the rank the restricted optimum depends only on the column space of $G$, which is independent of $G^\top G$, and the same argument on the columns of $G$ gives $\chi^2_{q-d+1}$, with $H_d$ in place of $\norm a^2$. The density of $\chi_\nu$ is proportional to $r^{\nu-1}e^{-r^2/2}$, so $\E\chi_\nu^{-1}$ is finite exactly when $\nu\ge2$. By \eqref{eq:nullsandwich} the null risk grows linearly in the head norm, and its mean is infinite only at $d=q$, where $\nu=1$.

At the rank, the infinite mean comes from rare designs whose system $Gw=a$ is nearly singular. On a grid of widths it appears as a tall peak whose height varies strongly between designs, so our experiments report medians.

In practice the features are fixed embeddings $\Phi\in\R^{n\times p}$, and a head of width $d$ uses the first $d$ of a sequence of Gaussian random projections of them. The threshold stays at the graph rank. The contrast coordinates become $G=V^\top\Phi Z_d$, whose columns are independent Gaussian vectors with covariance $V^\top\Phi\Phi^\top V$, and this covariance is invertible when the embeddings can express every centered score vector. The square system at $d=q$ is then again occasionally nearly singular.

\begin{corollary}[Random projections]\label{cor:rp}
Let $\rank(B\Phi)=q$, so that the embeddings can express every centered score vector, and let $X_d=\Phi Z_d$, where $Z_d$ holds the first $d$ columns of a standard Gaussian matrix. Let the targets lie in $[\eta,1-\eta]$ for some $\eta>0$, be independent of $Z_d$, and have $a\ne0$. For a new pair whose preference probability lies in $(0,1)$ and whose feature difference has a nonzero component orthogonal to the rows of $V^\top\Phi$, the expected test loss of $\wh_{0,d}$ is finite for every $d\ne q$ and infinite at $d=q$.
\end{corollary}

The condition excludes pairs whose items are already joined by a path of training comparisons. The feature difference of such a pair is the sum of the training differences along the path, so it lies in the row space of $V^\top\Phi$, the head predicts it through its bounded training logits, and its loss stays bounded (Appendix~\ref{app:soft}).

\subsection{The forecast on language-model features}\label{sec:frozen}

We test the forecast on designs that have the same numbers of pairs and items but different ranks, widening the head on a fixed training set so that the labels stay the same.

\paragraph{Data and designs.}
We represent each response by the mean of the final hidden states of Qwen2.5-0.5B-Instruct \citep{qwen2025technical} over its completion tokens, for 16 sampled responses to each of 384 UltraFeedback prompts \citep{cui2024ultrafeedback}. A fixed linear teacher on 32 feature coordinates generates Bradley--Terry votes. We smooth each vote by setting the target to 0.8 when the first item wins and to 0.2 when it loses. Heads are fitted at zero ridge on nested random projections of the features, drawn independently of the teacher. Each training set has 24 prompts with 12 responses each and places the same small graph on each prompt. There are four designs: four triangles ($4C_3$, $q=192$), one twelve-cycle ($C_{12}$, $q=264$), and two designs of rank 240 ($2C_6$ and $C_3+C_9$). All designs have 288 items and 288 comparisons.

\paragraph{Forecasts.}
Pair and node counts predict a width only up to a constant factor, so we calibrate every forecast once, on the design $2C_6$ fitted on separate prompts (Appendix~\ref{app:bench-protocol}). Each of the other three designs is placed on eight disjoint training sets with three projection seeds, which gives 72 test instances. A width counts as a peak if its loss clearly exceeds the loss at widths on both sides (Appendix~\ref{app:benchmark}).

\paragraph{Peak location.}
All 72 instances showed a peak, and every peak lay at the graph rank. Pair and node counts are the same for all designs, so they predict one width for all of them, whereas the peaks lie at 192, 240 and 264. With stronger teachers, and with principal-component or raw coordinates in place of random projections, we also found every peak exactly at $q$ (Appendix~\ref{app:strong}).

\paragraph{Tests of the mechanism.}
Three checks in Appendix~\ref{app:mechanism} confirm how the peak arises. Its height falls with $\norm a$ as a cyclic component is mixed into the targets. It requires a component of the graph optimum off the teacher direction (Proposition~\ref{prop:transverse}). At $d=q$ the loss has the power-law tail that the inverse chi-square law of the head norm predicts.

\subsection{The rank under a tuned ridge}\label{sec:tunedrank}
In practice heads are fitted with a ridge. We find that a ridge tuned on calibration prompts removes the peak: at $d=q$ the median loss on new prompts fell from 13.05 to 0.684 nats/pair on $4C_3$ and from 31.01 to 0.683 on $C_{12}$ (Appendix~\ref{app:tuned}), and the rank still limits what the head learns: for $\lambda>0$ the fitted head lies in the row space of $A_d$, whose dimension is at most $q$. With exact teacher probabilities, a teacher of dimension $k$ is recovered as the ridge vanishes by any head whose coordinates contain it and whose width satisfies $k\le d\le q$. Two designs should therefore tie when $k$ is at most the smaller rank, and only the design of higher rank can recover a teacher with $k$ between the two ranks. We test this on $4C_3$ ($q=192$) and $C_{12}$ ($q=264$) with teachers of dimension $k$ from 128 to 384 on principal-component coordinates, labeling each pair by the teacher probability and tuning the ridge on calibration prompts. We found that the two designs tied for every $k\le192$, and that for every $k$ between the two ranks the cycle had the lower test loss, by more than three standard errors. There the tuned heads learned most of the signal, two thirds or more of the improvement over the constant prediction that the Bayes predictor attains. With noisy labels, the fraction of wins among 32 or more teacher votes per pair, the advantage at $k=224$ remained, and designs of equal rank almost never differed, so the difference comes from the rank (Appendix~\ref{app:tuned}).

\section{Hard labels: existence of the estimate}\label{sec:hard}

With hard labels, the graph alone does not determine the threshold: the width at which the estimate ceases to exist also depends on how the votes are oriented. The argument of Section~\ref{sec:soft} needed bounded optimal logits, and a hard target does not provide them: the loss of a comparison decreases to zero as its signed logit grows. Without a ridge, the estimate therefore exists only if no direction of the head fits some votes better and none worse. We characterize the width at which such a direction first appears. The proofs are in Appendices~\ref{app:cone} and~\ref{app:motif}.

\subsection{Separability}

Let $\sigma=2y-\ind\in\{-1,1\}^m$ collect the vote signs, so that $\sigma_e=1$ when the first item of comparison $e$ wins, and let $D_\sigma=\diag(\sigma)A_d$. The rows of $D_\sigma$ are the feature differences of winner minus loser, and the entries of $D_\sigma w$ are the \emph{signed logits} of the head, positive where it agrees with the votes. As in the classical analysis of logistic regression \citep{albert1984existence,candes2020phase}, the estimate fails to exist if and only if some direction weakly increases every signed logit and strictly increases at least one.

\begin{definition}[Separability width]\label{def:recession}
A \emph{recession direction} at width $d$ is a vector $v\in\R^d$ with $D_\sigma v\ge0$ and $D_\sigma v\ne0$; when one exists, the votes are \emph{quasi-separable}. On a nested sequence of widths, the \emph{separability width} $T$ is the smallest $d$ at which a recession direction exists, with $T=\infty$ if none exists.
\end{definition}

In words, $T$ is the first width at which some head ranks every winner at least as high as its loser and some winner strictly higher; scaling such a head up lowers the training loss without end. A recession direction at one width remains one at every larger width, so the estimate does not exist from width $T$ on. For Gaussian features a head of width $q$ reaches every contrast vector, so $T\le q$ unless $T=\infty$. Unlike $q$, the width $T$ is random.

\subsection{The order cone}

To find $T$ we return to contrast vectors. A direction $v$ produces the contrast vector $u=Gv$, and it is a recession direction when the centered scores $Vu$ rank every winner at least as high as its loser. These contrast vectors form the \emph{order cone}
\begin{equation}\label{eq:cone}
\mathcal C_\sigma=\{u\in\R^q:\ \diag(\sigma)BVu\ge0\},
\end{equation}
and a recession direction exists at width $d$ exactly when the column space of $G$ meets $\mathcal C_\sigma$ outside the origin. The threshold is thus the width at which a random subspace first meets a cone, and the votes determine the cone.

\begin{figure}[t]
\centering
\includegraphics[width=.6\linewidth]{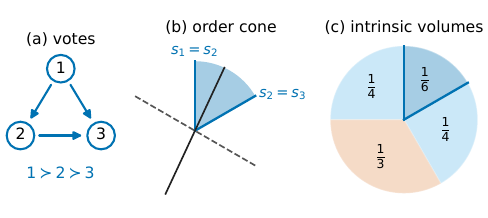}
\caption{\textbf{The order cone of a triangle.} (a) Votes consistent with $1\succ 2\succ 3$. (b) In the plane of centered scores the cone is a wedge of angle $\pi/3$, met by a random line with probability $1/3$. (c) A Gaussian point projects to the interior, a boundary ray or the apex with probabilities $v_2=1/6$, $v_1=1/2$, $v_0=1/3$.}
\label{fig:cone}
\end{figure}

A triangle shows how (Figure~\ref{fig:cone}). If its votes agree with the order $1\succ 2\succ 3$, the cone is the wedge $s_1\ge s_2\ge s_3$ in the plane of centered scores, with angle $\pi/3$. A head of width one reaches a uniformly random line, which meets the wedge with probability $1/3$; a head of width two reaches the whole plane. If the votes form a directed cycle, the three inequalities force $s_1=s_2=s_3$, the cone is $\{0\}$, and the estimate exists at every width. In general a directed cycle forces equal scores on its nodes, and the cone is $\{0\}$ exactly when every component of the directed graph is strongly connected, the classical condition of \citet{ford1957solution} for free scores. The more ties the votes force, the smaller the cone and the larger the width at which a subspace first meets it.

\subsection{The distribution of the separability width}

For Gaussian features and votes independent of them, the column space of $G$ is a uniformly random subspace of $\R^q$. The probability that it meets a fixed cone is given by conic integral geometry through the \emph{conic intrinsic volumes} $v_0(\mathcal C),\dots,v_q(\mathcal C)$ \citep{amelunxen2014edge,amelunxen2017cones}: $v_k(\mathcal C)$ is the probability that the projection of a standard Gaussian vector onto $\mathcal C$ lies in the relative interior of a face of dimension $k$. For the ordered triangle, $(v_0,v_1,v_2)=(1/3,1/2,1/6)$ (Figure~\ref{fig:cone}(c)).

\begin{theorem}[Distribution of the separability width]\label{thm:hard}
Fix the graph and a joint distribution of its votes, independent of the Gaussian design, and let $T$ be the separability width on a nested sequence of widths. For $1\le d\le q$,
\begin{equation}\label{eq:crofton}
\Pr(T\le d)=2\,\E_{\sigma}\sum_{j\ge0}v_{q-d+1+2j}(\mathcal C_\sigma),
\end{equation}
and for $d\ge q$, $\Pr(T\le d)=1-\Pr(\mathcal C_\sigma=\{0\})$.
\end{theorem}

The proof applies the conic Crofton formula \citep{amelunxen2017cones} to the order cone, conditionally on the votes. Only faces of dimension above $q-d$ contribute, so a cone with more Gaussian mass on high-dimensional faces is met at a smaller width. For the ordered triangle at $d=1$ the formula gives $2v_2=1/3$, the probability read off Figure~\ref{fig:cone}(b). Because it averages over the votes, $T$ depends on their joint distribution, and vote distributions with the same probability for each vote can give different widths. Independent fair votes make a triangle cyclic with probability $1/4$; votes drawn from a uniformly random ranking of its items also give each vote probability one half, but are never cyclic.

\paragraph{Fair votes and the Tutte polynomial.}
For independent fair votes the averaged intrinsic volumes depend only on the undirected graph. Write $E$ for the set of comparisons, $\mathcal V_{\mathcal C}(z)=\sum_k v_k(\mathcal C)z^k$ for the generating polynomial of the intrinsic volumes, $c(A)$ for the number of connected components of the graph that keeps all items and only the comparisons in $A\subseteq E$, and $\mathcal T(x,y)=\sum_{A\subseteq E}(x-1)^{c(A)-c}(y-1)^{|A|-n+c(A)}$ for the Tutte polynomial of the comparison graph.

\begin{proposition}[Fair votes]\label{prop:fair}
Let the $m$ votes be independent, fair and independent of the design. Then
\[
\E_\sigma\mathcal V_{\mathcal C_\sigma}(z)=2^{-m}\sum_{A\subseteq E}z^{\,c(A)-c}=2^{-m}\,\mathcal T(1+z,2),
\]
and the probability that the estimate exists at every width is $\Pr(T=\infty)=2^{-m}\mathcal T(0,2)$, the fraction of orientations in which every connected component is strongly connected.
\end{proposition}

The proof expands the two votes on each comparison. Their half-spaces have the whole space as union and the tie hyperplane as intersection, so summing over the two votes deletes or contracts the comparison, as in the deletion--contraction recursion of the Tutte polynomial. The value $\mathcal T(0,2)$ is the classical count of totally cyclic orientations \citep{lasvergnas1977acyclic}, and the proposition extends this count to the full distribution of $T$ (Appendix~\ref{app:cone-compute}). The theorem extends to random projections of fixed embeddings (Corollary~\ref{cor:aniso}) and to votes from a teacher coordinate of the head (Corollary~\ref{cor:teacherlaw}).

\subsection{A phase transition for repeated motifs}\label{sec:motif}

When the graph consists of many vertex-disjoint copies of a small graph, a \emph{motif}, the distribution of $T$ concentrates, and the threshold becomes a phase transition like that of \citet{candes2020phase}. Consider $N$ copies of a motif of rank $q_0$, so that $q=Nq_0$, with independent Gaussian item features. The votes follow a Bradley--Terry teacher of strength $\kappa\ge0$ along the first feature coordinate: item $i$ beats item $j$ with probability $\psi(\kappa(x_{i1}-x_{j1}))$, where $\psi$ is the logistic function, independently across comparisons given the features. For one copy, let $\mathcal C$ be the order cone of its votes, $h\in\R^{q_0}$ the contrast vector of the teacher coordinate, and $g\sim N(0,I_{q_0})$ an independent Gaussian vector.

Without a teacher, the threshold follows from the size of the cone. The \emph{statistical dimension} $\delta(\mathcal C)=\E\norm{\Pi_{\mathcal C}(g)}^2=\sum_k k\,v_k(\mathcal C)$, the mean dimension of the face that contains the Gaussian projection, measures this size, and a uniformly random subspace of dimension $d$ in $\R^q$ meets a cone outside the origin with high probability when $d$ is well above $q$ minus its statistical dimension and misses it when $d$ is well below \citep{amelunxen2014edge}. Statistical dimensions add over the copies, so the estimate is lost near $d/q=1-\E\,\delta(\mathcal C)/q_0=\E\operatorname{dist}^2(g,\mathcal C)/q_0$. A teacher tilts the votes toward its coordinate, and the theorem accounts for this by shifting $g$ along $h$.

\begin{theorem}[Phase transition for repeated motifs]\label{thm:motif}
Let $d/q\to\alpha\in(0,1)$ as $N\to\infty$, and define
\[
\alpha_c=\frac1{q_0}\,\inf_{t\in\R}\ \E\,\operatorname{dist}^2(g-th,\mathcal C).
\]
The probability that the maximum-likelihood estimate exists tends to one if $\alpha<\alpha_c$ and to zero if $\alpha>\alpha_c$.
\end{theorem}

Here $t$ is the weight of the teacher coordinate in a recession direction, shared by all copies. Because the votes follow the teacher, $h$ tends to point into the cone, and a suitable $t$ brings $g-th$ closer to it. The proof follows that of \citet{candes2020phase}, where the coefficient of the signal is also shared by all samples. It projects the product of the cones of the copies onto the orthogonal complement of the stacked teacher column, proves a law of large numbers for the infimum over the shared coefficient, and applies the approximate kinematic formula of \citet{amelunxen2014edge} to the projected cone. The new element is that each copy contributes a random polyhedral order cone, of lower dimension where the votes force ties, in place of a half-line (Appendix~\ref{app:motif}).

Without a teacher the infimum is attained at $t=0$, and for fair votes the critical ratio has a graph form.

\begin{corollary}[Critical ratio for fair votes]\label{cor:halfrank}
Let $A$ keep each comparison of the motif independently with probability $1/2$, and let $B_A$ be the incidence matrix of the kept comparisons. For $\kappa=0$, $\alpha_c=\E_A[\operatorname{rank}B_A]/q_0$.
\end{corollary}

With soft labels the sample size is the rank of the graph; with fair hard labels it is the expected rank of a random half of the comparisons (Appendix~\ref{app:motif-simple}). A motif with $m_0$ comparisons and one cycle, of length $L$, loses rank only when the whole cycle is kept, so $\E_A[\operatorname{rank}B_A]=m_0/2-2^{-L}$, and short cycles lower the threshold. The triangle and the path whose second edge carries two votes both have three items, three votes and rank two, but their critical ratios are $11/16$ and $5/8$. For a single comparison the corollary gives $\alpha_c=1/2$, the classical threshold of \citet{cover1965dichotomies} and of \citet{candes2020phase} without signal.

\subsection{Evidence from simulated votes}\label{sec:hardtests}

We first test Theorem~\ref{thm:hard} where its assumptions hold (Figure~\ref{fig:primary}(c)). A triangle is cyclic with probability $\rho$ and ordered otherwise, so the generating polynomial of its averaged intrinsic volumes is $\rho+(1-\rho)(1/3+z/2+z^2/6)$ (Figure~\ref{fig:cone}), and that of the twelve triangles is its twelfth power. In all three conditions we found the observed median equal to the forecast median, and the forecast and observed distributions nearly coincide (Appendix~\ref{app:votes}).

Votes from a teacher align with one coordinate of the head, and $T$ then falls well below the value of the independent-vote law for the same orientations (Figure~\ref{fig:teachersignal} in Appendix~\ref{app:motif-sim}). We test Theorem~\ref{thm:motif}, which accounts for this effect, on the triangle, the doubled path and the four-cycle, at four teacher strengths and without a teacher. The critical width $\alpha_cNq_0$ predicted the median separability width within a few percent at $N=16$ copies, with an error that shrinks as $N$ grows, and the triangle kept a larger critical ratio than the doubled path at all four strengths, for example $0.405$ against $0.358$ at $\kappa=2$ (Corollary~\ref{cor:matched} and Appendix~\ref{app:motif-sim}).

\section{Personal heads on human preference data}\label{sec:human}

A personal head on a shared basis sees only the comparisons of one user, so its graph has a small rank, and Theorem~\ref{thm:soft} places the loss peak of an unregularized head at this rank. In PRISM \citep{kirk2024prism}, each participant converses with several language models, rates all responses of a turn on a scale from 1 to 100, and picks one preferred response. We test the soft-label threshold on the ratings; the choices form forests of stars, on which the order cone varies little, and Appendix~\ref{app:prism} analyzes them.

\paragraph{Design.}
For each user we fit heads on the earlier three quarters of the conversations and evaluate them on the user's choices among new responses in the last quarter. The heads are linear in nested random projections of frozen Qwen2.5-0.5B and 1.5B features. For the ratings, we map the rating difference of every pair of responses in a turn to a target through a logistic function and fit at zero ridge. A turn compares all of its rated responses with one another, so the rating graph contains cycles. We use 32 users to choose one rescaling constant for each forecast and test on 128 other users, with and without this constant. Appendix~\ref{app:prism} gives the details and Table~\ref{tab:prismhard} the full results.

\paragraph{Ratings.}
Without any calibration, the rank of the user's rating graph forecasts the peak with a median relative error of zero, and it locates the peak exactly for 75 of the 128 test users with 0.5B features and for 84 with 1.5B features. Pair and node counts do not see the cycles of the rating graph and miss by 50\% and 65\%, and they stay less accurate than the rank after rescaling.

\section{Votes with cycles on MT-Bench}\label{sec:mtbench}

MT-Bench lets us test both thresholds on human votes. Six language models answer 80 two-turn questions, experts compare pairs of answers to the same question and turn, and GPT-4 judges every pair \citep{zheng2023judging}. Several judges can orient the same pair in opposite directions, so the votes can form directed cycles. We represent each answer by frozen Qwen2.5-0.5B and 1.5B features and fit heads on nested random projections (Appendix~\ref{app:mtbench}).

\paragraph{Comparisons added at fixed width.}
At a fixed width $d$, the loss should peak when the rank of a growing set of pairs reaches $d$ (Theorem~\ref{thm:soft} and Corollary~\ref{cor:rp}). We form soft targets from the human votes on the pairs of 60 questions, add the pairs grouped by question and turn, and measure the test loss at zero ridge on the other 20 questions at three widths. We found the peak where the rank first reached $d$, after about twice as many pairs as the width, so the rule that places it where the number of pairs equals $d$ missed by more than half.

\paragraph{Votes on fixed pairs.}
The order cone predicts that the separability width moves when only the votes change. We divide the questions into 16 blocks of five, keep in each block the pairs that humans and GPT-4 both judged decisively, and orient them by one human vote per pair, by the GPT-4 vote, or by fair coins. The three vote sets share pairs, items and rank, so every count of the undirected graph predicts no change. Relative to human votes, GPT-4 votes, which form no directed cycle within any block and so force no ties, lowered the median separability width by 4 in the median block, and fair coins raised it by 8 and 11.5 on the two feature sets. The forecast of Theorem~\ref{thm:hard} predicted the direction of the coin shift in every block and that of the GPT-4 shift in most of them (Table~\ref{tab:mtshift}).

\paragraph{Forecasting the width.}
We also forecast the width itself, on these vote sets and on two more that keep every human vote on the common pairs, once as cast and once replaced by coins. The forecast of Theorem~\ref{thm:hard} uses no fitted constant, and its median relative error was below 8\%, less than half that of any count of pairs, items, rank or $\log m$ rescaled on separate blocks (Appendix~\ref{app:mt-forecast}). For GPT-4 votes, the forecast of Corollary~\ref{cor:aniso}, which uses the covariance of the projected features, reduced the error from 23\% and 33\% to 5\% and 6\%.

\section{Related work}\label{sec:related}

\paragraph{Comparison graphs.}
With a free score for each item, the Bradley--Terry estimate exists if and only if the directed graph of outcomes is strongly connected on each connected component \citep{ford1957solution,hunter2004mm}, and its error is governed by the Laplacian of the comparison graph \citep{hajek2014minimax,shah2016topology,negahban2017rank}. With covariates, \citet{fan2024care} derive the asymptotic distribution of the estimate on sparse graphs, and \citet{zhu2023principled} bound the error of a norm-constrained linear reward through $X_d^\top B^\top BX_d$, whose rank is at most $\min(d,q)$. These works fix the parametrization and ask how the graph controls estimation; we fix the graph and ask at which widths of a linear head the fit becomes singular.

\paragraph{Interpolation and separability.}
Ridgeless least squares is singular when the number of parameters equals the number of samples \citep{breiman1983many,belkin2020two,hastie2022surprises,bach2024high}, also when the samples are correlated \citep{atanasov2025correlated}, and \citet{huang2026zero} locate the peaks of vanishing-ridge regression with dependent and degenerate designs through maximum matchings of a bipartite graph. \citet{saglietti2022distillation} separate the interpolation peak of soft outputs from the separability peak of nearly binary outputs in an i.i.d.\ model of distillation, and \citet{kuchelmeister2024separability} computes the probability of separation for Gaussian features whose labels depend on one direction, through the intrinsic volumes of a cone formed by that direction and the positive orthant. With soft labels, the case $d\ge q$ of Theorem~\ref{thm:soft} is the ridgeless singularity with $q$ effective samples; what comparisons add is the graph optimum, with its cancellation around cycles, and the law below the rank. With hard labels, no such count exists: the order cone, whose faces are set by the ties that the votes force, replaces the orthant, so the threshold depends on the joint distribution of the votes and differs between graphs with equal counts and rank (Appendix~\ref{app:related}).

\section{Discussion}\label{sec:discussion}

\paragraph{Regularization.}
Both thresholds concern the unregularized fit, and training without weight decay behaves the same way: gradient descent from zero converges to the minimum-norm fit of soft labels, and on separable hard labels its norm grows without bound. A weak ridge leaves a loss that grows like $\log(1/\lambda)$ near the rank (Proposition~\ref{prop:height}) and from $T$ on (Proposition~\ref{prop:ridge}). A tuned ridge removes the peaks \citep{nakkiran2021optimal}, Proposition~\ref{prop:bound} sets one without validation data, and the rank still bounds what the regularized head learns (\S\ref{sec:tunedrank}). For the design of comparisons, the two kinds of labels pull in opposite directions. With soft labels a comparison that closes a cycle adds no independent difference; with hard labels a directed cycle forces equal scores along it and can delay the loss of the estimate (Figure~\ref{fig:primary}(c)).

\paragraph{Conclusion.}
We asked what the sample size of a comparison dataset is. For a Bradley--Terry head that is linear in fixed features, the answer is not the number of comparisons. With soft labels it is the rank of the comparison graph, which is known before any label is collected. With hard labels the graph alone does not determine the threshold: it depends on the order cone of the votes, and for repeated motifs on how the comparisons within a motif share items.

%% file: app_soft.tex
\paragraph{Organization of the appendix.}
Appendices~\ref{app:soft}--\ref{app:ridge} contain the proofs. Appendix~\ref{app:soft} proves the soft-label law, Theorem~\ref{thm:soft} and Corollary~\ref{cor:rp}. Appendix~\ref{app:cone} proves the distribution of the separability width, Theorem~\ref{thm:hard}, extends it to fixed features and to votes from a teacher coordinate, and shows how its forecast is computed. Appendix~\ref{app:teacher} studies soft labels generated by a teacher, and Appendix~\ref{app:motif} proves the phase transition for repeated motifs, Theorem~\ref{thm:motif}, and compares it with simulations. Appendix~\ref{app:ridge} follows both thresholds along the ridge path. Appendices~\ref{app:benchmark}--\ref{app:human} describe the experiments of Sections~\ref{sec:frozen}, \ref{sec:hardtests}, \ref{sec:human} and~\ref{sec:mtbench} and report further results on the same data, and Appendix~\ref{app:related} discusses related work in more detail.

\paragraph{Notation.}
Throughout, $B=USV^\top$ is the thin singular value decomposition of the incidence matrix, with positive singular values $s_1\ge\dots\ge s_q$, and $V$ is the basis of centered scores of the main text. The logistic function is $\psi(z)=1/(1+e^{-z})$, and $\ell(z,y)=\log(1+e^z)-yz$ is the logistic loss of a logit $z$ with target $y$. A head $w$ has contrast vector $u=Gw$ and logits $A_dw=BX_dw=USGw$, so the training loss can be written as a function of the contrast vector,
\[
\mathcal L(u)=\frac1m\sum_{e=1}^m\ell\big((USu)_e,y_e\big),\qquad u\in\R^q .
\]
The graph optimum $a$ minimizes $\mathcal L$ over $\R^q$, and the fit at width $d$ minimizes $\mathcal L(Gw)+\frac\lambda2\norm w^2$ over $w\in\R^d$. We write $\mathcal S_d=\col(G)$ for the subspace of contrast vectors that a head of width $d$ can attain.

\section{Proof of the soft-label law}\label{app:soft}

This appendix proves Theorem~\ref{thm:soft} and Corollary~\ref{cor:rp}. Both assume that the targets are independent of the Gaussian design. When the targets come from a teacher that acts on the features, the singularity at $d=q$ requires a component of the graph optimum off the teacher direction (Appendix~\ref{app:teacher}); exact teacher probabilities with the teacher direction among the student coordinates give a finite risk at every width, even though $a\ne0$.

\begin{restate}{Theorem~\ref{thm:soft}}
Fix the graph and targets in $(0,1)$ that are independent of $G$, and let $\lambda=0$ and $a\ne0$. Then
\begin{equation}
\norm{\wh_{0,d}}^2\ \overset{\mathcal D}{=}\ \frac{H_d}{\chi^2_{|d-q|+1}},
\end{equation}
where the chi-square variable is independent of $H_d$. For $d\ge q$, $H_d=\norm a^2$. For $d<q$, $H_d$ is the squared norm of the contrast vector that minimizes the training loss within the column space of $G$, and it is bounded and positive. The expected null risk $\E R_0(\wh_{0,d})$ is finite for every $d\ne q$ and infinite at $d=q$.
\end{restate}

The main idea is that a soft target is fitted best at a finite logit, so the fitted contrast vector is bounded, and the head norm is a bounded vector seen through a Gaussian matrix. The argument has four steps. The first step shows that every restricted fit has a unique optimal contrast vector, so that the head is the solution of a linear system. The second and third steps compute the law of the head norm for $d\ge q$ and for $d<q$. The fourth step converts the law of the norm into a statement about the null risk. Two further facts follow along the way. If $a=0$, the fitted head is zero at every width. For $d\ge q$, the head norm decreases in stochastic order as $d$ grows.

\paragraph{Step 1: every restricted fit has a unique, bounded optimal contrast vector.}
Let the targets lie in $[\eta,1-\eta]$ with $\eta>0$. For fixed targets in $(0,1)$ we may take $\eta=\min_e\min(y_e,1-y_e)$. For $z>0$ we have $\ell(z,y)\ge z-yz\ge\eta z$, and for $z<0$ we have $\ell(z,y)\ge-yz\ge\eta|z|$. Hence
\begin{equation}\label{eq:coercive}
\ell(z,y)\ge\eta|z|\qquad\text{and}\qquad \mathcal L(u)\ge\frac\eta m\norm{USu}_1\ge\frac{\eta s_q}{m}\norm u .
\end{equation}
The second derivative $\partial_z^2\ell(z,y)=\psi'(z)$ is positive, so $\mathcal L$ is coercive and strictly convex on $\R^q$, and so is its restriction to any linear subspace. Every restricted problem therefore has a unique optimal contrast vector.

The graph optimum satisfies the first-order condition $B^\top(\psi(USa)-y)=0$. Since $B^\top=VSU^\top$ and $VS$ is injective, the gradient of $\mathcal L$ at the origin, $\nabla\mathcal L(0)=SU^\top(\ind/2-y)/m$, vanishes exactly when $B^\top(y-\ind/2)=0$, and this happens exactly when $a=0$. In that case the zero contrast vector is optimal in every subspace, and the minimum-norm head is zero at every width. From now on we assume $a\ne0$. Since $V$ has orthonormal columns and the entries of $X_d$ are independent standard normal variables independent of the targets, the matrix $G=V^\top X_d$ has independent standard normal entries conditionally on the graph and the targets.

\paragraph{Step 2: at and above the rank, the squared norm is $\norm a^2/\chi^2_{d-q+1}$.}
For $d\ge q$ the matrix $G$ has full row rank almost surely. The graph optimum is then attainable, and a head attains it exactly when $Gw=a$, because $US$ is injective. The minimum-norm solution is $\wh_{0,d}=G^\top(GG^\top)^{-1}a$, with squared norm
\[
\norm{\wh_{0,d}}^2=a^\top(GG^\top)^{-1}a .
\]
To find its law, let $O$ be an orthogonal matrix with $Oa=\norm a e_1$. The matrix $OG$ has the same law as $G$, and $a^\top(GG^\top)^{-1}a=\norm a^2\big[(OG(OG)^\top)^{-1}\big]_{11}$. For a matrix with rows $r_1,\dots,r_q\in\R^d$, the Schur complement formula gives $[(RR^\top)^{-1}]_{11}=1/\operatorname{dist}^2(r_1,\operatorname{span}\{r_2,\dots,r_q\})$. The first row of $OG$ is a standard Gaussian vector in $\R^d$, independent of the other rows, and the other rows span a subspace of dimension $q-1$ almost surely. The squared distance of the first row to this span therefore has the law $\chi^2_{d-q+1}$, and
\[
\norm{\wh_{0,d}}^2\overset{\mathcal D}{=}\frac{\norm a^2}{\chi^2_{d-q+1}},\qquad d\ge q .
\]
This includes the square case $d=q$, where the chi-square variable has one degree of freedom.

\paragraph{Step 3: below the rank, the squared norm is $H_d/\chi^2_{q-d+1}$.}
For $d<q$ we write the polar decomposition $G=QW^{1/2}$, where $W=G^\top G$ follows the Wishart distribution with $q$ degrees of freedom in dimension $d$ and $Q=GW^{-1/2}\in\R^{q\times d}$ has orthonormal columns. The frame $Q$ is uniformly distributed and independent of $W$. The attainable contrast vectors $Gw=Q\omega$, with $\omega=W^{1/2}w$, form the column space of $Q$. Let $\tilde\omega_Q$ be the unique minimizer of $\mathcal L(Q\omega)$ over $\omega\in\R^d$. It depends on the frame alone. Since $G$ is injective for $d<q$, the fitted head is unique, $\wh_{0,d}=W^{-1/2}\tilde\omega_Q$, and
\[
\norm{\wh_{0,d}}^2=\tilde\omega_Q^\top W^{-1}\tilde\omega_Q .
\]
Conditionally on $Q$, we rotate $\tilde\omega_Q$ to the first axis, which leaves the Wishart law unchanged. Then $\norm{\wh_{0,d}}^2=\norm{\tilde\omega_Q}^2[W^{-1}]_{11}$. By the Schur complement formula applied to the columns of $G$, the reciprocal $1/[W^{-1}]_{11}$ is the squared distance of one column of a $q\times d$ Gaussian matrix to the span of the other $d-1$ columns. It has the law $\chi^2_{q-d+1}$ and is independent of $Q$. This gives the law~\eqref{eq:pivot} with $H_d=\norm{\tilde\omega_Q}^2=\norm{Q\tilde\omega_Q}^2$, the squared norm of the optimal contrast vector in the column space of $G$.

The numerator is positive and bounded. It is positive because the restricted gradient at the origin, $Q^\top\nabla\mathcal L(0)$, vanishes only if the fixed nonzero vector $\nabla\mathcal L(0)$ is orthogonal to the uniformly random frame, which is an event of probability zero; hence $\tilde\omega_Q\ne0$ almost surely. It is bounded because the attained loss is at most $\mathcal L(0)=\log2$, so~\eqref{eq:coercive} gives $\norm{\tilde\omega_Q}\le m\log2/(\eta s_q)$ for every frame.

Since the frame $Q$ is uniformly distributed, the law below the rank is a mixture, over uniformly random subspaces, of the laws $\norm{\tilde\omega_Q}^2/\chi^2_{q-d+1}$.

\paragraph{Step 4: the null risk is integrable exactly when the norm is.}
With $Z\sim N(0,1)$, let $\varrho(r)=\E\log\big(2\cosh(rZ/\sqrt2)\big)$. For a fixed head $w$, the null logit $x^\top w$ has the law $N(0,2\norm w^2)$, and $\ell(z,1/2)=\log(2\cosh(z/2))$, so $R_0(w)=\varrho(\norm w)$. The identity $\log(2\cosh(z/2))=|z|/2+\log(1+e^{-|z|})$ and $\E|Z|=\sqrt{2/\pi}$ give
\begin{equation}\label{eq:sandwich}
\frac{\norm w}{\sqrt\pi}\ \le\ R_0(w)\ \le\ \frac{\norm w}{\sqrt\pi}+\log2 ,
\end{equation}
which is the bound~\eqref{eq:nullsandwich} of the main text. The null risk of the fitted head is therefore integrable exactly when its norm is. By Steps 2 and 3, the norm is $\sqrt{H_d}/\chi_\nu$ with $\nu=|d-q|+1$, a bounded positive numerator divided by an independent chi variable. The density of $\chi_\nu$ is proportional to $r^{\nu-1}e^{-r^2/2}$ on $r>0$, so $\E\chi_\nu^{-k}<\infty$ exactly when $\nu>k$. With $k=1$, the expected null risk is infinite exactly when $\nu=1$, that is, at $d=q$. With $k=2$, the squared norm has infinite mean at the three widths $d\in\{q-1,q,q+1\}$. Finally, for $d\ge q$ the numerator is fixed, and since $\chi^2_{\nu+1}$ has the law of $\chi^2_\nu$ plus an independent squared normal variable, the head norm decreases in stochastic order as $d$ grows. \hfill$\square$

\paragraph{Proof of Corollary~\ref{cor:rp}.}
\begin{restate}{Corollary~\ref{cor:rp}}
Let $\rank(B\Phi)=q$, so that the embeddings can express every centered score vector, and let $X_d=\Phi Z_d$, where $Z_d$ holds the first $d$ columns of a standard Gaussian matrix. Let the targets lie in $[\eta,1-\eta]$ for some $\eta>0$, be independent of $Z_d$, and have $a\ne0$. For a new pair whose preference probability lies in $(0,1)$ and whose feature difference has a nonzero component orthogonal to the rows of $V^\top\Phi$, the expected test loss of $\wh_{0,d}$ is finite for every $d\ne q$ and infinite at $d=q$.
\end{restate}
The proof reduces random projections of fixed embeddings to the Gaussian case by whitening the contrast coordinates, and then passes from the head norm to the test loss on the new pair. Let $X_d=\Phi Z_d$. For $d\le q$ the restricted optimum is unique and depends on the features only through the column space of $\Phi Z_d$. At $d=q$ the head solves a square system, so no minimum-norm choice enters. For $d\le q$ we may therefore replace $Z_d$ by $Z_dM$ for any invertible $M$ without changing any training or test logit.

The columns of $G=V^\top\Phi Z_d$ are independent $N(0,\Sigma)$ vectors with $\Sigma=V^\top\Phi\Phi^\top V$, which is positive definite because $\rank(B\Phi)=q$. We write $G=\Sigma^{1/2}G_0$, where $G_0$ is standard Gaussian and independent of the targets. For $d\ge q$, $a^\top(GG^\top)^{-1}a=(\Sigma^{-1/2}a)^\top(G_0G_0^\top)^{-1}(\Sigma^{-1/2}a)$, and Step 2 applies to the vector $\Sigma^{-1/2}a$. For $d<q$, we write $G_0=QW^{1/2}$. The attainable contrast vectors are $\Sigma^{1/2}Q\omega$, the restricted optimum $\tilde\omega_Q$ depends on $Q$ alone, $\wh_{0,d}=W^{-1/2}\tilde\omega_Q$, and Step 3 applies with the bound $\eta s_q\lambda_{\min}(\Sigma)^{1/2}\norm{\tilde\omega_Q}\le m\log2$. In both cases the head norm has the law of a bounded positive numerator divided by an independent $\chi_{|d-q|+1}$ variable.

It remains to pass from the norm to the test loss on a new pair with feature difference $f\in\R^p$ and preference probability $p\in(0,1)$. We split $f=f_\parallel+f_\perp$, where $f_\parallel$ lies in the row space of $V^\top\Phi$. The vector $Z_d^\top f_\perp\sim N(0,\norm{f_\perp}^2I_d)$ is independent of $G$ and of the targets. Given the fitted head, the test logit is therefore $c_0+\norm{f_\perp}\norm{\wh_{0,d}}\,Z$ with $Z\sim N(0,1)$ independent of the constant $c_0=f_\parallel^\top Z_d\wh_{0,d}$. The loss satisfies $\ell(z,p)\ge\min(p,1-p)|z|$, and $\E|c_0+rZ|\ge\E|rZ|=r\sqrt{2/\pi}$ because $|c_0+u|+|c_0-u|\ge2|u|$. The expected test loss given the head is thus at least $\min(p,1-p)\sqrt{2/\pi}\,\norm{f_\perp}\norm{\wh_{0,d}}$, which has infinite mean at $d=q$. At every other width, $\ell(z,p)\le|z|+\log2$ and $|z|\le\norm{Z_d^\top f}\norm{\wh_{0,d}}$. The head norm has a finite moment of some order above one because $\nu\ge2$, and $\norm{Z_d^\top f}$ has moments of all orders, so H\"older's inequality gives a finite expectation. \hfill$\square$

\paragraph{Which pairs are affected.}
Not every test pair is affected by the singularity, which is why Corollary~\ref{cor:rp} places a condition on the new pair. If a path of training comparisons joins the two items of a pair, the logit of the pair is the sum of the fitted training logits along the path, and its loss stays bounded at $d=q$. Pairs that involve new items, or old items in different components, have no such path. For such pairs the training comparisons do not fix the prediction, and their expected loss diverges at $d=q$ when their feature difference has a component orthogonal to the rows of $V^\top\Phi$, the condition of the corollary. For generic embeddings of dimension $p>q$ this condition holds.

\paragraph{Orthonormalized projections.}
The experiments use the orthonormal factor $Q_d$ of the QR decomposition $Z_d=Q_dR_d$, where $R_d$ is upper triangular and almost surely invertible. The bases stay nested, because $Q_d$ consists of the first $d$ columns of the orthonormal factor of the full Gaussian matrix. For $d\le q$ every fit and every test logit is the same as under $Z_d$, since the restricted optimum depends on the projection only through the column space of $\Phi Q_d=\Phi Z_dR_d^{-1}$. For $d>q$, let $\wh_Z$ be the minimum-norm fit in the coordinates of $Z_d$. The vector $R_d\wh_Z$ attains the same training logits in the coordinates of $Q_d$, so the minimum-norm fit there satisfies $\norm{\wh_Q}\le\norm{R_d}\norm{\wh_Z}$. Since $\norm{R_d}=\norm{Z_d}$ has moments of all orders and $\wh_Z$ has a finite moment of order above one, H\"older's inequality shows that the expected test loss is finite at every $d>q$. Corollary~\ref{cor:rp} therefore holds for orthonormalized projections, and for $d>q$ the law of their norm differs from that of Theorem~\ref{thm:soft}.

\paragraph{A numerical check.}
We checked the law on a graph of rank three that contains a cycle, parallel edges and an isolated node. Over 8,000 independent Gaussian designs per width, the largest Kolmogorov--Smirnov distance between the empirical law of $\norm{\wh_{0,d}}^2$ and the law~\eqref{eq:pivot} was 0.011.

%% file: app_cone.tex
\section{The order cone and the distribution of the separability width}\label{app:cone}

This appendix proves Theorem~\ref{thm:hard} and develops the tools that compute its forecast. Section~\ref{app:cone-fixed} characterizes the existence of a finite fit on a fixed design and describes the structure of the order cone. Section~\ref{app:cone-proof} proves the theorem and extends it to fixed features and to votes from a teacher coordinate. Section~\ref{app:cone-compute} shows how the intrinsic volumes are computed, by Monte Carlo through the face dimensions of the cone and in closed form for fair votes.

\subsection{Existence of the fit on a fixed design}\label{app:cone-fixed}

\paragraph{Recession and existence.}
We fix the design at width $d$. With hard labels, a finite minimizer of the training loss exists exactly when no recession direction exists. A recession direction weakly increases every signed logit and strictly increases one, so moving along it from any head strictly decreases the loss, and no minimum is attained. Conversely, suppose that no recession direction exists, and suppose that a sublevel set of the loss contains attainable logit vectors of unbounded norm. Normalizing these vectors and passing to a convergent subsequence gives an attainable logit vector of unit norm. A negative signed entry of this limit would make the loss of that comparison diverge along the sequence, so all its signed entries are nonnegative, and the limit is a recession direction, which is a contradiction. The loss is therefore coercive on the attainable logits and attains its minimum.

The signed logits of a direction $v$ are $D_\sigma v=\diag(\sigma)US\,Gv$, and $US$ is injective. Hence $v$ is a recession direction exactly when $u=Gv$ is a nonzero element of the order cone $\mathcal C_\sigma$ of~\eqref{eq:cone}, and a recession direction exists exactly when $\mathcal S_d\cap\mathcal C_\sigma\ne\{0\}$. In computations we find it by the linear program $D_\sigma v\ge0$, $\ind^\top D_\sigma v\ge1$.

The same argument applies to a mixture of soft and hard labels. A recession direction must then leave the logits of the soft comparisons unchanged and weakly increase the signed logits of the hard ones, so the relevant cone is
\begin{equation}\label{eq:mixedcone}
\mathcal C_{\rm mix}=\{u\in\R^q:\ (BVu)_I=0,\ \diag(\sigma_J)(BVu)_J\ge0\},
\end{equation}
where $I$ is the set of comparisons with soft targets and $J$ the set with targets $0$ or $1$. Appendix~\ref{app:human} uses this cone.

\paragraph{The cone and strongly connected components.}
We orient each comparison from winner to loser. A point of $\mathcal C_\sigma$ assigns scores that weakly decrease along every directed edge. It therefore assigns equal scores along every directed cycle, and hence throughout each strongly connected component. Conversely, if we order the strongly connected components topologically and assign strictly decreasing scores in this order, every inequality between different components holds strictly. After centering within each connected component, the span of $\mathcal C_\sigma$ therefore has dimension equal to the number of strongly connected components minus $c$. In particular, $\mathcal C_\sigma=\{0\}$ exactly when every connected component is strongly connected, and $\mathcal C_\sigma$ has full dimension $q$ exactly when the directed graph is acyclic. The cone is also pointed. If $u$ and $-u$ both lie in $\mathcal C_\sigma$, then $BVu=0$, and $u=0$ because $BV=US$ is injective.

\subsection{Proof of Theorem~\ref{thm:hard}}\label{app:cone-proof}

\begin{restate}{Theorem~\ref{thm:hard}}
Fix the graph and a joint distribution of its votes, independent of the Gaussian design, and let $T$ be the separability width on a nested sequence of widths. For $1\le d\le q$,
\begin{equation}
\Pr(T\le d)=2\,\E_{\sigma}\sum_{j\ge0}v_{q-d+1+2j}(\mathcal C_\sigma),
\end{equation}
and for $d\ge q$, $\Pr(T\le d)=1-\Pr(\mathcal C_\sigma=\{0\})$.
\end{restate}

The main idea is that, given the votes, the estimate is lost exactly when a subspace spanned by Gaussian features meets a fixed cone, and the conic Crofton formula gives the probability of this event. The proof combines four facts.

\emph{(i) Reduction to the cone.} By \S\ref{app:cone-fixed}, a recession direction exists at width $d$ exactly when $\mathcal S_d\cap\mathcal C_\sigma\ne\{0\}$.

\emph{(ii) Law of the subspace.} The entries of $X_d$ are independent standard normal variables and $V$ has orthonormal columns, so $G=V^\top X_d$ has independent standard normal entries, and by assumption it is independent of the votes. For $d\le q$, $G$ has rank $d$ almost surely, and $OG$ has the law of $G$ for every orthogonal matrix $O$. Hence $\mathcal S_d$ is uniformly distributed on the Grassmannian of $d$-dimensional subspaces of $\R^q$. For $d\ge q$, $\mathcal S_d=\R^q$ almost surely.

\emph{(iii) Nesting.} The widths are nested prefixes, so $\mathcal S_1\subseteq\mathcal S_2\subseteq\cdots$, and the event $\{\mathcal S_d\cap\mathcal C_\sigma\ne\{0\}\}$ increases with $d$. Hence $\{T\le d\}=\{\mathcal S_d\cap\mathcal C_\sigma\ne\{0\}\}$.

\emph{(iv) The conic Crofton formula.} For a closed convex cone $\mathcal K\subseteq\R^q$ that is not a linear subspace and a uniformly distributed subspace $\mathcal S$ of dimension $d\le q$, \citet{amelunxen2017cones} show that
\[
\Pr(\mathcal S\cap\mathcal K\ne\{0\})=2\sum_{j\ge0}v_{q-d+1+2j}(\mathcal K).
\]
The cone $\mathcal C_\sigma$ is closed, convex and pointed, so it is a subspace only if it equals $\{0\}$. In that case the intersection is trivial, and the right-hand side also vanishes, because $v_0(\{0\})=1$ and $v_k(\{0\})=0$ for $k\ge1$.

Conditionally on the votes, which are independent of $G$, facts (i)--(iv) give $\Pr(T\le d\mid\sigma)=2\sum_{j\ge0}v_{q-d+1+2j}(\mathcal C_\sigma)$ for $d\le q$ and $\Pr(T\le d\mid\sigma)=\ind\{\mathcal C_\sigma\ne\{0\}\}$ for $d\ge q$. The two expressions agree at $d=q$, because the odd-indexed intrinsic volumes of a closed convex cone that is not a subspace sum to $1/2$. Averaging over the votes proves the theorem. The probability that the estimate exists at every width is $\Pr(T=\infty)=\Pr(\mathcal C_\sigma=\{0\})$. The forecasts of the main text report the lower median, the first $d$ with $\Pr(T\le d)\ge1/2$. \hfill$\square$

\paragraph{Fixed features.}
For fixed features projected as in Corollary~\ref{cor:rp}, the same formula holds with a linearly transformed cone: the covariance of the projected features stretches the order cone, and the formula applies to the stretched cone. The projection is drawn independently of the votes, so the corollary holds conditionally on the observed votes, whatever process generated them.

\begin{corollary}[Fixed features]\label{cor:aniso}
Let $X_d=\Phi Z_d$ with $\rank(B\Phi)=q$, where $Z_d$ holds the first $d$ columns of a standard Gaussian matrix independent of the votes, and let $\Sigma=V^\top\Phi\Phi^\top V$. Then Theorem~\ref{thm:hard} holds with $\mathcal C_\sigma$ replaced by $\Sigma^{-1/2}\mathcal C_\sigma$.
\end{corollary}

\emph{Proof.} The columns of $G=V^\top\Phi Z_d$ are independent $N(0,\Sigma)$ vectors, and $\Sigma$ is positive definite because $\rank(B\Phi)=q$. Hence $G=\Sigma^{1/2}G_0$ with $G_0$ standard Gaussian and independent of the votes, and $\mathcal S_d=\Sigma^{1/2}\mathcal S_d^0$ with $\mathcal S_d^0=\col(G_0)$. Fact (i) uses no distributional assumption, so a recession direction exists at width $d$ exactly when $\mathcal S_d^0\cap\Sigma^{-1/2}\mathcal C_\sigma\ne\{0\}$. The cone $\Sigma^{-1/2}\mathcal C_\sigma=\{u:\diag(\sigma)BV\Sigma^{1/2}u\ge0\}$ is polyhedral and pointed, and facts (ii)--(iv) apply to it and to $\mathcal S_d^0$. \hfill$\square$

A linear isomorphism maps faces to faces of the same dimension, so the Monte Carlo procedure of \S\ref{app:cone-compute} applies after projecting onto $\Sigma^{-1/2}\mathcal C_\sigma$. Equivalently, the separability width can be simulated directly from the features, by drawing nested Gaussian projections and testing for recession by linear programming.

\paragraph{Votes from a teacher coordinate.}
Theorem~\ref{thm:hard} requires votes that are independent of the design. When the votes follow a teacher that is one coordinate of the head, as in Theorem~\ref{thm:motif}, the other coordinates are still independent of the votes, and the same argument gives the exact conditional law after the teacher column is projected out.

\begin{corollary}[Votes from a teacher coordinate]\label{cor:teacherlaw}
Let the node features be standard Gaussian, and let the votes depend on the features only through the first coordinate. Let $h\in\R^q$ be the contrast column of this coordinate, $P$ the orthogonal projection onto $h^\perp$, and $q\ge2$. Conditionally on $(h,\sigma)$, the separability width satisfies $T=1$ if $h\in\mathcal C_\sigma$ or $-h\in\mathcal C_\sigma$, and $T=\infty$ if $\mathcal C_\sigma=\{0\}$. Otherwise, for $2\le d\le q$,
\[
\Pr(T\le d\mid h,\sigma)=2\sum_{j\ge0}v_{q-d+1+2j}(P\mathcal C_\sigma),
\]
where the intrinsic volumes are computed in the $(q-1)$-dimensional space $h^\perp$.
\end{corollary}

\emph{Proof.} Write $G=[h,G_-]$. Given $(h,\sigma)$, the columns of $G_-$ are independent standard Gaussian vectors in $\R^q$, and $\mathcal S_d=\R h+\col(G_-)$. At width one, $\mathcal S_1=\R h$, which meets $\mathcal C_\sigma$ outside the origin exactly when $h$ or $-h$ lies in the cone. If $\mathcal C_\sigma=\{0\}$, no width admits a recession direction. Otherwise, assume that neither $h$ nor $-h$ lies in $\mathcal C_\sigma$. Step~2 of Appendix~\ref{app:motif} shows that $\mathcal S_d\cap\mathcal C_\sigma\ne\{0\}$ exactly when $P\mathcal S_d\cap P\mathcal C_\sigma\ne\{0\}$, and that $P\mathcal C_\sigma$ is a closed pointed polyhedral cone. It is nonzero, because $P\mathcal C_\sigma=\{0\}$ would place the pointed cone $\mathcal C_\sigma$ on the line $\R h$. The subspace $P\mathcal S_d=\col(PG_-)$ is uniformly distributed among the $(d-1)$-dimensional subspaces of $h^\perp$. The conic Crofton formula in dimension $q-1$, with a subspace of dimension $d-1$, gives the stated sum, since $(q-1)-(d-1)+1=q-d+1$. \hfill$\square$

In words, if the teacher direction or its negative lies in the cone, the estimate is lost at width one; otherwise the remaining coordinates behave as in Theorem~\ref{thm:hard} after the teacher direction is projected out. The corollary holds for any finite graph and is the finite-sample counterpart of Theorem~\ref{thm:motif}, whose proof uses the same projection. Its intrinsic volumes can be estimated by the Monte Carlo procedure below, with the projection onto $P\mathcal C_\sigma$ in place of the projection onto $\mathcal C_\sigma$.

\paragraph{Forests.}
For a forest the formula reduces to a classical count. The $m=q$ rows of $B$ are linearly independent, and after a Gaussian projection every set of at most $d$ signed rows is in general position almost surely. Conditionally on the rows, \citet{cover1965dichotomies} counts the sign patterns that a head of width $d$ separates, and for independent fair votes this gives
\[
\Pr(T\le d)=2^{1-m}\sum_{j=0}^{d-1}\binom{m-1}{j},\qquad 1\le d\le m ,
\]
which agrees with Theorem~\ref{thm:hard} combined with Proposition~\ref{prop:fair} below.

\subsection{Computing the intrinsic volumes}\label{app:cone-compute}

\paragraph{Face dimensions.}
For a polyhedral cone $\mathcal C$ and a standard Gaussian vector $g$, the projection $\Pi_{\mathcal C}(g)$ lies in the relative interior of exactly one face of $\mathcal C$, and $v_k(\mathcal C)$ is the probability that this face has dimension $k$ \citep{amelunxen2014edge}. The intrinsic volumes of the order cone are therefore determined by the face dimensions, and the next lemma expresses these dimensions through ties between scores.

\begin{lemma}[Face dimensions of the order cone]\label{lem:face}
Fix the votes and let $u\in\mathcal C_\sigma$. Call a comparison \emph{tight} at $u$ if its two items have equal scores under $Vu$, and let $c_{\rm t}(u)$ be the number of connected components, isolated items included, of the graph formed by the tight comparisons. The face of $\mathcal C_\sigma$ whose relative interior contains $u$ has dimension $c_{\rm t}(u)-c$.
\end{lemma}

\emph{Proof.} Write $\mathcal C_\sigma=\{u:Mu\ge0\}$ with $M=\diag(\sigma)BV$, let $E_{\rm t}$ be the set of comparisons that are tight at $u$, and let $M_{E_{\rm t}}$ be the corresponding rows of $M$. The set $\mathcal E=\{u'\in\mathcal C_\sigma:M_{E_{\rm t}}u'=0\}$ is a face of $\mathcal C_\sigma$ contained in $\ker M_{E_{\rm t}}$. The constraints outside $E_{\rm t}$ hold strictly at $u$, so by continuity a ball around $u$ within $\ker M_{E_{\rm t}}$ lies in $\mathcal C_\sigma$ and hence in $\mathcal E$. Therefore $\mathcal E$ spans $\ker M_{E_{\rm t}}$ and contains $u$ in its relative interior. Since the relative interiors of the faces partition the cone, $\mathcal E$ is the face in question. It remains to compute $\dim\ker M_{E_{\rm t}}$. The map $u'\mapsto Vu'$ is an isomorphism from $\R^q$ onto the centered score vectors, and $M_{E_{\rm t}}u'=0$ states that the two items of every tight comparison have equal scores. Score vectors that are constant on each component of the tight graph form a space of dimension $c_{\rm t}(u)$. Each such component lies inside one component of the comparison graph, so the $c$ centering constraints involve disjoint groups of coordinates and are linearly independent. Hence $\dim\ker M_{E_{\rm t}}=c_{\rm t}(u)-c$. \hfill$\square$

The uncentered count, the number of connected components of the active constraints, is the divergence of the isotonic projection onto a partial order, and its mean is the degrees of freedom of that estimator \citep[Proposition~5.2]{chen2020degrees}. The Crofton formula~\eqref{eq:crofton} uses the full distribution of the count, and the statistical dimension of \S\ref{sec:motif} uses its mean.

\paragraph{Monte Carlo forecast.}
The lemma gives an unbiased estimate of the averaged intrinsic volumes. We draw votes from their distribution, draw Gaussian node scores and center them within components, project the scores onto the order cone, which is an isotonic regression on the partial order of the votes, and record $c_{\rm t}-c$ at the projection. Over $N_{\rm mc}$ draws, the empirical frequency of each value $k$ estimates $\E_\sigma v_k(\mathcal C_\sigma)$ with variance at most $1/(4N_{\rm mc})$. Different connected components occupy orthogonal coordinates, so the face dimensions of the product cone add, and the generating polynomials $\mathcal V_{\mathcal C}(z)=\sum_kv_k(\mathcal C)z^k$ of the components multiply. For votes that are independent across components, the forecast can therefore be computed component by component and combined by convolution, as in \S\ref{sec:hardtests}.

\paragraph{Fair votes.}
For independent fair votes the averaged intrinsic volumes depend on the graph alone. Let $E$ be the set of comparisons, let $c(A)$ be the number of connected components, isolated items included, of the graph that keeps all items and only the comparisons in $A\subseteq E$, and let
\[
\mathcal T(x,y)=\sum_{A\subseteq E}(x-1)^{c(A)-c}(y-1)^{|A|-n+c(A)}
\]
be the Tutte polynomial of the comparison graph.

\begin{restate}{Proposition~\ref{prop:fair}}
Let the $m$ votes be independent, fair and independent of the design. Then
\[
\E_\sigma\mathcal V_{\mathcal C_\sigma}(z)=2^{-m}\sum_{A\subseteq E}z^{\,c(A)-c}=2^{-m}\,\mathcal T(1+z,2),
\]
and the probability that the estimate exists at every width is $\Pr(T=\infty)=2^{-m}\mathcal T(0,2)$, the fraction of orientations in which every connected component is strongly connected.
\end{restate}

\emph{Proof.} The idea is to sum over the two votes of one comparison at a time: the two half-spaces of a comparison have the whole space as union and the tie hyperplane as intersection, so the sum deletes or contracts the comparison. For each comparison $e$ let $\mathcal H_e=\{u:(BVu)_e=0\}$, with closed half-spaces $\mathcal H_e^+$ and $\mathcal H_e^-$, so that $\mathcal C_\sigma=\bigcap_e\mathcal H_e^{\sigma_e}$. Conic intrinsic volumes are valuations \citep{amelunxen2017cones}. For a polyhedral cone $\mathcal C$ and a hyperplane $\mathcal H$ through the origin, the cones $\mathcal C\cap\mathcal H^+$ and $\mathcal C\cap\mathcal H^-$ have union $\mathcal C$ and intersection $\mathcal C\cap\mathcal H$, so
\[
\mathcal V_{\mathcal C\cap\mathcal H^+}+\mathcal V_{\mathcal C\cap\mathcal H^-}=\mathcal V_{\mathcal C}+\mathcal V_{\mathcal C\cap\mathcal H}.
\]
We apply this identity to one comparison at a time, starting from $\R^q$. Each application replaces the sum over the two signs of a comparison by the sum of dropping its constraint and imposing equality. After all $m$ comparisons, $\sum_\sigma\mathcal V_{\mathcal C_\sigma}=\sum_{A\subseteq E}\mathcal V_{\mathcal S_A}$ with $\mathcal S_A=\bigcap_{e\in A}\mathcal H_e$. Through $V$, the subspace $\mathcal S_A$ consists of the centered scores that are constant on each component of the subgraph with edge set $A$. It has dimension $c(A)-c$, and its polynomial is $z^{c(A)-c}$. Dividing by $2^m$ gives the first identity, and the definition of $\mathcal T$ at $y=2$ gives the second. For the last statement, every $\mathcal C_\sigma$ is pointed, and the conic Gauss--Bonnet formula gives $\mathcal V_{\mathcal C}(-1)=0$ for a pointed cone $\mathcal C\ne\{0\}$, whereas $\mathcal V_{\{0\}}(-1)=1$. Hence $\E_\sigma\mathcal V_{\mathcal C_\sigma}(-1)=\Pr(\mathcal C_\sigma=\{0\})=\Pr(T=\infty)$, and by \S\ref{app:cone-fixed} the cone is $\{0\}$ exactly when every component is strongly connected. \hfill$\square$

The proposition sums over all orientations, including cyclic ones, whose cones lie in lower-dimensional subspaces. It builds on two classical results: the count $\mathcal T(0,2)$ of totally cyclic orientations \citep{lasvergnas1977acyclic}, and the expression of the summed intrinsic volumes of the regions of a hyperplane arrangement through its characteristic polynomial \citep[Theorem~6.1]{amelunxen2017cones}. Summed over the acyclic orientations alone, the polynomials are given by the characteristic polynomial of the graphic arrangement \citep[Theorem~5]{klivans2011projection}. The identity also follows from the convolution formula of \citet{kook1999convolution}, which splits an orientation into its totally cyclic part and an acyclic orientation of the contracted graph; our argument is a direct geometric proof that needs neither decomposition. When the votes imply a total order of the $k$ nodes of a component, the cone is a Weyl chamber, with $v_j=\left[{k\atop j+1}\right]/k!$ after centering, where $\left[{k\atop i}\right]$ are the unsigned Stirling numbers of the first kind \citep[Theorem~3.1]{godland2022conic}. The ordered triangle gives $(1/3,1/2,1/6)$.

Three examples illustrate the proposition. For the triangle it gives $(4+3z+z^2)/8$, the mixture of an ordered orientation with probability $3/4$ and the cone $\{0\}$ with probability $1/4$. For larger graphs, cyclic orientations contribute faces of intermediate dimension. On the four-cycle with a chord, the polynomials sum to $14+12z+5z^2+z^3$ over all 32 orientations, against $4+8z+5z^2+z^3$ over the 18 acyclic ones, and 6 orientations never separate. On the complete graph $K_4$ the sums are $38+19z+6z^2+z^3$ and $6+11z+6z^2+z^3$, and 24 of the 64 orientations never separate. Direct enumeration of the orientations, grouped by their strongly connected components, gives the same coefficients. The proposition sums over $2^m$ subsets. For large graphs one samples edge subsets uniformly and records $c(A)-c$, or uses the Monte Carlo procedure above.

%% file: app_teacher.tex
\section{Soft labels from a teacher}\label{app:teacher}

Theorem~\ref{thm:soft} assumes that the targets are independent of the student features. Preference labels come from a reward that is correlated with the features, and a head that can represent this reward might fit the targets without any amplification. This appendix shows when this happens. We assume that the targets depend on the features only through one student coordinate, the teacher coordinate, and we let $h\in\R^q$ be its contrast column, the corresponding column of $G$. The graph optimum splits into its component along $h$ and a remainder,
\begin{equation}\label{eq:split}
a=t\,\bar h+b,\qquad \bar h=h/\norm h,\qquad b\perp h .
\end{equation}

\begin{proposition}[Labels from a teacher]\label{prop:transverse}
Let $q\ge2$ and $\lambda=0$, let the targets lie in $[\eta,1-\eta]$ almost surely for some $\eta>0$, and let them be independent of the other columns of $G$ given $h$. Let $R$ be the test risk under the teacher's preference probability. Then $\E R(\wh_{0,d})<\infty$ for every $d\ne q$, and $\E R(\wh_{0,q})=\infty$ exactly when $\Pr(b\ne0)>0$.
\end{proposition}

The proposition separates the two parts of the graph optimum. The component along $h$ is fitted by the teacher coordinate alone, and it stays bounded. The remainder $b$ must be fitted by the other $d-1$ coordinates, which are independent of the targets, and at $d=q$ it is amplified as in Theorem~\ref{thm:soft}. Exact teacher probabilities give the graph optimum $a=\kappa h$, which lies along $h$, and $b=0$; they are not bounded away from $0$ and $1$, and they are treated directly after the proof. The sampling noise of votes moves the graph optimum off this direction and gives $b\ne0$ with positive probability.

The proof has three parts. Lemma~\ref{lem:testrisk} expresses the test risk of a head under a linear teacher through two numbers, the norm of the head and its coefficient on the teacher coordinate. Theorem~\ref{thm:condlaw} gives the exact joint law of these two numbers at every width, conditionally on the teacher column and the targets. Corollary~\ref{cor:square} specializes this law to $d=q$ and reads off when the expected risk is finite. The appendix closes with two consequences: smoothed votes from a teacher that the student represents produce a remainder $b\ne0$, and exact probabilities from a teacher that the student does not represent still produce the singularity.

\paragraph{Setting.}
We rotate the student coordinates so that the part of the teacher that the student can represent lies along the first coordinate. A new pair has student feature difference $x\sim N(0,2I_d)$ and, independently, a difference $x_0\sim N(0,2)$ in a coordinate that the student does not see. The teacher prefers the first item with probability $\psi(\vartheta)$, where $\vartheta=\kappa x_1+\tau x_0$ with $\kappa,\tau\ge0$. The strength of the represented part is $\kappa$, and that of the omitted part is $\tau$. Let $D=BV$, so that a contrast vector $u$ has logits $Du$. We write $G=[h,G_-]$, where $h\in\R^q$ is the contrast column of the first coordinate and $G_-\in\R^{q\times(d-1)}$ holds the others. Throughout, $\varrho$ is the null-risk function of Appendix~\ref{app:soft}, $c_\pi=1/\sqrt\pi$, and $Z$ denotes a standard normal variable.

\begin{lemma}[Test risk of a head]\label{lem:testrisk}
Let $\xi=2\kappa\,\E\psi'(\sqrt2\bar\kappa Z)$ with $\bar\kappa=(\kappa^2+\tau^2)^{1/2}$. For every head $w$,
\[
R(w)=\E_{x,x_0}\,\ell\big(x^\top w,\psi(\vartheta)\big)=\varrho(\norm w)-\xi\,w_1 ,
\]
and $|\xi|<c_\pi$, so that $(c_\pi-|\xi|)\norm w\le R(w)\le(c_\pi+|\xi|)\norm w+\log2$.
\end{lemma}

In words, the test risk under a teacher is the null risk of Appendix~\ref{app:soft} minus a reward for weight on the teacher coordinate, and the reward never outweighs the null risk.

\emph{Proof.} We write $\ell(z,p)=\log(2\cosh(z/2))-(p-\tfrac12)z$. The first term has expectation $\varrho(\norm w)$, as in Appendix~\ref{app:soft}. For the second term, Gaussian integration by parts gives $\E[x_j(\psi(\vartheta)-\tfrac12)]=\operatorname{Cov}(x_j,\vartheta)\,\E\psi'(\vartheta)$, which equals $2\kappa\,\E\psi'(\vartheta)$ for $j=1$ and zero otherwise, and $\vartheta$ has the law of $\sqrt2\bar\kappa Z$. Moreover $|\xi|=|\E[x_1(\psi(\vartheta)-\tfrac12)]|<\E|x_1|/2=c_\pi$, and the bounds follow from~\eqref{eq:sandwich}. \hfill$\square$

\paragraph{The conditional law.}
The targets depend on the features only through $h$, so conditionally on $(h,y)$ the columns of $G_-$ are independent standard Gaussian vectors. We choose an orthonormal basis of $\R^q$ whose first vector is $\bar h$, and we write $G_-$ in this basis as a row $z^\top\in\R^{1\times(d-1)}$, the coordinates along $\bar h$, above a block $\bar G\in\R^{(q-1)\times(d-1)}$, the coordinates in $\bar h^\perp$. Conditionally on $(h,y)$, the vector $z$ and the block $\bar G$ are independent with standard Gaussian entries. A head $w=(w_1,v)$ produces the contrast vector
\[
Gw=\big(\norm h\,w_1+z^\top v\big)\,\bar h+\bar Gv ,
\]
so the attainable contrast vectors form the space $\R\bar h+\mathcal S_\perp$, where $\mathcal S_\perp=\col(\bar G)\subseteq\bar h^\perp$. The subspace $\mathcal S_\perp$ has dimension $\min(q,d)-1$ almost surely and is uniformly distributed given $(h,y)$. Let
\[
u_d=t_d\,\bar h+b_d,\qquad b_d\in\mathcal S_\perp,
\]
be the unique minimizer of the training loss $\sum_e\ell((Du)_e,y_e)$ over $u\in\R\bar h+\mathcal S_\perp$. For $d\ge q$, $\mathcal S_\perp=\bar h^\perp$ and $u_d$ is the graph optimum, so $t_d=t$ and $b_d=b$ are the components of~\eqref{eq:split}.

\begin{theorem}[Conditional law of the head]\label{thm:condlaw}
Let $q\ge2$, $d\ge1$, targets in $(0,1)$ that are independent of $G_-$ given $h$, and $\lambda=0$. Independently of $(h,y,\mathcal S_\perp)$, let $U\sim\chi_{|d-q|+1}$, $Z\sim N(0,1)$ and $\Omega\sim\chi^2_{(d-q)_+}$ be independent, with $\chi^2_0=0$, and put
\[
r=\frac{\norm{b_d}}U,\qquad \zeta=t_d-rZ .
\]
Then, conditionally on $(h,y,\mathcal S_\perp)$,
\[
\big(\norm{\wh_{0,d}}^2,\ (\wh_{0,d})_1\big)\ \overset{\mathcal D}{=}\ \Big(r^2+\frac{\zeta^2}{\norm h^2+\Omega},\ \frac{\norm h\,\zeta}{\norm h^2+\Omega}\Big),
\]
and $R(\wh_{0,d})$ has the conditional law of $\varrho\big(\norm{\wh_{0,d}}\big)-\xi(\wh_{0,d})_1$.
\end{theorem}

The three random variables have direct meanings. The variable $r$ is the norm of the coefficients that the other $d-1$ coordinates need in order to produce the remainder $b_d$. It has the same chi law as in Theorem~\ref{thm:soft}, now in dimension $q-1$ with $d-1$ coordinates. The variable $Z$ describes how these coefficients leak into the teacher direction, and $\Omega$ is the extra freedom that coordinates beyond $q$ provide for absorbing this leakage.

\emph{Proof.} By Step~1 of Appendix~\ref{app:soft}, the optimum $u_d$ exists and is unique. A head attains it exactly when
\[
\bar Gv=b_d\qquad\text{and}\qquad \norm h\,w_1+z^\top v=t_d .
\]
We write $v=v_0+v_\perp$, where $v_0=\bar G^+b_d$ is the minimum-norm solution of $\bar Gv=b_d$, which lies in the row space of $\bar G$, and $v_\perp\in\ker\bar G$. The minimum-norm head minimizes $w_1^2+\norm{v_\perp}^2$ subject to the single linear constraint $\norm h\,w_1+z_\perp^\top v_\perp=t_d-z^\top v_0$, where $z_\perp$ is the projection of $z$ onto $\ker\bar G$. The minimizer of $\alpha_1^2+\norm{\beta}^2$ subject to $\gamma_1\alpha_1+\gamma^\top\beta=s$ is $s(\gamma_1,\gamma)/(\gamma_1^2+\norm\gamma^2)$, with value $s^2/(\gamma_1^2+\norm\gamma^2)$. Hence
\[
\norm{\wh_{0,d}}^2=\norm{v_0}^2+\frac{(t_d-z^\top v_0)^2}{\norm h^2+\norm{z_\perp}^2},\qquad
(\wh_{0,d})_1=\frac{\norm h\,(t_d-z^\top v_0)}{\norm h^2+\norm{z_\perp}^2}.
\]
It remains to identify the laws of $\norm{v_0}$, $z^\top v_0$ and $\norm{z_\perp}^2$ given $(h,y,\mathcal S_\perp)$.

First, $\norm{v_0}^2=b_d^\top(\bar G\bar G^\top)^+b_d$. For $d\ge q$, $\bar G$ has full row rank $q-1$, and Step~2 of Appendix~\ref{app:soft}, applied in dimension $q-1$ with $d-1$ columns, gives $\norm{v_0}^2\overset{\mathcal D}{=}\norm{b_d}^2/\chi^2_{d-q+1}$. For $d<q$, we write $\bar G=Q\bar W^{1/2}$ with a frame $Q$ spanning $\mathcal S_\perp$. Given $\mathcal S_\perp$, the matrix $\bar W$ is Wishart and independent of the frame, and Step~3 gives $\norm{v_0}^2\overset{\mathcal D}{=}\norm{b_d}^2/\chi^2_{q-d+1}$. In both cases $\norm{v_0}\overset{\mathcal D}{=}r$, and the chi variable $U$ is independent of $(h,y,\mathcal S_\perp)$. If $b_d=0$ or $d=1$, both sides vanish.

Second, $z$ is a standard Gaussian vector independent of $\bar G$. Its component along $v_0\in\operatorname{row}(\bar G)$ gives $z^\top v_0\overset{\mathcal D}{=}\norm{v_0}Z$. Its projection $z_\perp$ onto $\ker\bar G$, which is orthogonal to $v_0$, is independent of this component and has squared norm $\chi^2_{\dim\ker\bar G}$. Since $\dim\ker\bar G=(d-1)-\min(q-1,d-1)=(d-q)_+$, this is the law of $\Omega$. The law of $z^\top v_0/\norm{v_0}$ does not depend on $\bar G$, so $Z$ is independent of $U$. Substituting these laws gives the joint law, and Lemma~\ref{lem:testrisk} gives the risk. \hfill$\square$

\paragraph{The square width.}
At $d=q$ the extra freedom vanishes, $\Omega=0$, the chi variable has one degree of freedom, $U=|Z_0|$ with $Z_0\sim N(0,1)$, and $(t_d,b_d)=(t,b)$. The law of Theorem~\ref{thm:condlaw} becomes
\[
\norm{\wh_{0,q}}^2\overset{\mathcal D}{=}r^2+\frac{(t-rZ)^2}{\norm h^2},\qquad r=\frac{\norm b}{|Z_0|}.
\]
A large norm requires a small $|Z_0|$, which occurs with probability proportional to its size, and this produces a tail of order $1/x$ whenever $b\ne0$.

\begin{corollary}[Remainder at the square width]\label{cor:square}
Let $d=q\ge2$. Almost surely,
\[
\lim_{x\to\infty}x\,\Pr\big\{R(\wh_{0,q})>x\mid h,y\big\}=\frac{\sqrt2}{\pi}\,\norm b\,\E_Z\sqrt{1+Z^2/\norm h^2}.
\]
If the targets lie in $[\eta,1-\eta]$ almost surely for some $\eta>0$, then $\E R(\wh_{0,d})<\infty$ for every $d\ne q$, and $\E R(\wh_{0,q})=\infty$ exactly when $\Pr(b\ne0)>0$.
\end{corollary}

The second statement is Proposition~\ref{prop:transverse}.

\emph{Proof.} Let $\Upsilon(Z)=c_\pi\sqrt{1+Z^2/\norm h^2}+\xi Z/\norm h$, which is positive because $|\xi|<c_\pi$. By Lemma~\ref{lem:testrisk} and the reverse triangle inequality applied to the vector $(r,(t-rZ)/\norm h)$,
\[
\big|R(\wh_{0,q})-r\,\Upsilon(Z)\big|\le\log2+(c_\pi+|\xi|)\,|t|/\norm h ,
\]
and the right-hand side is a constant given $(h,y)$. For $v\ge0$, $x\Pr(|Z_0|<v/x)\to\sqrt{2/\pi}\,v$ as $x\to\infty$, and the left-hand side is at most $\sqrt{2/\pi}\,v$ for every $x$. Dominated convergence with $v=\norm b\,\Upsilon(Z)$, together with the constant shift of the threshold allowed by the display, gives $x\Pr\{R>x\mid h,y\}\to\sqrt{2/\pi}\,\norm b\,\E\Upsilon(Z)$. The odd term of $\Upsilon$ integrates to zero, which gives the stated constant.

For the second statement, the attained loss is at most $\log2$, so~\eqref{eq:coercive} bounds every restricted optimum: $\norm{u_d}\le m\log2/(\eta s_q)$, and hence $|t_d|$ and $\norm{b_d}$ are bounded uniformly. At $d=q$, if $\Pr(b\ne0)>0$, the conditional tail of order $1/x$ on this event makes the conditional mean, and therefore the mean, infinite. If $b=0$ almost surely, then $\norm{\wh_{0,q}}=|t|/\norm h$, which is integrable because $|t|$ is bounded and $\norm h\sim\chi_q$ has $\E\norm h^{-1}<\infty$ for $q\ge2$; Lemma~\ref{lem:testrisk} then gives a finite risk. At $d\ne q$, Theorem~\ref{thm:condlaw} gives $\norm{\wh_{0,d}}\le r+(|t_d|+r|Z|)/\norm h$. Here $\E U^{-1}<\infty$ because $U$ has $|d-q|+1\ge2$ degrees of freedom, $\E\norm h^{-1}<\infty$, $U$ and $Z$ are independent of $h$, and the numerators are bounded. The norm is therefore integrable, and by Lemma~\ref{lem:testrisk} so is the risk. \hfill$\square$

\paragraph{Rank one.}
The condition $q\ge2$ is needed. For $q=1$ the contrast space is a line, $G=(h,z^\top)$ is a single row, and the minimum-norm head is $\wh=aG^\top/\norm G^2$ with $\norm{\wh}=|a|/\norm G$. At $d=1$ this is $|a|/|h|$ with $h\sim N(0,1)$. Its mean is infinite for every fixed $a\ne0$, and it is finite when $a=\kappa h$, as for exact teacher probabilities.

\paragraph{Exact teacher probabilities.}
If the targets are the exact teacher probabilities $y=\psi(D\kappa h)$ and $\tau=0$, every width attains the teacher logits, the graph optimum is $a=\kappa h$, and $b=0$. These targets are not bounded away from $0$ and $1$, so Proposition~\ref{prop:transverse} does not apply to them, and a direct argument gives a stronger conclusion. The head $\kappa e_1$ attains the optimal logit of every comparison, so it minimizes the training loss at every width $d\ge1$, the teacher direction being the first student coordinate, and the minimum-norm minimizer satisfies $\norm{\wh_{0,d}}\le\kappa$. By Lemma~\ref{lem:testrisk}, $R(\wh_{0,d})\le\varrho(\kappa)+|\xi|\kappa$ at every width $d$, including $d=q$.

\paragraph{Smoothed votes produce a remainder.}
Let each vote, drawn from the teacher, be smoothed to $\epsilon$ or $1-\epsilon$ with $0<\epsilon<1/2$, so that $y=\tfrac12\ind+(\tfrac12-\epsilon)\sigma$. Given the orientation $\sigma$, the targets and hence the graph optimum $a(\sigma)$ are fixed. Take an orientation induced by strictly ordered node scores $s$. Then $s^\top B^\top(y-\tfrac12\ind)=(\tfrac12-\epsilon)\sum_e|(Bs)_e|>0$, so $a(\sigma)\ne0$ by Step~1 of Appendix~\ref{app:soft}. Such an orientation has positive probability given any finite $h$. On this event, $b=0$ would require $h$ to lie on the line spanned by $a(\sigma)$. Given $\sigma$, the conditional law of $h$ has a density with respect to Lebesgue measure on $\R^q$, because its Gaussian density is multiplied by vote probabilities that are positive, and a line has Lebesgue measure zero for $q\ge2$. Hence $\Pr(b\ne0)>0$, and by Corollary~\ref{cor:square} smoothed votes produce the singularity at $d=q$ even when the student represents the teacher.

\paragraph{A teacher direction that the student does not represent.}
On the benchmark of \S\ref{sec:frozen}, the student coordinates are random projections, and they do not contain the teacher direction. Exact teacher probabilities then also produce the singularity, because the omitted part of the teacher acts like a target that is independent of the student.

\begin{corollary}[Teacher with an omitted coordinate]\label{cor:omitted}
Let $d=q\ge1$ and $y=\psi\big(D(\kappa h+\tau h_0)\big)$, where $h_0\sim N(0,I_q)$ is the contrast column of the omitted coordinate, independent of $G$. Then
\[
\wh_{0,q}\overset{\mathcal D}{=}\kappa e_1+\tau\,g/|Z|,\qquad
\lim_{x\to\infty}x\,\Pr\{R(\wh_{0,q})>x\}=\frac{2\tau}{\pi}\,\frac{\Gamma((q+1)/2)}{\Gamma(q/2)},
\]
where $g\sim N(0,I_q)$ and $Z\sim N(0,1)$ are independent.
\end{corollary}

\emph{Proof.} Each comparison loss attains its minimum at the teacher logit, so the graph optimum is $a=\kappa h+\tau h_0$. Since $G$ is invertible almost surely, $\wh_{0,q}=G^{-1}a=\kappa e_1+\tau G^{-1}h_0$. The kernel of the $q\times(q+1)$ Gaussian matrix $[G,h_0]$ is a uniformly distributed line, by rotational invariance from the right, and it is spanned by $(G^{-1}h_0,-1)$. A uniformly distributed unit vector is a normalized Gaussian vector, so taking ratios gives $G^{-1}h_0\overset{\mathcal D}{=}g/|Z|$. For the risk, let $\Upsilon(g)=c_\pi\norm g-\xi g_1\ge0$. Then $|R(\kappa e_1+\tau g/|Z|)-\tau\Upsilon(g)/|Z||\le\log2+(c_\pi+|\xi|)\kappa$, and the argument of Corollary~\ref{cor:square} gives the coefficient $\sqrt{2/\pi}\,\tau\,\E\Upsilon(g)$. Finally $\E g_1=0$ and $\E\norm g=\sqrt2\,\Gamma((q+1)/2)/\Gamma(q/2)$. \hfill$\square$

The tail depends on the graph only through $q$. In the experiments of Appendix~\ref{app:mechanism}, adding the teacher direction to the student coordinates removed the peak for exact probabilities and kept it for smoothed votes, as Corollaries~\ref{cor:square} and~\ref{cor:omitted} predict.

%% file: app_motif.tex
\section{The phase transition for repeated motifs}\label{app:motif}

This appendix proves Theorem~\ref{thm:motif}, compares the triangle with the path, and tests the theorem on simulated designs.

\begin{restate}{Theorem~\ref{thm:motif}}
The setting is that of \S\ref{sec:motif}. Let $d/q\to\alpha\in(0,1)$ as $N\to\infty$, and define
\[
\alpha_c=\frac1{q_0}\,\inf_{t\in\R}\ \E\,\operatorname{dist}^2(g-th,\mathcal C).
\]
The probability that the maximum-likelihood estimate exists tends to one if $\alpha<\alpha_c$ and to zero if $\alpha>\alpha_c$.
\end{restate}

The proof follows the heuristic of \S\ref{sec:motif}. Removing the teacher column turns the existence of the estimate into the question whether a uniformly random subspace meets a fixed cone (Steps 1 and 2). The approximate kinematic formula of \citet{amelunxen2014edge} answers this question in terms of the statistical dimension of the projected cone (Step 5), and a law of large numbers shows that the normalized mean squared distance $\Delta_N/q$ converges to $\alpha_c$ (Steps 3 and 4).

\paragraph{Special cases.}
Two special cases connect the theorem to classical results. When the motif is a single edge, the copies are independent pairs, and $\alpha_c$ is the threshold of \citet{candes2020phase} without intercept, at logit standard deviation $\sqrt2\kappa$. Without a teacher the infimum is attained at $t=0$. For disjoint pairs the cone is then a half-line with $\delta=1/2$, which gives the value $\alpha_c=1/2$ of \citet{cover1965dichotomies}.

\paragraph{Setting and notation.}
The motif has rank $q_0$ and an injective contrast logit map $D_0=B_0V_0$. There are $N$ vertex-disjoint copies with independent standard Gaussian node features, no intercept is fitted, and the teacher acts on the first feature coordinate with strength $\kappa\in[0,\infty)$. In copy $i$, let $h_i\sim N(0,I_{q_0})$ be the contrast column of the first coordinate. Conditionally on $h_i$, each comparison $e$ of copy $i$ receives an independent vote $\sigma_{ie}\in\{-1,1\}$ with $\Pr(\sigma_{ie}=1\mid h_i)=\psi(\kappa(D_0h_i)_e)$, and the copies are independent. The order cone of copy $i$ is $\mathcal C_i=\{u\in\R^{q_0}:\diag(\sigma_i)D_0u\ge0\}$. We use the following notation.
\begin{itemize}\setlength{\itemsep}{1pt}
\item $h=(h_1,\dots,h_N)\in\R^q$ is the stacked teacher column, $q=Nq_0$, and $\mathcal C=\prod_i\mathcal C_i$ is the order cone of the whole graph.
\item $\mathcal I_N$ is the information generated by $(h_i,\sigma_i)_{i\le N}$.
\item $P$ is the orthogonal projection onto $h^\perp$, a subspace of dimension $q-1$.
\item $G=[h,G_-]$ holds the contrast columns of the first $d$ coordinates, and $\mathcal S_d=\col(G)$. Given $\mathcal I_N$, the columns of $G_-$ are independent standard Gaussian vectors in $\R^q$.
\item $g=(g_1,\dots,g_N)$ is an auxiliary standard Gaussian vector in $\R^q$, independent of everything else, and $(h_*,\sigma_*,\mathcal C_*,g_*)$ denotes a generic copy, so that $\alpha_c=q_0^{-1}\inf_t\E\operatorname{dist}^2(g_*-th_*,\mathcal C_*)$.
\end{itemize}
The statistical dimension of a closed convex cone $\mathcal K$ in a Euclidean space $E$ is $\delta(\mathcal K)=\E\norm{\Pi_{\mathcal K}(g_E)}^2$ for a standard Gaussian vector $g_E$ in $E$, and Moreau's decomposition gives $\delta(\mathcal K)=\dim E-\E\operatorname{dist}^2(g_E,\mathcal K)$.

\paragraph{Step 1: existence as a hitting event.}
By Appendix~\ref{app:cone-fixed}, which uses no distributional assumption, a finite unregularized fit exists at width $d$ exactly when $\mathcal S_d\cap\mathcal C=\{0\}$. Two events are exceptional. If $\R h\cap\mathcal C\ne\{0\}$, recession begins at width one, and if $\mathcal C=\{0\}$, it never begins. We show at the end of the proof that both events have vanishing probability.

\paragraph{Step 2: projection off the teacher column.}
Outside the exceptional events, $\mathcal S_d\cap\mathcal C\ne\{0\}$ exactly when $P\mathcal S_d\cap P\mathcal C\ne\{0\}$. Indeed, a nonzero $x\in\mathcal S_d\cap\mathcal C$ gives $Px\in P\mathcal S_d\cap P\mathcal C$, and $Px\ne0$ because $x\notin\R h$. Conversely, if $Px=Py\ne0$ with $x\in\mathcal S_d$ and $y\in\mathcal C$, then $y-x\in\R h\subseteq\mathcal S_d$, so $y$ is a nonzero point of $\mathcal S_d\cap\mathcal C$. The cone $P\mathcal C$ is polyhedral, hence closed. It is also pointed. If $Pc=-Pc'\ne0$ with $c,c'\in\mathcal C$, then $c+c'\in\R h\cap\mathcal C=\{0\}$, so $c=-c'$, and $c=0$ because $\mathcal C$ is pointed, which contradicts $Pc\ne0$. Finally, $P\mathcal S_d=\col(PG_-)$, and the columns of $PG_-$ are independent standard Gaussian vectors in $h^\perp$. Given $\mathcal I_N$, the subspace $P\mathcal S_d$ is therefore uniformly distributed among the $(d-1)$-dimensional subspaces of $h^\perp$. This step holds for any finite graph, and with the conic Crofton formula it gives Corollary~\ref{cor:teacherlaw}.

\paragraph{Step 3: the statistical dimension of the projected cone.}
Let
\[
\Delta_N=\E\big[\operatorname{dist}^2(Pg,P\mathcal C)\,\big|\,\mathcal I_N\big],
\]
so that $\delta(P\mathcal C)=q-1-\Delta_N$ by Moreau's decomposition in $h^\perp$, since $Pg$ is standard Gaussian there. For every $c\in\mathcal C$ and $t\in\R$, $\norm{g-c-th}\ge\norm{P(g-c)}$, with equality for the value of $t$ that removes the component along $h$. Hence $\operatorname{dist}(Pg,P\mathcal C)=\operatorname{dist}(g,\mathcal C+\R h)$, and because $\mathcal C$ is a product of the cones of the copies,
\begin{equation}\label{eq:deltaN}
\Delta_N=\E\Big[\inf_{t\in\R}\sum_{i=1}^N\operatorname{dist}^2(g_i-th_i,\mathcal C_i)\,\Big|\,\mathcal I_N\Big].
\end{equation}
The coefficient $t$ is shared by all copies, and the distance is minimized separately within each copy.

\paragraph{Step 4: a law of large numbers for $\Delta_N$.}
Let $f_i(t)=\operatorname{dist}^2(g_i-th_i,\mathcal C_i)$, $\Theta_N(t)=N^{-1}\sum_if_i(t)$, $\Theta(t)=\E f_1(t)$ and $\Theta_N^*=\inf_t\Theta_N(t)$, so that $\Delta_N/N=\E[\Theta_N^*\mid\mathcal I_N]$ and $q_0\alpha_c=\inf_t\Theta(t)$. The triples $(g_i,h_i,\sigma_i)$ are independent and identically distributed. We show that $\Theta_N^*\to q_0\alpha_c$ in $L^1$, in three parts.

\emph{(a) Uniform convergence on compact sets.} Fix $t_0>0$. Because $0\in\mathcal C_i$ and $\operatorname{dist}(\cdot,\mathcal C_i)$ is $1$-Lipschitz, for $t,t'\in[-t_0,t_0]$,
\[
|f_i(t)-f_i(t')|\le\Lambda_i|t-t'|,\qquad \Lambda_i=2\norm{h_i}\big(\norm{g_i}+t_0\norm{h_i}\big),
\]
and $\E\Lambda_1<\infty$. The strong law of large numbers holds almost surely at every rational $t\in[-t_0,t_0]$ and for the averages of $\Lambda_i$. On a grid of spacing $1/k$, $\sup_{|t|\le t_0}|\Theta_N(t)-\Theta(t)|$ is at most the largest error on the grid plus $k^{-1}(N^{-1}\sum_i\Lambda_i+\E\Lambda_1)$, so its limit superior is at most $2k^{-1}\E\Lambda_1$ almost surely. Letting $k\to\infty$ gives uniform almost sure convergence on $[-t_0,t_0]$.

\emph{(b) Localization of the shared coefficient.} Large values of $|t|$ are never competitive. Fix a comparison $e$ of the motif. Almost surely $(D_0h_i)_e\ne0$, and given $h_i$ both signs of the vote on $e$ have positive probability. If $\sigma_{ie}(D_0h_i)_e<0$, then $h_i\notin\mathcal C_i$, and if $\sigma_{ie}(D_0h_i)_e>0$, then $-h_i\notin\mathcal C_i$. Each of these events has positive probability, so
\[
\beta_\pm=\E\operatorname{dist}^2(\mp h_1,\mathcal C_1)>0 .
\]
The two events can occur separately: for a single-edge motif the cone is a half-line, and one of $\pm h_i$ always lies in it. The triangle inequality, the homogeneity of the cone and the inequality $(x-y)_+^2\ge x^2/2-y^2$ for $x,y\ge0$ give
\[
f_i(t)\ge\tfrac12t^2\operatorname{dist}^2\big(-\operatorname{sgn}(t)h_i,\mathcal C_i\big)-\norm{g_i}^2 .
\]
Averaging, $\Theta_N(t)\ge\frac12t^2\beta_{N,\pm}-\bar g_N$, where $\beta_{N,\pm}\to\beta_\pm$ and $\bar g_N=N^{-1}\sum_i\norm{g_i}^2\to q_0$ almost surely. Since $\Theta_N(0)\le\bar g_N$, every $t$ with $\Theta_N(t)\le\Theta_N(0)$ satisfies $t^2\le4\bar g_N/\beta_{N,\pm}$. With $t_0^2=1+16q_0/\min(\beta_+,\beta_-)$, all near-minimizers of $\Theta_N$ eventually lie in $[-t_0,t_0]$ almost surely, and the same bound localizes the minimizers of $\Theta$. Together with (a), this gives $\Theta_N^*\to q_0\alpha_c$ almost surely.

\emph{(c) Convergence in mean.} The infimum is measurable because $\Theta_N$ is continuous and the infimum may be taken over rational $t$. Since $0\le\Theta_N^*\le\bar g_N$ and $\E\bar g_N^2\le\E\norm{g_1}^4<\infty$, the family $(\Theta_N^*)$ is uniformly integrable, and $\Theta_N^*\to q_0\alpha_c$ in $L^1$. Conditional expectation is a contraction in $L^1$, so
\[
\E\big|\Delta_N/N-q_0\alpha_c\big|\le\E\big|\Theta_N^*-q_0\alpha_c\big|\longrightarrow0,
\]
and $\Delta_N/q\to\alpha_c$ in probability. The limit lies in $(0,1)$. It is positive because $\Theta$ is continuous and coercive and $\Theta(t)>0$ for every $t$, since $\mathcal C_1$ is a proper cone and $g_1$ has full support given $(h_1,\sigma_1)$. It is below one because $\Theta(0)=q_0-\E\delta(\mathcal C_1)<q_0$, as $\mathcal C_1\ne\{0\}$ with positive probability.

\paragraph{Step 5: the approximate kinematic formula.}
\citet[Theorem~I]{amelunxen2014edge} prove the following. Let $\mathcal K$ be a closed convex cone in a Euclidean space of dimension $D$, let $\mathcal S$ be a uniformly distributed subspace of dimension $k$, and let $a_\epsilon=\sqrt{8\log(4/\epsilon)}$ for $\epsilon\in(0,1)$. If $\delta(\mathcal K)+k\le D-a_\epsilon\sqrt D$, then $\Pr(\mathcal K\cap\mathcal S\ne\{0\})\le\epsilon$, and if $\delta(\mathcal K)+k\ge D+a_\epsilon\sqrt D$, then $\Pr(\mathcal K\cap\mathcal S\ne\{0\})\ge1-\epsilon$. We apply this result conditionally on $\mathcal I_N$, on the nonexceptional event, in the space $h^\perp$ with $D=q-1$, $\mathcal K=P\mathcal C$, $\mathcal S=P\mathcal S_d$ and $k=d-1$. By Step 3, $\delta(\mathcal K)+k=(q-1-\Delta_N)+(d-1)$, so the first condition reads $d-1\le\Delta_N-a_\epsilon\sqrt{q-1}$ and the second $d-1\ge\Delta_N+a_\epsilon\sqrt{q-1}$.

Suppose $\alpha<\alpha_c$. Since $d/q\to\alpha$, $\Delta_N/q\to\alpha_c$ in probability and $a_\epsilon\sqrt{q-1}/q\to0$, the first condition holds with probability tending to one, and on it the conditional probability of recession at width $d$ is at most $\epsilon$. If $\alpha>\alpha_c$, the second condition holds with probability tending to one, and the conditional probability of recession is at least $1-\epsilon$.

It remains to bound the exceptional events. They require $h_i\in\mathcal C_i$ for all $i$, or $-h_i\in\mathcal C_i$ for all $i$, or $\mathcal C_i=\{0\}$ for all $i$. In a single copy each of the three events has probability strictly below one: the first two by part (b), and the third because a strict ordering of the motif's nodes induces, with positive probability, an orientation with a nonzero cone. By independence across copies, the exceptional events have probability at most the sum of the $N$th powers of these three probabilities, which tends to zero. Hence the probability that the estimate exists is at least $1-\epsilon-o(1)$ if $\alpha<\alpha_c$ and at most $\epsilon+o(1)$ if $\alpha>\alpha_c$. Letting $\epsilon\downarrow0$ proves the theorem. \hfill$\square$

\subsection{Two matched designs}

The triangle and the path of \S\ref{sec:motif} have equal numbers of items, votes and rank and different thresholds.

\begin{corollary}[Two matched designs]\label{cor:matched}
The triangle and the three-node path whose second edge is voted on twice, independently, both have three votes, three nodes and rank two. Their critical ratios at zero signal are $11/16$ and $5/8$, and the first remains strictly larger than the second for all sufficiently small $\kappa>0$. For a single-edge motif, $\alpha_c$ is the Cand\`es--Sur threshold without intercept at logit standard deviation $\sqrt2\kappa$.
\end{corollary}

\emph{Proof.} For a single edge, $D_0=\sqrt2$. Multiplication by $\sigma$ maps the cone onto the positive half-line, and $\sigma g$ is standard Gaussian given $(h,\sigma)$, so the objective becomes $\E[(Z-t\sigma h)_-^2]$ with $x_-=\max(-x,0)$, which is the Cand\`es--Sur objective without intercept. At zero signal on any motif, $g-th$ has the law of $\sqrt{1+t^2}\,g$ independently of $\mathcal C$, so the infimum is attained at $t=0$ and $\alpha_c=1-\E\delta(\mathcal C)/q_0$.

A planar wedge of angle $\theta\in(0,\pi)$ has $v_2=\theta/(2\pi)$ and $v_1=1/2$, since each of its two boundary rays contributes $1/4$, so $\delta=1/2+\theta/\pi$. A ray has $\delta=1/2$. For the triangle, two of the eight equally likely orientations are cyclic and give the zero cone. The other six are the congruent ordering chambers of the plane of centered scores, each of angle $\pi/3$. Hence $\E\delta(\mathcal C)=\frac34\cdot\frac56=\frac58$. For the path, the repeated votes disagree with probability $1/2$, which leaves a ray. When they agree, the four equally likely orientations of the two distinct edges give four chambers whose angles sum to $2\pi$, so their mean statistical dimension is $1/2+2\pi/(4\pi)=1$. Hence $\E\delta(\mathcal C)=\frac12\cdot\frac12+\frac12\cdot1=\frac34$. Subtracting half of each mean from one gives $11/16$ and $5/8$.

For small $\kappa>0$, the conditional probability of each orientation given $h$ is a finite product of continuous logistic probabilities. Summing over the finitely many orientations and dominating by Gaussian moments shows that $\Theta_\kappa(t)=\E\operatorname{dist}^2(g-th,\mathcal C)$ is jointly continuous in $(\kappa,t)$ on bounded sets, and that $\beta_\pm$ are continuous in $\kappa$. Both are positive at $\kappa=0$ and stay bounded away from zero nearby, so the quadratic lower bound of part (b) confines the minimizers for all $\kappa$ in a neighborhood of zero to one compact interval. The minimum values therefore vary continuously in $\kappa$, and the gap $11/16-5/8=1/16$ persists for small $\kappa>0$. \hfill$\square$

\subsection{Fair votes and random subgraphs}\label{app:motif-simple}

\begin{restate}{Corollary~\ref{cor:halfrank}}
Let $A$ keep each comparison of the motif independently with probability $1/2$, and let $B_A$ be the incidence matrix of the kept comparisons. For $\kappa=0$, $\alpha_c=\E_A[\operatorname{rank}B_A]/q_0$.
\end{restate}

\emph{Proof.} At $\kappa=0$, $\alpha_c=1-\E\,\delta(\mathcal C)/q_0$ (proof of Corollary~\ref{cor:matched}). Since $\delta=\sum_k k\,v_k=\mathcal V_{\mathcal C}'(1)$, Proposition~\ref{prop:fair} applied to the motif gives $\E\,\delta(\mathcal C)=2^{-m_0}\sum_{A}(c(A)-c_0)=\E_A[c(A)-c_0]$, with $c_0$ the number of connected components of the motif. The rank of $B_A$ is $n_0-c(A)$ and $q_0=n_0-c_0$, so $q_0-\E_A[c(A)-c_0]=\E_A[\operatorname{rank}B_A]$. \hfill$\square$

For a single comparison the corollary gives $\alpha_c=1/2$, the threshold of \citet{candes2020phase} without signal.

Corollary~\ref{cor:halfrank} reduces the critical ratio at zero signal to an average over the $2^{m_0}$ subsets of the comparisons. A triangle with a path of two edges attached at one corner and a four-cycle with one pendant edge both have five items, five comparisons, rank four and degrees $(3,2,2,2,1)$. Each has one cycle, so the expected ranks are $5/2-1/8$ and $5/2-1/16$, and the critical ratios are $19/32$ and $39/64$. We enumerated all connected simple graphs on at most six items with at most eight comparisons. Among pairs with equal numbers of items and comparisons, equal rank and equal degree sequences, the largest difference in $\alpha_c$ was $433/640-13/20=0.027$, for seven comparisons on six items. Repeated comparisons of one pair, as in the doubled path, separate the thresholds more strongly than any such pair.

\subsection{Simulations with a teacher}\label{app:motif-sim}

\begin{figure*}[t]
\centering
\includegraphics[width=\linewidth]{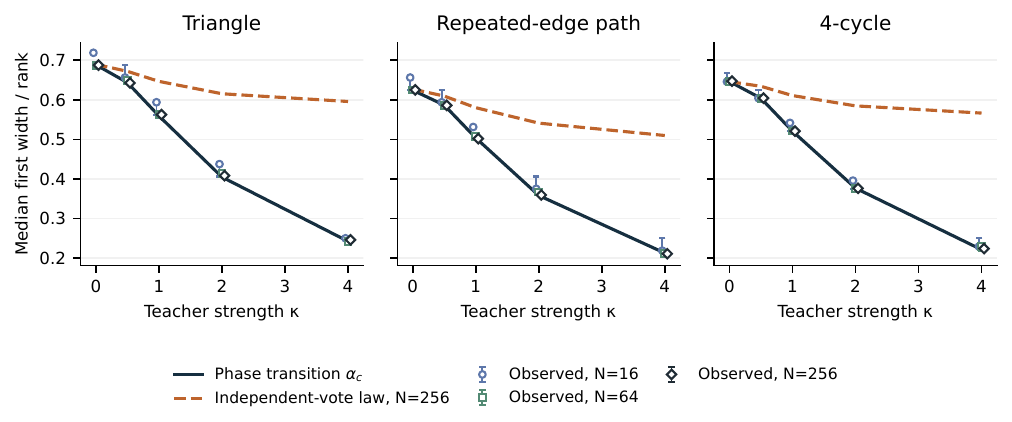}
\caption{\textbf{Votes from a teacher move the threshold, and Theorem~\ref{thm:motif} tracks the move.} Median separability width over rank against teacher strength $\kappa$ (400 Gaussian designs per point; bars: intervals for the median). Solid: $\alpha_c$ of Theorem~\ref{thm:motif}. Dashed: the law of Theorem~\ref{thm:hard} for votes independent of the features with the realized orientations, $N=256$.}
\label{fig:teachersignal}
\end{figure*}

Theorem~\ref{thm:motif} is a statement about $N\to\infty$. These simulations ask how well its critical width forecasts the median separability width at moderate $N$, and how much a teacher moves the threshold away from the law of Theorem~\ref{thm:hard} for independent votes.

\paragraph{Design.}
We simulated three motifs: the triangle, the three-node path whose second edge carries two independent votes, and the four-cycle, with $q_0=2$, $2$ and $3$. For every motif, teacher strength $\kappa\in\{0,0.5,1,2,4\}$ and number of copies $N\in\{16,64,256\}$ we drew 400 designs, 18,000 in total. Node features are independent standard Gaussian vectors along a full nested sequence of coordinates, and the votes follow the teacher of Theorem~\ref{thm:motif} on the first coordinate. In each design, the separability width is the first width at which the linear program of Appendix~\ref{app:cone-fixed} is feasible, and every design reached it at some $d\le q$.

\paragraph{Forecasts.}
We compare four forecasts of the median separability width. The first is the critical width $\alpha_cNq_0$ of Theorem~\ref{thm:motif}, used without rounding. We computed $\alpha_c$ by minimizing over $t$ the Monte Carlo average of $\operatorname{dist}^2(g-th,\mathcal C)$ over 160,000 independent copies; at $\kappa=2$ this gives $0.405$ for the triangle and $0.358$ for the path. The second is the law of Theorem~\ref{thm:hard} for votes independent of the features, evaluated with the joint distribution of the orientations of each motif under the vote model, estimated from independent Monte Carlo samples. Figure~\ref{fig:teachersignal} uses instead the orientation frequencies realized in the 400 designs, which changes this forecast by one width in 9 of the 45 configurations and leaves it unchanged in the others. It combines the intrinsic volumes of the corresponding cones across the $N$ copies by convolution and reports the median of the resulting distribution. This forecast keeps the dependence among the votes of a motif and ignores their dependence on the features. The third is a constant, fitted on one of the sets $\{0,1,4\}$ and $\{0.5,2\}$ of teacher strengths and evaluated on the other. The fourth is the rank $q$.

\paragraph{Results.}
Table~\ref{tab:teacherfull} lists all 45 configurations, Table~\ref{tab:teacher} summarizes the twelve configurations with $\kappa>0$, and Figure~\ref{fig:teachersignal} shows the medians against $\kappa$. The critical width tracks the median separability width in every configuration, and its error shrinks as $N$ grows. Over the twelve configurations with $\kappa>0$, the mean absolute difference between the observed ratio $T/(Nq_0)$ and $\alpha_c$ was 0.016, 0.004 and 0.002 at $N=16$, 64 and 256. The law for votes independent of the features is exact at $\kappa=0$, and it overestimates $T$ in each of the 36 configurations with $\kappa>0$, increasingly with $\kappa$. At $N=256$ and $\kappa=2$, it predicts 315 and 277 for the triangle and the path, against observed medians of 209 and 184 and critical widths of 207 and 183. At every teacher strength the triangle keeps a larger critical ratio than the path, as Corollary~\ref{cor:matched} predicts for weak teachers.

\begin{table}[htbp]
\centering
\caption{Votes from a teacher: mean relative error (\%) of forecasts of the median separability width over twelve configurations (three motifs, $\kappa\in\{0.5,1,2,4\}$), 400 Gaussian designs each.}
\label{tab:teacher}
\small
\begin{tabular}{@{}rrrrr@{}}
\toprule
Copies $N$ & Theorem~\ref{thm:motif} & Theorem~\ref{thm:hard} & Constant & Rank\\
\midrule
16 & \textbf{3.7} & 54.0 & 43.9 & 155.7\\
64 & \textbf{1.0} & 54.7 & 44.2 & 163.4\\
256 & \textbf{0.5} & 54.6 & 44.3 & 164.7\\
\bottomrule
\end{tabular}
\end{table}

\begin{table}[htbp]
\centering
\caption{Votes from a teacher, all configurations: observed median separability width at $N=16$, $64$ and $256$ copies and relative errors (\%) of four forecasts of it, over 400 designs per configuration. At $\kappa=0$ the Monte Carlo values 0.688 and 0.624 of $\alpha_c$ compare with the exact $11/16$ and $5/8$ of Corollary~\ref{cor:matched}, with which Theorem~\ref{thm:motif} has errors of 4.3, 0.0 and 0.0 for the triangle and 4.8, 0.0 and 0.0 for the path.}
\label{tab:teacherfull}
\footnotesize
\setlength{\tabcolsep}{3pt}
\begin{tabular}{@{}lrr*{15}{r}@{}}
\toprule
& & & \multicolumn{3}{c}{Median $T$} & \multicolumn{3}{c}{Theorem~\ref{thm:motif}} & \multicolumn{3}{c}{Theorem~\ref{thm:hard}} & \multicolumn{3}{c}{Constant} & \multicolumn{3}{c}{Rank}\\
\cmidrule(lr){4-6}\cmidrule(lr){7-9}\cmidrule(lr){10-12}\cmidrule(lr){13-15}\cmidrule(l){16-18}
Motif & $\kappa$ & $\alpha_c$ & 16 & 64 & 256 & 16 & 64 & 256 & 16 & 64 & 256 & 16 & 64 & 256 & 16 & 64 & 256\\
\midrule
Triangle & 0 & 0.688 & 23 & 88 & 352 & 4.2 & 0.1 & 0.1 & 0.0 & 1.1 & 0.0 & 23.9 & 22.7 & 23.6 & 39.1 & 45.5 & 45.5\\
 & 0.5 & 0.643 & 21 & 83 & 329 & 2.0 & 0.8 & 0.1 & 4.8 & 3.6 & 4.6 & 9.5 & 13.3 & 12.5 & 52.4 & 54.2 & 55.6\\
 & 1 & 0.559 & 19 & 72 & 288 & 5.8 & 0.6 & 0.6 & 10.5 & 15.3 & 14.9 & 7.9 & 5.6 & 6.6 & 68.4 & 77.8 & 77.8\\
 & 2 & 0.405 & 14 & 53 & 209 & 7.5 & 2.3 & 0.9 & 42.9 & 49.1 & 50.7 & 35.7 & 35.8 & 37.8 & 128.6 & 141.5 & 145.0\\
 & 4 & 0.242 & 8 & 31 & 126 & 3.1 & 0.1 & 1.5 & 150.0 & 148.4 & 142.1 & 118.8 & 119.4 & 113.5 & 300.0 & 312.9 & 306.3\\
\midrule
Path & 0 & 0.624 & 21 & 80 & 320 & 4.9 & 0.1 & 0.1 & 0.0 & 1.2 & 0.0 & 26.2 & 23.8 & 24.4 & 52.4 & 60.0 & 60.0\\
 & 0.5 & 0.587 & 19 & 75 & 300 & 1.2 & 0.1 & 0.1 & 5.3 & 4.0 & 4.0 & 10.5 & 13.3 & 14.3 & 68.4 & 70.7 & 70.7\\
 & 1 & 0.504 & 17 & 65 & 257 & 5.2 & 0.8 & 0.3 & 11.8 & 15.4 & 16.0 & 8.8 & 6.2 & 5.8 & 88.2 & 96.9 & 99.2\\
 & 2 & 0.358 & 12 & 47 & 184 & 4.5 & 2.5 & 0.3 & 50.0 & 48.9 & 50.5 & 41.7 & 38.3 & 39.7 & 166.7 & 172.3 & 178.3\\
 & 4 & 0.213 & 7 & 27 & 108 & 2.8 & 0.8 & 0.8 & 142.9 & 144.4 & 141.7 & 121.4 & 125.9 & 124.1 & 357.1 & 374.1 & 374.1\\
\midrule
Four-cycle & 0 & 0.646 & 31 & 124 & 497 & 0.1 & 0.1 & 0.1 & 3.2 & 0.8 & 0.2 & 22.6 & 24.2 & 24.2 & 54.8 & 54.8 & 54.5\\
 & 0.5 & 0.604 & 29 & 116 & 464 & 0.1 & 0.1 & 0.1 & 6.9 & 5.2 & 4.7 & 10.3 & 13.8 & 13.8 & 65.5 & 65.5 & 65.5\\
 & 1 & 0.521 & 26 & 100 & 400 & 3.9 & 0.0 & 0.0 & 15.4 & 18.0 & 17.3 & 7.7 & 6.0 & 5.9 & 84.6 & 92.0 & 92.0\\
 & 2 & 0.377 & 19 & 72 & 289 & 4.8 & 0.5 & 0.1 & 52.6 & 56.9 & 55.4 & 36.8 & 38.9 & 38.4 & 152.6 & 166.7 & 165.7\\
 & 4 & 0.221 & 11 & 44 & 172 & 3.5 & 3.5 & 1.2 & 154.5 & 147.7 & 152.9 & 118.2 & 113.6 & 118.9 & 336.4 & 336.4 & 346.5\\
\bottomrule
\end{tabular}
\end{table}

%% file: app_ridge.tex
\section{The ridge path}\label{app:ridge}

The thresholds of the main text concern the unregularized fit, and a ridge makes every fit finite. This appendix follows both thresholds along the ridge path. For hard labels, Proposition~\ref{prop:ridge} shows that the null-risk peak converges to the separability width as the ridge vanishes. For soft labels, Proposition~\ref{prop:height} gives the rate at which the peak at $d=q$ grows as the ridge vanishes. Proposition~\ref{prop:bound} gives a ridge that makes every peak small.

\subsection{Hard labels under a vanishing ridge}

We fix a hard design at width $d$ with signed design $D_\sigma$. Let $J$ be the set of comparisons whose signed logit some recession direction strictly increases, and let $I$ be its complement. The set $J$ is empty exactly when no recession direction exists. When $J\ne\varnothing$, we define
\[
\gamma_d=\max_{\norm v\le1,\ (D_\sigma v)_I=0}\ \min_{e\in J}\,(D_\sigma v)_e ,
\]
the largest margin on the separable comparisons that a unit direction can achieve while leaving the logits on $I$ unchanged.

\begin{proposition}[Vanishing ridge]\label{prop:ridge}
Fix hard labels independent of a Gaussian design and a finite nested grid of widths containing $T<\infty$. Almost surely, as $\lambda\downarrow0$, the null risk $R_0(\wh_{\lambda,d})$ stays bounded at every width $d<T$, and at every $d\ge T$
\[
R_0(\wh_{\lambda,d})=\frac{\log(1/\lambda)}{\sqrt\pi\,\gamma_d}\,(1+o(1)).
\]
The margin $\gamma_d$ is nondecreasing in $d\ge T$, so the null risk peaks at $T$ for all sufficiently small $\lambda$ whenever $\gamma_d$ is smallest only at $T$.
\end{proposition}

In words, a vanishing ridge turns every width from $T$ on into a peak whose height grows like $\log(1/\lambda)$, and the coefficient is largest at $T$, where the separable comparisons have the smallest margin.

The proof has two parts. The first part holds for any fixed design and gives the growth of the head norm. The second part uses the randomness of the design to show that the set $J$ is the same at every grid width $d\ge T$, so that the margins at different widths can be compared. The second part uses the Gaussian design only through the general position of Step~1 below, which also holds for the random projections of Corollary~\ref{cor:aniso}, since there $\mathcal S_d=\Sigma^{1/2}\mathcal S_d^0$ with $\mathcal S_d^0$ uniformly distributed. The proposition therefore also holds for fixed features under random projections, conditionally on the observed votes.

\paragraph{The head norm on a fixed design.}
We write $D=D_\sigma$ and $D_I,D_J$ for its rows in $I$ and $J$. Summing one recession direction for each comparison in $J$ gives a direction that is zero on $I$ and strictly positive on $J$, so $\gamma_d>0$. If some direction weakly increased all signed logits on $I$ and strictly increased one, a small multiple of it added to this sum would be a recession direction that strictly increases a comparison in $I$, which contradicts the definition of $I$. The loss restricted to $I$ is therefore coercive on the row space of $D_I$, and it attains its minimum at some $u_*$ there. Let $L_*$ be the minimum value, with the normalization $1/m$ of~\eqref{eq:fit}, and set $u_*=0$ and $L_*=0$ if $I$ is empty.

Let $t_\lambda=\log(1/\lambda)$ and let $v\in\ker D_I$ be a unit direction attaining $\gamma_d$. The head $u_*+(t_\lambda/\gamma_d)v$ has objective at most
\[
L_*+O(\lambda)+\tfrac\lambda2\big(\norm{u_*}^2+t_\lambda^2/\gamma_d^2\big),
\]
because each loss on $J$ is $O(e^{-t_\lambda})=O(\lambda)$ and $u_*\perp v$. The training loss of the fit is at least $L_*$, so comparing objectives gives $\norm{\wh_{\lambda,d}}^2\le t_\lambda^2/\gamma_d^2+O(1)$, and each fitted loss on $J$ is $O(\lambda t_\lambda^2)$. Inverting the logistic loss, every signed logit on $J$ is at least $t_\lambda-2\log t_\lambda-O(1)$. The component of the fit in the row space of $D_I$ stays bounded by coercivity, and the remaining component lies in $\ker D_I$, so the smallest signed logit on $J$ is at most $\gamma_d\norm{\wh_{\lambda,d}}+O(1)$. The two bounds give $\norm{\wh_{\lambda,d}}/t_\lambda\to1/\gamma_d$, and the bound~\eqref{eq:sandwich} gives the risk. If $J$ is empty, comparison with the finite unregularized fit bounds the ridge fit uniformly in $\lambda$. This decomposition into a separable part and a bounded part parallels the analysis of logistic regression under vanishing regularization \citep{rosset2003margin,ji2019bias}.

\paragraph{The separable comparisons at different widths.}
We fix the votes. They are independent of the design, so $\mathcal C=\mathcal C_\sigma$ is a fixed polyhedral cone, and the subspaces $\mathcal S_d=\col(G)$ are those of a Gaussian matrix. Let $K=\operatorname{span}\mathcal C$ and $k=\dim K$.

\emph{Step 1: general position.} For a fixed subspace $W\subseteq\R^q$ of dimension $w$ and $d\le q$, a uniformly distributed $d$-dimensional subspace $\mathcal S$ satisfies $\dim(\mathcal S\cap W)=\max(0,d+w-q)$ almost surely. The cone has finitely many faces and the grid is finite, so almost surely this identity holds simultaneously for every grid width and for every $W$ among $K$ and the linear spans of the faces of $\mathcal C$.

\emph{Step 2: every intersection reaches the relative interior.} For $d\ge q$, $\mathcal S_d=\R^q$ and there is nothing to prove. Let $d<q$ be a grid width with $\mathcal S_d\cap\mathcal C\ne\{0\}$, and let $x\ne0$ lie in this intersection. Then $x$ lies in the relative interior of a unique face $\mathcal E$ of dimension $f\ge1$, whose linear span we denote by $E\subseteq K$. If $\mathcal E=\mathcal C$ we are done. Otherwise $f<k$, and since $x\in\mathcal S_d\cap E$, Step~1 gives $d+f-q\ge1$, $\dim(\mathcal S_d\cap K)=d+k-q$ and $\dim(\mathcal S_d\cap E)=d+f-q$. Hence
\[
\dim\big((\mathcal S_d\cap K)+E\big)=(d+k-q)+f-(d+f-q)=k,
\]
so $(\mathcal S_d\cap K)+E=K$. We pick $c_0$ in the relative interior of $\mathcal C$ and write $c_0=\ell_0+e_0$ with $\ell_0\in\mathcal S_d\cap K$ and $e_0\in E$. The relative interior of $\mathcal E$ is open in its span $E$, so for small $\epsilon>0$ the point $x-\epsilon e_0$ still lies in it, and therefore
\[
x+\epsilon\ell_0=(x-\epsilon e_0)+\epsilon c_0
\]
lies in the relative interior of $\mathcal C$, because the sum of a point of a convex cone and a point of its relative interior lies in the relative interior. The left-hand side lies in $\mathcal S_d$, so $\mathcal S_d$ meets the relative interior of $\mathcal C$.

\emph{Step 3: the margin is smallest at the separability width.} For $d<T$ no recession direction exists, so $J=\varnothing$ and the null risk stays bounded. At every grid width $d\ge T$, Step 2 provides a recession direction whose signed logits are positive on every comparison that is not tight on all of $\mathcal C$. Hence $J$ is the same at every $d\ge T$: by Appendix~\ref{app:cone-fixed}, it consists of the comparisons between different strongly connected components. With $J$ fixed, $\gamma_d$ is nondecreasing in $d$, because a feasible direction at width $d$, extended by zeros, is feasible at every larger width of the nested grid and has the same margins. Hence $1/\gamma_d$ is largest at $d=T$. If $\gamma_d$ is smallest only at $T$, the strict gap between the leading coefficients, together with the bounded risk below $T$, gives a design-dependent $\lambda_0>0$ below which $T$ maximizes the null risk over the grid. \hfill$\square$

\paragraph{A fixed positive ridge.}
At a fixed positive ridge the peak can lie after the separability width. Take one vote whose signed feature row is $(0.001)$ at width one and $(0.001,0.001)$ at width two. Recession begins at $d=1$. The ridge fit is parallel to the signed row, and for a row of length $s$ its norm $r$ solves $\lambda r=s/(1+e^{sr})$. At $\lambda=10^{-4}$ this gives a null risk of $2.90492$ at width one and $4.03478$ at width two. The strict inequality persists in a neighborhood of these rows, which has positive Gaussian probability. This mechanism explains the peaks one or two grid widths after $T$ observed at $\lambda=10^{-4}$ in Appendices~\ref{app:votes} and~\ref{app:human}.

\subsection{Soft labels under a weak ridge}

By Theorem~\ref{thm:soft}, the expected null risk at $d=q$ is infinite without regularization. A positive ridge makes it finite, and the next result gives its rate of growth as the ridge vanishes. We condition on the graph and on soft targets in $[\eta,1-\eta]$.

\begin{proposition}[Peak height under a weak ridge]\label{prop:height}
Assume $a\ne0$ and Gaussian features. At $d=q$, as $\lambda\downarrow0$,
\[
\E\norm{\wh_{\lambda,q}}=\frac{\norm a}{\sqrt{2\pi}}\log\frac1\lambda+O(1),\qquad
\E R_0(\wh_{\lambda,q})=\frac{\norm a}{\pi\sqrt2}\log\frac1\lambda+O(1),
\]
where the remainders depend on the graph and the targets. At $d=q\pm1$, both expectations converge to finite limits. The same expansions hold for soft targets drawn independently of the design, with $\norm a$ replaced by $\E\norm a$.
\end{proposition}

The height of the soft-label peak thus grows logarithmically as the ridge vanishes, with a slope proportional to the norm of the graph optimum.

\emph{Proof.} At $d=q$, $G$ is square and almost surely invertible, and the unregularized fit is $w_0=G^{-1}a$. By Step~2 of Appendix~\ref{app:soft}, $r_0=\norm{w_0}\overset{\mathcal D}{=}\norm a/|Z|$ with $Z\sim N(0,1)$. The same argument applied to each column of $G^{-1}$, together with a union bound, gives $\Pr(s_{\min}(G)\le x)\le K_qx$ for the smallest singular value of $G$, with $K_q=\sqrt{2/\pi}\,q^{3/2}$. Let $r_\lambda=\norm{\wh_{\lambda,q}}$. Comparing the objective at $\wh_{\lambda,q}$ with its values at $0$ and at $w_0$ gives $r_\lambda\le\min\big(r_0,\sqrt{2(\mathcal L(0)-\mathcal L(a))/\lambda}\big)$ and $\mathcal L(G\wh_{\lambda,q})-\mathcal L(a)\le\lambda r_0^2/2$. On the sublevel set $\{\mathcal L\le\log2\}$, which contains $a$ and $G\wh_{\lambda,q}$, every logit is bounded by $m\log2/\eta$ by~\eqref{eq:coercive}, so the Hessian of $\mathcal L$ is bounded below there by some $\mu>0$. Quadratic growth then gives
\[
0\le r_0-r_\lambda\le\norm{G^{-1}}\,\norm{G\wh_{\lambda,q}-a}\le\frac{\sqrt\lambda\,r_0}{\sqrt\mu\,s_{\min}(G)}\le\frac{\norm a\sqrt\lambda}{\sqrt\mu\,s_{\min}(G)^2}.
\]
Let $u=\sqrt\lambda$ and $\mathcal Q(c)=\E\min(\norm a/|Z|,c)$. On the event $\{s_{\min}(G)<u\}$ we bound the truncated norm by $\norm a/u$, which contributes at most $\norm aK_q$ in expectation, and $\E[s_{\min}(G)^{-2}\ind\{s_{\min}(G)\ge u\}]\le2K_q/u$. Hence
\[
\mathcal Q(\norm a/u)-\norm aK_q(1+2/\sqrt\mu)\ \le\ \E r_\lambda\ \le\ \mathcal Q\big(\sqrt{2(\mathcal L(0)-\mathcal L(a))}/u\big).
\]
With the half-normal density $\phi_+$, $\mathcal Q(c)=c\Pr(|Z|\le\norm a/c)+\norm a\int_{\norm a/c}^\infty\phi_+(x)\,dx/x$, and for $c=c_0/u$ with $c_0>0$ fixed this equals $\norm a\,\phi_+(0)\log(1/u)+O(1)$. Since $\phi_+(0)=\sqrt{2/\pi}$ and $\log(1/u)=\frac12\log(1/\lambda)$, both bounds give the expansion of the norm, and~\eqref{eq:sandwich} gives that of the risk. At $d=q\pm1$, comparison with the unregularized minimum-norm fit gives $r_\lambda\le r_0$, every limit point as $\lambda\downarrow0$ is that fit, and $r_0$ is a bounded numerator divided by $\chi_2$, whose inverse mean is finite; dominated convergence gives the finite limits. For random targets, the sublevel set bounds $\norm a$ uniformly, and $\mu\norm a^2/2\le\mathcal L(0)-\mathcal L(a)\le M_{\mathcal L}\norm a^2/2$ with a global Hessian bound $M_{\mathcal L}$, so the remainder after factoring out $\norm a$ is uniform and can be averaged. \hfill$\square$

\begin{figure}[htbp]
\centering
\includegraphics[width=\linewidth]{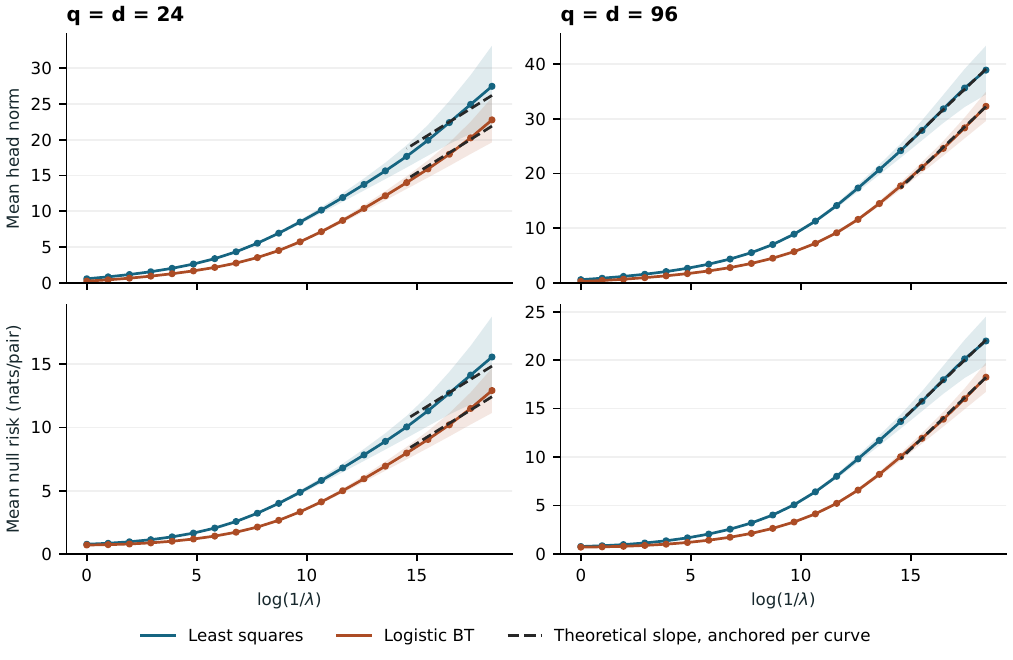}
\caption{Mean head norm (top) and mean null risk (bottom) at $d=q$ against $\log(1/\lambda)$ for $q=24$ (left) and $q=96$ (right), over 2,000 Gaussian designs per rank. Dashed lines have the slopes of Proposition~\ref{prop:height}, anchored at the five smallest ridges; bands are $\pm1.96$ standard errors.}
\label{fig:ridgescaling}
\end{figure}

Figure~\ref{fig:ridgescaling} compares the expansion with simulations on $q$ disjoint edges with smoothed fair votes, over 2,000 designs per rank and 20 ridge levels. Over the five smallest ridges, the fitted slopes of the mean null risk on $\log(1/\lambda)$ were $2.11\pm0.18$ for the Bradley--Terry head and $2.17\pm0.29$ for least squares on the edge log-odds at $q=96$, against the predicted 2.16. At $q=24$ they were $1.27\pm0.20$ and $1.43\pm0.36$, against the predicted 1.08. In all four cases the predicted slope lies within two standard errors of the fitted one. At moderate ridges the curves are convex in $\log(1/\lambda)$, and the ridge at which the peak becomes small is described by the bound of the next subsection.

\subsection{A ridge that bounds the variation of the null risk}

The last result needs no assumption on the design. It bounds the head norm by the gradient of the training loss at zero, which is computed from the training data alone.

\begin{proposition}[Ridge bound]\label{prop:bound}
On a finite grid of widths, let $M=\max_d\norm{A_d^\top(y-\ind/2)}/m$. For every target vector, soft or hard, and every $\lambda>0$,
\[
\norm{\wh_{\lambda,d}}\le M/\lambda\qquad\text{and}\qquad 0\le R_0(\wh_{\lambda,d})-\log2\le\frac{M^2}{4\lambda^2}
\]
at every grid width. In particular, $\lambda>M/(2\sqrt\tau)$ keeps every difference in null risk across the grid below $\tau$.
\end{proposition}

\emph{Proof.} Let $\mathcal L_d(w)=\mathcal L(Gw)$ be the training loss at width $d$, so that $\nabla\mathcal L_d(0)=A_d^\top(\ind/2-y)/m$. Ridge stationarity gives $\lambda\wh=-\nabla\mathcal L_d(\wh)$, and convexity gives $\langle\nabla\mathcal L_d(\wh)-\nabla\mathcal L_d(0),\wh\rangle\ge0$. Hence $\lambda\norm{\wh}^2\le-\langle\nabla\mathcal L_d(0),\wh\rangle\le M\norm{\wh}$. For the risk, $R_0(w)-\log2=\E\log\cosh(x^\top w/2)$, and $\log\cosh s\le s^2/2$ gives $R_0(w)-\log2\le\E(x^\top w)^2/8=\norm w^2/4$. \hfill$\square$

The bound controls the null risk by keeping the head close to the constant prediction, and it needs no validation data. Appendix~\ref{app:tuned} compares this ridge with ridges tuned on calibration prompts.

%% file: app_benchmark.tex
\section{The benchmark on frozen language-model features}\label{app:benchmark}

This appendix describes the benchmark of \S\ref{sec:frozen} in full and reports further results on the same features. Section~\ref{app:bench-protocol} gives the data, the fitting procedure, the forecasts and the peak rule, together with the result that explains why the Fisher criterion locates the rank. Section~\ref{app:bench-resample} studies how stable the location of the peak is, and Section~\ref{app:mechanism} tests the two conditions under which the theory predicts no peak. The remaining sections turn to deterministic coordinates, regularization, medians below the rank, and hard labels.

\subsection{Protocol}\label{app:bench-protocol}

\paragraph{Data and teacher.}
The 384 prompts were split into 96 calibration, 192 training and 96 test prompts. The training prompts form eight disjoint training sets of 24 prompts each. Each prompt has 16 responses sampled from Qwen2.5-0.5B-Instruct at temperature 0.8 with nucleus parameter 0.95 and at most 128 new tokens. The feature of a response is the mean of the final hidden states of the model over its completion tokens, centered and scaled on calibration responses. The teacher is linear in 32 feature coordinates, and its scale was set on calibration prompts. Student bases are nested random projections of the frozen features, orthonormalized and independent of the teacher, with three projection seeds. The test loss is the cross-entropy against the exact teacher probabilities, averaged over all six pairs among four reserved responses of a prompt, with prompts weighted equally. The main split reserves new responses to the training prompts, and Section~\ref{app:tuned} also uses a second split with new prompts. Losses are evaluated at the 20 widths 1, 4, 8, 16, 32, 64, 96, 128, 160, 192, 208, 224, 240, 248, 264, 280, 304, 352, 416 and 528. For each prompt and projection seed, one assignment of the twelve training responses to the nodes is used for all designs. Among 32 random permutations, we use the one that makes the designs most alike in the distribution of teacher margins on their edges, in the mean length difference of compared responses and in the mean of the larger teacher score on each edge. The assignment uses the teacher and the response lengths but not the projections, so Corollary~\ref{cor:rp} applies conditionally on it.

\paragraph{Fitting.}
All fits are computed in double precision by Newton's method with a backtracking line search, in the coordinates of the thin singular value decomposition of $A_d$, with singular values below $10^{-12}$ times the largest one discarded. Iterations stop when the norm of the gradient falls below $10^{-10}$, and a second pass with up to 160 iterations refines every fit. Because the iterates lie in the row space of $A_d$, the solution at $\lambda=0$ is the minimum-norm minimizer. With hard labels, the existence of a finite fit is checked first by the linear program of Appendix~\ref{app:cone-fixed}, solved with HiGHS at feasibility tolerance $10^{-9}$, and, after a test for strict separation, a second program maximizes the sum of the nonnegative signed logits under a unit $\ell_1$ bound; the votes count as quasi-separable when this sum exceeds $10^{-8}$.

\paragraph{Forecast curves.}
Calibration used the $2C_6$ design with 16 and 32 prompts per training set, so that $q_{\rm cal}=160$ and $320$. For the rank forecast, each calibration loss curve was expressed as a function of $d/q_{\rm cal}$ and interpolated linearly, and the median was taken across calibration training sets, with endpoint values outside the calibrated range. The forecast for a test graph of rank $q$ evaluates this median curve at $d/q$, and its peak and its slope between two widths are read off the curve. The pair and node forecasts do the same with $d/m$ and $d/n$. The Fisher forecast does the same with $d/d_F$, where $d_F$ is the first width at which the Fisher score defined below comes within a relative $10^{-8}$ of its maximum over the grid; the tolerance $10^{-6}$ gives the same locations.

\paragraph{The Fisher criterion.}
We implemented the criterion of \citet{han2026whichpairs} on the finite candidate set. Reference sequence probabilities $p$ were normalized over the training candidates of each prompt. Let $\Xi$ be the matrix with one row $\sqrt{p_i}\,(e_i-\sum_jp_je_j)$ for each training candidate $i$ of a prompt, where the sum runs over the candidates of the same prompt, so that $I_0=X_d^\top\Xi^\top\Xi X_d$ is the reference-weighted feature covariance. With $\Sigma_0=A_d^\top A_d/(4m)$, the score of a design at width $d$ is $S_d=\tr(I_0\Sigma_0^+)$. The criterion was designed to choose comparisons for a policy, and here we use it to locate the peak of the loss curve. The next result shows that the score measures the column space of $A_d$.

\begin{proposition}[Saturation of the Fisher score]\label{prop:fisher}
If every row of $\Xi$ lies in the row space of $B$, there is a matrix $K$ that does not depend on $d$ such that $S_d=4m\norm{KP_d}_F^2$, where $P_d$ is the orthogonal projection onto the column space of $A_d$. Along nested widths, $S_d$ is nondecreasing, and it is constant for all $d$ at which $\rank A_d=q$. If, moreover, $K$ is injective on the column space of $B$, then $S_d$ increases strictly at every width at which $\rank A_d$ increases.
\end{proposition}

In words, the score measures only how much of the space of score differences the head reaches, so it stops growing exactly at the rank.

\emph{Proof.} The row space of $B$ consists of the score vectors that sum to zero on every connected component, so $\Xi=KB$ for some matrix $K$. Then $I_0=X_d^\top B^\top K^\top KBX_d=A_d^\top K^\top KA_d$, and
\[
S_d=4m\,\tr\big(KA_d(A_d^\top A_d)^+A_d^\top K^\top\big)=4m\,\tr(KP_dK^\top)=4m\norm{KP_d}_F^2 .
\]
The column spaces of $A_d=BX_d$ are nested and contained in the column space of $B$, which has dimension $q$. Hence $P_d$ increases in the Loewner order with $d$, and it equals the projection onto the column space of $B$ once $\rank A_d=q$. If the column space grows by a unit vector $u$, the score grows by $4m\norm{Ku}^2$, which is positive when $K$ is injective on the column space of $B$. \hfill$\square$

The condition of the proposition holds when the training graph of every prompt is connected and the reference distribution is supported on the training candidates, as for $C_{12}$ and for the per-turn rating graphs of PRISM. With random projections, $\rank A_d=\min(d,q)$ almost surely, so the score is constant from $d=q$ on. In floating-point arithmetic it then fluctuates at the level of rounding error, and the first width that reaches the maximum within a relative tolerance is the meaningful location. On $C_{12}$ the score was constant to a relative $2.4\times10^{-13}$ from $q$ on in all 24 instances. On $4C_3$ and $C_3+C_9$ each prompt has several components, the reference contrasts between components lie outside the row space of $B$, and the score had a unique maximum at $q$ in all 48 instances.

\paragraph{Peak rule.}
The reference widths are the grid points closest to $0.7q$ and $1.4q$, and the candidate is the maximum strictly between them. A candidate is a peak if it exceeds each reference width by at least $0.02$ nats/pair and both differences stay positive in at least 97.5\% of 2,000 paired bootstrap resamples of the 24 prompts of the training set. For $4C_3$ the reference widths were 128 and 264, and the median peak loss was 9.50 nats/pair, with 10th and 90th percentiles of 3.73 and 154.5. For $C_{12}$ the reference widths were 192 and 352, and the median was 26.34 nats/pair, with percentiles of 10.45 and 106.9. For a forecast curve, the margin is the larger of 0.02 and the noise level of the calibration curves.

\paragraph{Forecasts on the test instances.}
Table~\ref{tab:frozen} compares the four forecasts on the 72 test instances of $4C_3$, $C_{12}$ and $C_3+C_9$, which come from eight disjoint training sets and three projection seeds. The pair and node counts are equal across designs, so their forecasts place every peak at the same width and miss the designs whose rank differs. The Fisher criterion locates the rank in every instance: on the 24 instances of $C_{12}$ through the saturation of Proposition~\ref{prop:fisher}, and on the 48 instances of $4C_3$ and $C_3+C_9$, whose per-prompt graphs are disconnected, through a unique maximum at $q$.

\begin{table}[htbp]
\centering
\caption{Forecasts on 72 test instances (frozen Qwen features, smoothed votes). \emph{Location error}: median relative error $|\hat d-d_{\rm obs}|/d_{\rm obs}$ of the width at which the forecast curve attains its maximum. \emph{Peak}: forecast curves that meet the peak rule. \emph{Slope}: correct signs of the loss change from $d=224$ to $d=240$.}
\label{tab:frozen}
\small
\setlength{\tabcolsep}{5pt}
\begin{tabular}{@{}lrrr@{}}
\toprule
Forecast & Location error & Peak & Slope\\
\midrule
\textbf{Graph rank $q$} & \textbf{0\%} & \textbf{72/72} & \textbf{70/72}\\
Fisher criterion & \textbf{0\%} & \textbf{72/72} & \textbf{70/72}\\
Pair count $m$ & 9.1\% & 72/72 & 48/72\\
Node count $n$ & 9.1\% & 72/72 & 48/72\\
\bottomrule
\end{tabular}
\end{table}

\subsection{Stability of the peak location}\label{app:bench-resample}\label{app:qfree}

A peak found at $q$ could be an artifact of a rule that looks near $q$, or of the particular test prompts. This subsection rules out both.

\paragraph{A peak rule that does not use the rank.}
The peak rule places its reference widths using $q$, the variable that the forecast predicts. We therefore also scored every observed curve with the maximum over the full grid as the candidate and with reference widths two grid positions from it on either side, a rule that does not involve $q$. All 72 test instances with smoothed votes again had a peak, and all 72 peaks lay exactly at $q$.

\paragraph{Resampling with reselection.}
The 72 test instances share the teacher and the features, and the independent units of the benchmark are the eight training sets. For each design we resampled the eight training sets with replacement and, within each selected set, the 24 test prompts. We pooled the curves by the median over training sets and seeds and selected the peak anew in every draw, both as the first maximum on the full grid and with the rule that does not use $q$. In 2,000 draws per design, the pooled peak lay at $q$ in every draw, for both selections and all three designs, and the same held when each training set was resampled separately. For single instances, resampling the test prompts and reselecting the peak placed it at $q$ in all 2,000 draws for 70 of the 72 instances. In the remaining two, the rule that does not use $q$ located the peak at $q$ in 86.0\% and 99.75\% of the draws, and the neighboring grid width or the absence of a peak accounted for the rest.

\begin{figure*}[h]
\centering
\includegraphics[width=\linewidth]{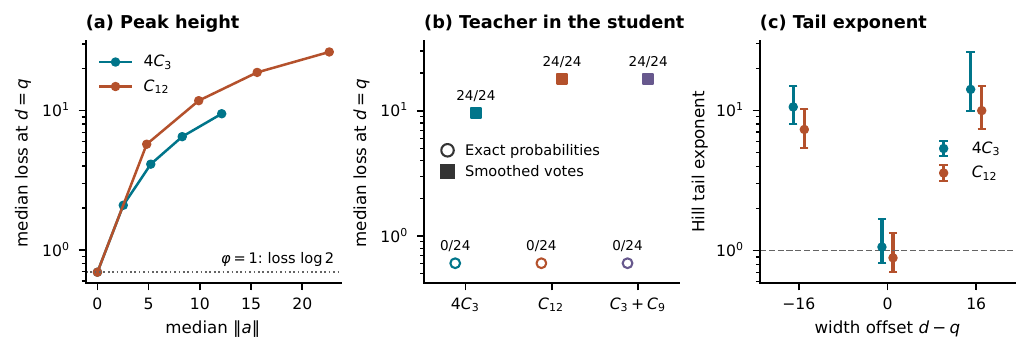}
\caption{\textbf{Three tests of the mechanism} (frozen Qwen features). (a) Median loss at $d=q$ against the median norm of the graph optimum, as a cyclic component with weight $\varphi$ is mixed into the targets. (b) Head containing the teacher coordinate: exact probabilities (open) give no peak, smoothed votes (filled) peak at $q$; numbers give how many of the 72 curves peak at $q$. (c) Hill estimates of the tail exponent of the null loss at and around the rank, with error bars from 2,000 bootstrap resamples; dashed: exponent one.}
\label{fig:mechanism}
\end{figure*}

\subsection{When the peak disappears}\label{app:mechanism}

The theory predicts two situations without a peak at the rank: a graph optimum equal to zero, and exact teacher probabilities fitted by a student that contains the teacher direction. These studies reuse the features, teacher, projections and designs of \S\ref{sec:frozen}, and they score peaks with the rule that does not use $q$, with 2,000 paired resamples of test prompts. Figure~\ref{fig:mechanism} summarizes the results.

\paragraph{The graph optimum sets the height.}
The targets mix the smoothed teacher votes, with weight $1-\varphi$, and a cyclic component, with weight $\varphi$, that assigns 0.8 to every edge in the cyclic direction and has graph optimum zero. Every component of these designs is a directed cycle, so $B^\top\ind=0$, and the cyclic component differs from the constant target $1/2$ by a vector in $\ker B^\top$. Mixing it in is therefore equivalent to shrinking the targets toward $1/2$. For $\varphi\in\{0,0.25,0.5,0.75,1\}$, the median $\norm a$ on $4C_3$ was 12.1, 8.3, 5.2, 2.5 and 0, and the median loss at $d=q$ was 9.50, 6.50, 4.13, 2.09 and $\log2$. On $C_{12}$ the norms were 22.6, 15.6, 9.9, 4.8 and 0, and the losses 26.3, 18.8, 11.8, 5.7 and $\log2$. Every curve with $a\ne0$ peaked at $q$, in 24 of 24 instances per condition, and at $\varphi=1$ the head was zero at every width. Along the four mixture steps, the norm and the loss decreased together in 47 of the 48 paired trajectories. In the remaining $C_{12}$ trajectory, the first step lowered $\norm a$ from 22.7 to 15.3 and raised the loss.

\paragraph{The remainder sets the singularity.}
With the teacher direction as the first student coordinate, the norm of the remainder $b$ of~\eqref{eq:split} was below $1.3\times10^{-8}$ for exact teacher probabilities and at least 10.2 for smoothed votes. Exact probabilities gave no peak in any of the 72 instances, with a median loss of 0.606 nats/pair at $d=q$. Smoothed votes gave a peak at $q$ in all 72, with median losses of 9.5, 18.1 and 17.9 nats/pair on $4C_3$, $C_{12}$ and $C_3+C_9$. With the original student coordinates, which do not contain the teacher direction, exact probabilities also produce a peak at $q$, as Corollary~\ref{cor:omitted} predicts.

\paragraph{The tail at the rank.}
On one training set, we scored 512 independent projections per design at $d=q$ and at $d=q\pm16$ with fixed labels. Hill estimates from the 32 largest null losses gave tail exponents of $1.06\pm0.23$ for $4C_3$ and $0.89\pm0.17$ for $C_{12}$ at $d=q$, against 7.3 to 14.1 at $q\pm16$, and all four paired differences exceed three standard errors. With 16, 48 or 64 order statistics, the exponents at the rank lie between 0.89 and 1.27. These values agree with the exponent one implied by Theorem~\ref{thm:soft}.

\subsection{Stronger teachers and deterministic coordinates}\label{app:strong}

Corollary~\ref{cor:rp} covers random projections. This study replaces them by principal-component and raw coordinate prefixes, with the features, splits, seeds and cycle designs of \S\ref{sec:frozen}. Centering, scaling, the principal-component basis and the order of the raw coordinates by calibration variance were fitted on calibration responses alone. The teacher acts on the top $d_\star\in\{16,64\}$ standardized components with fixed signs. Its scale is the smallest value in a fixed sequence for which the tuned oracle head reached a test loss of at most 0.55 nats/pair on calibration prompts. On test prompts the oracle reached 0.459 nats/pair for $d_\star=16$ and 0.412 for $d_\star=64$, the entropy of the teacher probabilities. All designs share 27 widths, including every $q-1$, $q$ and $q+1$, and a peak must also exceed the median losses at $q\pm1$.

\begin{figure}[htbp]
\centering
\includegraphics[width=\linewidth]{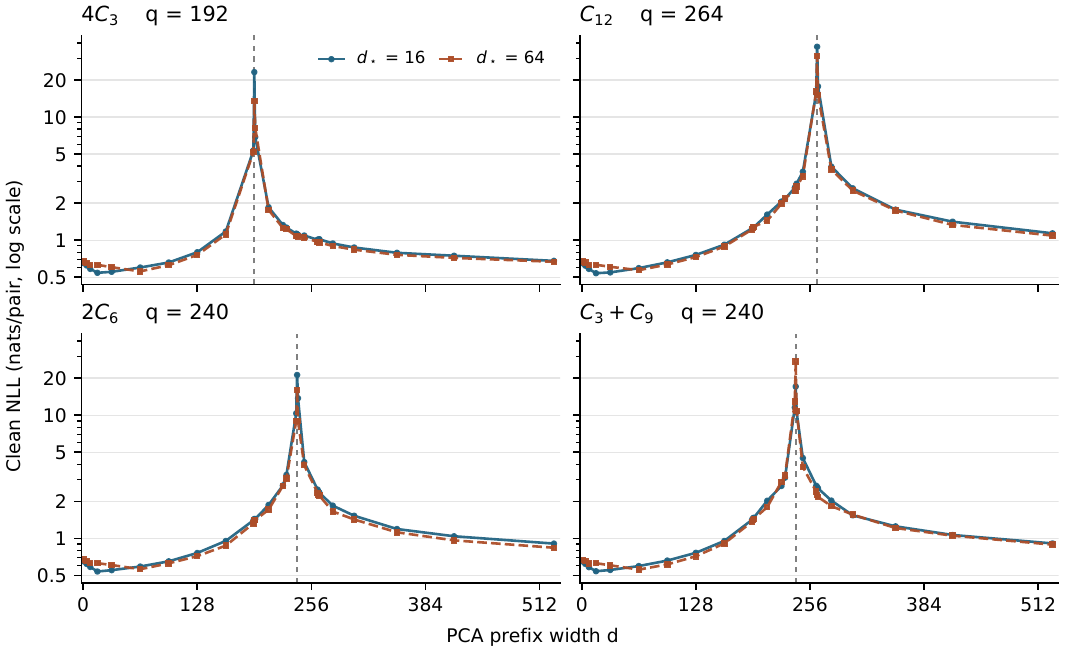}
\caption{Zero-ridge test loss on principal-component prefixes for the four designs (smoothed votes). Dashed lines mark $q$.}
\label{fig:pcaprefix}
\end{figure}

At zero ridge with smoothed votes, all 16 curves on principal-component and raw prefixes peaked exactly at $q$ (Table~\ref{tab:pcapeak} and Figure~\ref{fig:pcaprefix}). The peak heights differ from those under random projections in both directions. The basis thus affects the height of the peak and leaves its location at the rank.

\begin{table}[htbp]
\centering
\caption{Zero-ridge peak heights (nats/pair, new prompts, smoothed votes). Every entry is a peak at $d=q$. PCA and Raw: principal-component and raw coordinate prefixes with teacher dimension 16 or 64; RP: random projections with the same teacher and votes.}
\label{tab:pcapeak}
\small
\begin{tabular}{@{}lrrrrrrr@{}}
\toprule
Design & $q$ & PCA 16 & Raw 16 & RP 16 & PCA 64 & Raw 64 & RP 64\\
\midrule
$4C_3$ & 192 & 23.17 & 12.91 & 10.48 & 13.55 & 12.53 & 11.46\\
$C_{12}$ & 264 & 37.23 & 26.48 & 33.81 & 31.34 & 25.73 & 21.91\\
$2C_6$ & 240 & 21.25 & 16.01 & 20.50 & 16.01 & 16.37 & 18.91\\
$C_3+C_9$ & 240 & 17.10 & 10.04 & 21.88 & 27.40 & 12.14 & 22.10\\
\bottomrule
\end{tabular}
\end{table}

\subsection{Regularization}\label{app:tuned}

\begin{figure}[htbp]
\centering
\includegraphics[width=\linewidth]{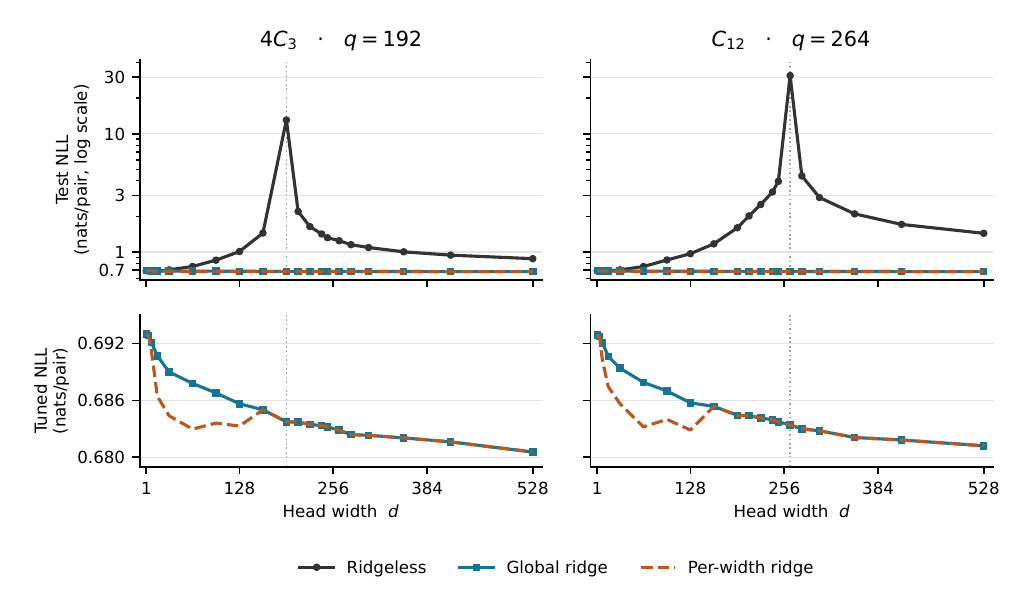}
\caption{Unregularized and tuned test loss on new prompts for $4C_3$ and $C_{12}$ (smoothed votes). Top: unregularized, global-ridge and per-width-ridge curves. Bottom: the tuned curves, magnified.}
\label{fig:tunedridge}
\end{figure}

\paragraph{Tuned ridge.}
The large losses near the interpolation threshold come from fitting without a ridge, and a ridge chosen on calibration prompts avoids them. We refitted the test instances of \S\ref{sec:frozen} on the ridge grid $\{0,10^{-6},10^{-5},\dots,10^{1}\}$ with the same solver, projections and votes, and chose the ridge on calibration prompts, either once for all widths or separately at each width. The global choice was $\lambda=1$. Under either choice the tuned curves had no peak on either test split (0 of 96 instances per split, against 96 of 96 at $\lambda=0$). On new prompts the median loss at $d=q$ fell from 13.05 to 0.684 nats/pair on $4C_3$, from 31.01 to 0.683 on $C_{12}$, from 26.78 to 0.683 on $2C_6$, and from 21.30 to 0.683 on $C_3+C_9$ (Figure~\ref{fig:tunedridge}). Ridges chosen by five-fold cross-validation on the training comparisons, with folds formed by prompts or by comparisons, selected $\lambda\in\{0.1,1,10\}$ and gave losses within 0.002 nats/pair of the global choice.

\paragraph{The graph under a tuned ridge.}
The tuned head lies in the row space of $A_d$, so the rank of the graph also bounds the tuned loss. We kept the 24 benchmark prompts and the pairs of $4C_3$ ($q=192$) and $C_{12}$ ($q=264$), drew a teacher of dimension $k=224$ on the principal-component coordinates of the features, and labeled every comparison by the fraction of wins among $V$ votes from the teacher, or by the teacher probability itself ($V=\infty$). Heads were linear in principal-component prefixes, and the ridge was chosen once for each $V$ on calibration prompts. On 96 new prompts, with standard errors from 2,000 paired resamples over eight training sets, the difference $C_{12}-4C_3$ in test loss at the best width of each design was $(0.4\pm0.7)\times10^{-3}$ nats per pair at one vote per pair and $(0.1\pm2.4)\times10^{-3}$ at eight. At 32, 128 and 512 votes and with exact probabilities it was $(-5.1\pm2.6)$, $(-7.3\pm2.3)$, $(-7.9\pm2.0)$ and $(-7.1\pm1.8)\times10^{-3}$, and at the common width 224 the four differences lay 1.9, 3.1, 4.0 and 3.9 standard errors below zero. The teacher has more directions than the comparisons of $4C_3$ determine and fewer than those of $C_{12}$. Two designs of equal rank 240, $2C_6$ and $C_3+C_9$, differed by less than two standard errors at every $V$. With a teacher of dimension 128, below both ranks, the two designs tied with exact probabilities, and the cycle was still better at 128 and 512 votes, by $2.5$ and $0.7\times10^{-3}$ nats per pair.

\begin{figure}[htbp]
\centering
\includegraphics[width=0.68\linewidth]{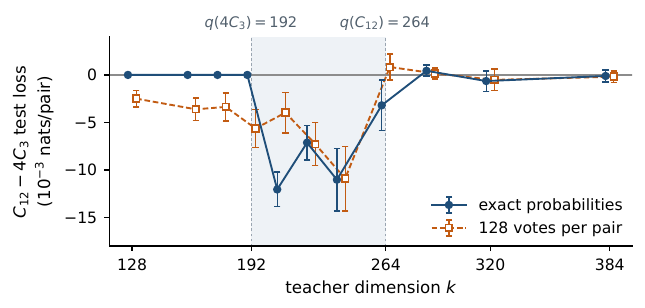}
\caption{Tuned test loss of $C_{12}$ minus $4C_3$ against the teacher dimension $k$; error bars show one standard error over eight training sets. The shaded band marks the teacher dimensions between the two ranks.}
\label{fig:teachersweep}
\end{figure}

\paragraph{Teacher dimension.}
We repeated the comparison with teachers of dimension $k\in\{128,\allowbreak 160,\allowbreak 176,\allowbreak 192,\allowbreak 208,\allowbreak 224,\allowbreak 240,\allowbreak 264,\allowbreak 288,\allowbreak 320,\allowbreak 384\}$, with the teacher scale set for each $k$ by the rule above and the ridge chosen on calibration prompts as before; the runs at $k=128$ and $k=224$ reproduce the values above. Figure~\ref{fig:teachersweep} shows the difference $C_{12}-4C_3$. With exact probabilities the difference was exactly zero for $k\le192$, and between $-0.007$ and $-0.012$ nats per pair, more than three standard errors below zero, for $k=208$, 224 and 240; the best attainable losses differ by 0.013 to 0.048 there. At 128 votes per pair the cycle was also better for $k\le192$, by 0.0025 to 0.0056 nats per pair, more than two standard errors in each case, because with finite votes its larger number of independent differences lowers the variance of the fit. At $k=264$ the difference was within two standard errors of zero. For $k\ge288$ the ridge chosen on calibration prompts was $\lambda=10$, both designs stayed within 0.01 nats per pair of the constant prediction, and these settings do not separate the designs. No difference of the equal-rank pair $2C_6-(C_3+C_9)$ exceeded two standard errors in any of the 77 settings; the largest was $-0.0012\pm0.0008$ at $k=208$ with exact probabilities.

\paragraph{The ridge of Proposition~\ref{prop:bound}.}
Proposition~\ref{prop:bound} sets the ridge from the training targets alone and comes within 0.003 nats/pair of the tuned ridge. For every instance we computed $M=\max_d\norm{A_d^\top(y-\ind/2)}/m$ from the training targets and the ridge $\lambda_\tau=M/(2\sqrt\tau)$, which uses no validation data, and refitted at $\lambda_\tau$. Table~\ref{tab:bound} compares the test loss at $d=q$ on new prompts with that of the tuned ridge $\lambda=1$, with standard errors from resampling the eight training sets. For smoothed votes, the bound with $\tau=0.05$ reaches the loss of the tuned ridge, and $\tau=0.02$ adds 0.0012 nats/pair. For hard labels the two tolerances add 0.0029 and 0.0012. Relative to the per-width ridges chosen by cross-validation, the differences at $\tau=0.02$ were between $-0.0005$ and $+0.0006$ nats/pair.

\begin{table}[htbp]
\centering
\caption{The ridge of Proposition~\ref{prop:bound} on the benchmark: range and median of $\lambda_\tau$ over the 72 instances, and test loss at $d=q$ on new prompts (nats/pair).}
\label{tab:bound}
\small
\begin{tabular}{@{}llrrrr@{}}
\toprule
Targets & $\tau$ & $\lambda_\tau$: min / median / max & Loss at $\lambda_\tau$ & Loss at $\lambda=1$ & Difference $\pm$ s.e.\\
\midrule
Smoothed votes & 0.02 & 0.97 / 1.34 / 2.57 & 0.6848 & 0.6835 & $+0.0012\pm0.0002$\\
Smoothed votes & 0.05 & 0.61 / 0.85 / 1.62 & 0.6831 & 0.6835 & $-0.0004\pm0.0002$\\
Hard labels & 0.02 & 1.61 / 2.23 / 4.28 & 0.6836 & 0.6807 & $+0.0029\pm0.0003$\\
Hard labels & 0.05 & 1.02 / 1.41 / 2.70 & 0.6819 & 0.6807 & $+0.0012\pm0.0002$\\
\bottomrule
\end{tabular}
\end{table}

\paragraph{Signal learned under the ridge.}
The share of the attainable improvement that the tuned head recovers grows with the strength of the teacher. On the new prompts the teacher probabilities have entropy 0.6046 nats/pair, so a perfect head improves on the constant prediction $\log2=0.6931$ by 0.0885. With smoothed votes the tuned head at $d=q$ reached 0.6835, 10.9\% of this improvement, and with eight votes per pair at $\lambda=0.1$ it recovered 28.2\%. With the stronger teachers of the previous subsection, the tuned head at its calibrated width recovered between 43\% and 61\% with smoothed votes and between 69\% and 94\% with eight votes per pair, and the unregularized peak stayed at the same place.

\subsection{Medians below the rank}

Theorem~\ref{thm:soft} concerns the expectation of the null risk, and the experiments report medians. For $d\ge q$ the numerator of~\eqref{eq:pivot} is fixed and the median of $\chi^2_\nu$ increases with $\nu$, so every quantile of the head norm is largest at $q$ on that side. For $d<q$ the numerator varies with the frame, and we checked the quantiles by simulation. With 4,096 Gaussian designs per width on reduced $4C_3$ and $C_{12}$ graphs with targets in $(0,1)$, the median, 75th and 90th percentiles of the null risk and of the test risk all peaked at $d=q$. With labels from a noisy linear teacher in the first $d_\star\in\{8,32\}$ student coordinates, the test loss also peaked at $q$. With exact teacher probabilities it had no peak near $q$, as Proposition~\ref{prop:transverse} predicts.

\subsection{Hard labels on the benchmark}\label{app:bench-votes}

With single votes from the same teacher, the estimate ceases to exist well below the rank, as \S\ref{sec:hard} predicts. In each of the 96 runs, formed by four designs, eight training sets and three seeds, the zero-ridge estimate exists up to width 96 or 128 and fails from the next grid width on. It fails from width 128 in 35 runs and from width 160 in 61, while the ranks are 192 to 264. On the 72 test runs the two counts are 30 and 42. At $\lambda=10^{-4}$ every fit exists. The test loss of the 72 test runs then has a peak in 28 cases under the rule that does not use $q$, one of them at $q$. On $4C_3$, 13 of the 24 runs have such a peak, and with the reference widths near $0.7q$ and $1.4q$, 8 of the 24 do, seven at width 160 and one at 192.

%% file: app_votes.tex
\section{Controlled vote distributions}\label{app:votes}

This appendix gives the protocol and full results of the vote-distribution study of \S\ref{sec:hardtests}. The study asks whether Theorem~\ref{thm:hard} forecasts the separability width when the graph and the probability of each vote stay fixed and only the joint distribution of the votes changes, a change that no count of the undirected graph can see. It also reports the risk curves at a positive ridge and two further graph families.

\paragraph{Design.}
The graph consists of twelve disjoint triangles, with 36 nodes, 36 edges and rank $q=24$, and every edge carries a vote that is marginally fair. Each triangle independently forms a directed cycle with probability $\rho$, with either direction equally likely, and otherwise follows a uniformly random total order of its three nodes. The evaluated conditions were $\rho\in\{0,1/4,3/4\}$, with 769 nested Gaussian designs and fresh votes per condition. Three further conditions, $\rho\in\{3/8,1/2,5/8\}$ with 257 designs each, had median separability widths 18, 20 and 21; their median, 20, serves as a constant forecast.

\paragraph{Measurement.}
The observed separability width is the first width at which a linear program finds signed logits that are all nonnegative with a positive sum, located by bisection. Risk curves at a positive ridge used 96 designs per condition on even widths.

\paragraph{Forecast.}
The forecast mixes the intrinsic-volume polynomial $1/3+z/2+z^2/6$ of an ordered triangle with the polynomial $1$ of a cyclic one, raises the mixture to the twelfth power, and evaluates~\eqref{eq:crofton} in exact rational arithmetic. From $d=q$ on, the distribution function equals $1-\rho^{12}$.

\begin{table}[htbp]
\centering
\caption{Separability widths on twelve triangles with Gaussian features ($q=24$, 36 marginally fair votes); $\rho$ is the probability that a triangle is cyclic. \emph{Forecast} and \emph{Observed}: median of $T$ over 769 designs. \emph{Risk peak}: the forecast median of $T$ rounded to the nearest even width, with ties rounded down, and the observed width of the maximum of the median null-risk curve at $\lambda=10^{-4}$ (96 designs, even widths). Last two columns: absolute error, in widths, of the constant 20 and of the rank 24 as forecasts of the median of $T$.}
\label{tab:onsetlaw}
\small
\begin{tabular}{@{}lrrrrr@{}}
\toprule
$\rho$ & Forecast & Observed & Risk peak & Constant & Rank\\
\midrule
0 & 15 & 15 & 14 / 16 & 5 & 9\\
1/4 & 17 & 17 & 16 / 18 & 3 & 7\\
3/4 & 22 & 22 & 22 / 24 & 2 & 2\\
\bottomrule
\end{tabular}
\end{table}

\begin{figure}[htbp]
\centering
\includegraphics[width=\linewidth]{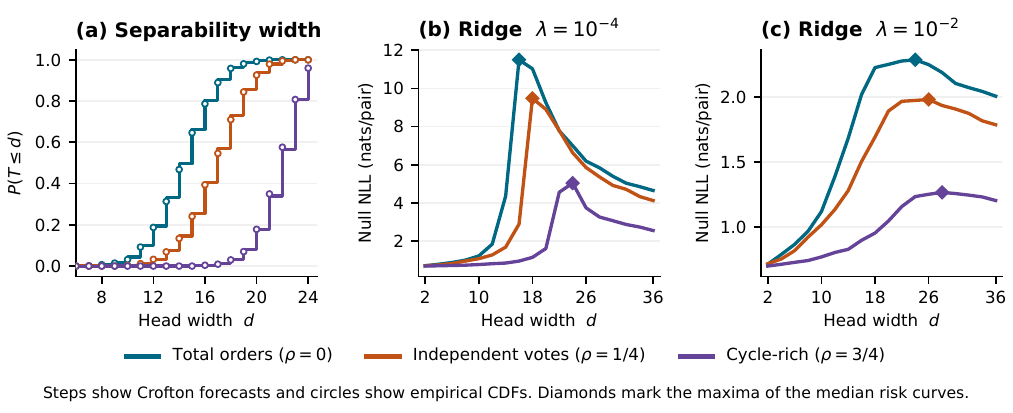}
\caption{Separability widths under three vote distributions on twelve triangles, where $\rho$ is the probability that a triangle is cyclic. (a) Forecast distributions of $T$ (lines) and observed frequencies (dots). (b), (c) Null risk on new pairs at $\lambda=10^{-4}$ and $\lambda=10^{-2}$; diamonds mark the maxima on the grid.}
\label{fig:hardonset}
\end{figure}

\paragraph{Results.}
All three forecast medians were observed exactly (Table~\ref{tab:onsetlaw}), so the forecast also predicted the shift between every pair of conditions, whereas the rank and the constant missed the medians by up to 9 and 5 widths. The Kolmogorov--Smirnov distances between the forecast and the observed distributions were 0.027, 0.024 and 0.012, below 0.056, the 5\% critical value of the simultaneous test. The law also predicts how many designs never lose the estimate: at $\rho=3/4$, 4.0\% of the designs kept a finite estimate at every width, against the forecast $\rho^{12}=3.2\%$. A line fitted to the medians of the three further conditions predicts 14, 17 and 23 for the evaluated ones, within one width of the exact law, which in addition gives the full distribution of $T$ and the probability that the estimate always exists. At $\lambda=10^{-4}$ the risk peaks kept the order of the forecast and lay one grid step above it, a shift that a positive ridge allows (Appendix~\ref{app:ridge} and Figure~\ref{fig:hardonset}).

\paragraph{Other graph families.}
Two further Gaussian families with fair votes have very different ranks: twelve copies of $K_4$, with $q=36$, and a forest of stars, with $q=60$. On both, the exact forecast median of the separability width was 30, and on the grid of step 4 the forecast and observed medians were both 32. Rounding the Monte Carlo medians of 30 and 31 to the grid gave forecast weak-ridge peaks of 28 and 32, and the observed peaks at $\lambda=10^{-4}$ both lay at 32. At $\lambda=10^{-2}$ the peaks moved to 40 and 48, and at $\lambda=1$ neither curve had a peak, in line with Appendix~\ref{app:ridge}.

%% file: app_mtbench.tex
\section{MT-Bench}\label{app:mtbench}

This appendix gives the protocol and further results of \S\ref{sec:mtbench}. MT-Bench tests the theory on real votes in two ways: comparisons accumulate at a fixed width, and the votes on fixed pairs change. The forecasts that need no fitted constant were computed before $T$ and the loss peaks were measured, and the scale factors of the count rules were then fitted on the calibration blocks.

\subsection{Protocol}\label{app:mt-protocol}

\paragraph{Data.}
The human judgments of MT-Bench \citep{zheng2023judging} contain 3,355 expert comparisons of answers by six models to 80 questions with two turns each; 2,575 of them are decisive. The GPT-4 judgments compare every pair of answers; after removing ties and the judgments marked as inconsistent, 1,800 are decisive. An item is an answer to one question and turn, which gives 960 items. We merge 12 items whose features coincide with those of another item in both models, which leaves 948 items, and drop the one decisive human vote that becomes a self-comparison.

\paragraph{Features and heads.}
Each answer is represented by frozen Qwen2.5-0.5B-Instruct and Qwen2.5-1.5B-Instruct features. We keep the last 256 context tokens and the first 128 answer tokens, include the first exchange in the context of the second turn, average the final hidden states over the answer tokens, center the features over the 960 items and divide them by their root mean square. Heads are linear in three independent orthonormal random projections with nested prefixes of up to 160 columns. Newton fits use a relative singular-value cutoff of $10^{-10}$, a gradient tolerance of $8\times10^{-10}$ and at most 100 iterations.

\paragraph{Blocks and designs.}
We match decisive judgments by the original pair, keep parallel edges after merging, and split the 80 questions into 16 blocks of five with a fixed seed, use blocks 0--3 to calibrate the count forecasts and blocks 4--15 to test them. In each block we keep the pairs on which both humans and GPT-4 gave a decisive judgment and orient these pairs in five ways: one human vote drawn at random per pair (five draws), the GPT-4 vote, independent fair coins (five draws), all human votes on these pairs, and fair coins in place of all human votes (three draws). The first three designs share the same multigraph, and so do the last two. In the first three designs the median block has 80 comparisons, 57 active items and rank 47; the last two have a median of 142 comparisons. A second partition merges adjacent blocks into eight blocks of ten questions.

\paragraph{Forecasts and measurements.}
The isotropic forecast is the median of Theorem~\ref{thm:hard} for the observed orientation; the covariance forecast is the median of Corollary~\ref{cor:aniso}, simulated with 127 projections of the features. The count forecasts are the rank without rescaling, and the rank, the number of comparisons, the number of items, $\log m$ and a constant, each multiplied by one factor fitted on the calibration blocks for each feature set, block size and outcome. We measure $T$ exactly by linear programming on each projection, and the test loss on the decisive human votes of the questions outside the block at widths up to $\min(160,\lceil1.5q\rceil+2)$ and ridges $10^{-6}$, $10^{-4}$ and $10^{-2}$, with the peak rule of Appendix~\ref{app:prism}. Standard errors are standard deviations over 5,000 paired resamples of the test blocks, with the fitted scales held fixed. The loss evaluations of different blocks share questions outside the blocks.

\subsection{Forecasts of the separability width}\label{app:mt-forecast}

This subsection asks how accurately each rule forecasts the separability width of a block, and the loss peak at a weak ridge, when no constant is fitted to the forecast of Theorem~\ref{thm:hard}.

\begin{table*}[t]
\caption{Median relative error of forecasts on the 12 test blocks (five-question blocks), with block-bootstrap standard errors for the isotropic forecast. The last row gives the lowest error among the count rules in each column.}
\label{tab:mtforecast}
\centering\small
\begin{tabular}{lcccccc}
\toprule
& \multicolumn{2}{c}{$T$} & \multicolumn{2}{c}{Peak, $\lambda=10^{-4}$} & \multicolumn{2}{c}{Peak, $\lambda=10^{-6}$}\\
Forecast & 0.5B & 1.5B & 0.5B & 1.5B & 0.5B & 1.5B\\
\midrule
Isotropic & $0.067\pm0.008$ & $0.079\pm0.007$ & 0.136 & 0.146 & 0.069 & 0.069\\
Covariance & 0.053 & 0.053 & 0.172 & 0.173 & 0.066 & 0.053\\
Rank, unscaled & 0.533 & 0.552 & 0.303 & 0.216 & 0.462 & 0.451\\
Rank, rescaled & 0.226 & 0.206 & 0.222 & 0.169 & 0.210 & 0.174\\
Pairs, rescaled & 0.182 & 0.222 & 0.212 & 0.233 & 0.204 & 0.185\\
Nodes, rescaled & 0.219 & 0.229 & 0.189 & 0.173 & 0.180 & 0.185\\
Constant & 0.222 & 0.244 & 0.217 & 0.250 & 0.208 & 0.333\\
$\log m$, rescaled & 0.179 & 0.195 & 0.181 & 0.207 & 0.215 & 0.200\\
Lowest count & 0.179 & 0.195 & 0.181 & 0.169 & 0.180 & 0.174\\
\bottomrule
\end{tabular}
\end{table*}

Table~\ref{tab:mtforecast} pools the 15 vote sets of each block, eight of which are coin draws; $T$ is scored on each projection and the peak on the loss curve averaged over the three projections. For $T$, the median error of every count rule exceeded that of the isotropic forecast by more than three standard errors on both feature sets. For the peak at $\lambda=10^{-4}$, the differences in median error to the rescaled node count on both models, to the logarithmic rule on the 0.5B features and to both rank rules on the 1.5B features were within two standard errors; at $\lambda=10^{-6}$ every difference exceeded two standard errors. At $\lambda=10^{-2}$ only 39\% and 51\% of the instances passed the peak rule. The median error of the measured $T$ as a forecast of the peak was 16\% and 19\% at $\lambda=10^{-4}$ and 4\% and 5\% at $\lambda=10^{-6}$. On the ten-question blocks, with median rank about 94, the errors in $T$ were 5.1\% and 6.5\% for the isotropic forecast, 3.8\% and 4.3\% for the covariance forecast, and at least 17\% for every rescaled count.

\begin{table*}[t]
\caption{Median relative error in $T$ by vote set (five-question blocks, 0.5B / 1.5B).}
\label{tab:mtbytype}
\centering\small
\begin{tabular}{lccccc}
\toprule
Vote set & Isotropic & Covariance & Pairs & Nodes & Constant\\
\midrule
One human vote per pair & 0.12 / 0.21 & 0.08 / 0.09 & 0.12 / 0.12 & 0.50 / 0.54 & 0.12 / 0.48\\
GPT-4 & 0.23 / 0.33 & 0.05 / 0.06 & 0.24 / 0.34 & 0.85 / 1.00 & 0.40 / 0.94\\
Fair coins & 0.06 / 0.05 & 0.05 / 0.05 & 0.27 / 0.26 & 0.09 / 0.08 & 0.22 / 0.10\\
All human votes & 0.09 / 0.16 & 0.06 / 0.07 & 0.72 / 0.84 & 0.33 / 0.38 & 0.12 / 0.31\\
Coins for all votes & 0.03 / 0.03 & 0.03 / 0.03 & 0.11 / 0.12 & 0.11 / 0.14 & 0.33 / 0.19\\
\bottomrule
\end{tabular}
\end{table*}

Table~\ref{tab:mtbytype} uses the same fitted scales within each vote set. The isotropic forecast is nearly exact for coins, which are independent of the features. For GPT-4 votes the covariance forecast reduced the error from 23\% and 33\% to 5\% and 6\%. With one human vote per pair, the rescaled pair count had an error of 12\% on both models, against 12\% and 21\% for the isotropic forecast.

\subsection{Shifts on fixed pairs}\label{app:mt-shift}

\begin{table*}[t]
\caption{Paired shifts in $T$ across the 16 five-question blocks: median over blocks of the difference of the within-block medians, with block-bootstrap standard error, median forecasts, and the number of blocks in which the isotropic forecast has the observed sign.}
\label{tab:mtshift}
\centering\small
\begin{tabular}{llcccc}
\toprule
Shift & Features & Observed & Isotropic & Covariance & Sign\\
\midrule
GPT-4 $-$ human & 0.5B & $-4\pm0.7$ & $-2$ & $-3$ & 15/16\\
GPT-4 $-$ human & 1.5B & $-4\pm1.4$ & $-2$ & $-4$ & 13/16\\
Coins $-$ human & 0.5B & $+8\pm2.1$ & $+7.5$ & $+11$ & 16/16\\
Coins $-$ human & 1.5B & $+11.5\pm1.5$ & $+7.5$ & $+11$ & 16/16\\
Coins $-$ GPT-4 & 0.5B & $+14\pm1.6$ & $+10$ & $+15$ & 16/16\\
Coins $-$ GPT-4 & 1.5B & $+16.5\pm0.8$ & $+10$ & $+15.5$ & 16/16\\
Coins for all $-$ all human & 0.5B & $+13\pm1.5$ & $+10.5$ & $+14.5$ & 16/16\\
Coins for all $-$ all human & 1.5B & $+15\pm1.5$ & $+10.5$ & $+14.5$ & 16/16\\
\bottomrule
\end{tabular}
\end{table*}

Table~\ref{tab:mtshift} lists the shifts. Every count of the undirected graph forecasts a shift of zero. On the 1.5B features the observed GPT-4 shift was zero in two blocks, and the isotropic forecast had the observed sign in 13 of the 14 others. For the GPT-4 shift on the 12 five-question test blocks, a constant equal to the median shift on the four calibration blocks gave mean absolute errors of 2.3 and 4.0 widths, and the isotropic and covariance forecasts gave 2.8 and 2.7, and 2.4 and 1.6. On the ten-question blocks the isotropic forecast had the observed sign in all eight blocks for every shift; the GPT-4 shift was $-7.5$ against a forecast of $-5$, and the coin shift $+20$ and $+24$ against $+14.5$.

\subsection{The distribution of the separability width}\label{app:mt-prob}

Theorem~\ref{thm:hard} forecasts the whole distribution of $T$. We tested it on 64 new projections for the six vote sets with human or GPT-4 votes in each of the 12 test blocks. We averaged the Brier score of the forecast $\Pr(T\le d)$ over $d=1,\dots,q$ and over the projections, gave the five human draws of a block a total weight of one half and the GPT-4 votes the other half, and weighted the blocks equally. The covariance forecast scored 0.035 and 0.036, a judge-specific empirical distribution of $T/m$ from the calibration blocks 0.053 and 0.048, and the isotropic forecast 0.076 and 0.086; the covariance forecast had the lowest score in every block on both models. A rule fixed before the measurement chose the largest width with forecast failure probability at most 10\%. With the covariance forecast, its mean failure rates were 7.7\% and 9.1\% at mean widths of 16.5 and 16.1, against 30.0\% and 8.6\% at mean widths of 18.6 and 14.8 with the empirical forecast; some blocks exceeded the target. The covariance forecast simulates the projection process of the measurement, and for a given projection a linear program decides existence directly, so this test concerns the accuracy of the distribution in Corollary~\ref{cor:aniso}, including its tail.

\subsection{Comparisons added at fixed width}\label{app:mt-sweep}

A head of fixed width meets both thresholds as comparisons accumulate. With soft labels the theory places the loss peak where the rank of the accumulated pairs reaches the width, and with hard labels it places the first finite estimate where the forecast separability width first exceeds the width.

\paragraph{Soft labels.}
The pool consists of the 1,327 pairs of the 60 test questions with soft targets $(w+t/2+1)/(k+2)$ for $w$ wins, $t$ ties and $k$ votes; the test loss is measured on the human votes of the 20 calibration questions. Pairs enter in ten random orders and in ten orders that keep the pairs of one question and turn together, and fits use zero ridge. All 120 curves, two feature sets, three widths and two kinds of order, passed the peak rule. The peak lay at the first number of pairs $m_q$ at which the rank reaches the width in 92 of 120 curves, and at a number of pairs where the rank equals the width in 110; a rank can stay at the width for several pairs. In grouped orders the median relative error of $m_q$ was between 0\% and 0.4\% and that of the rule $m=d$ between 54\% and 55\%.

\paragraph{Hard labels.}
The pools are the 1,945 decisive human votes and the 1,356 GPT-4 votes of the 60 test questions, entered in ten random and ten grouped orders at widths 32, 64 and 128; the calibration pools use widths 16, 32 and 64. We record $m^*$, the first number of votes with a finite, possibly nonunique, estimate. We test every prefix until the projected difference matrix has full column rank and bisect afterwards, because after full rank an added vote can only remove recession directions. Before full rank the estimate can exist and then cease to exist again: in one grouped order of the human pool the first component becomes strongly connected after seven votes and the tenth vote adds a new component, which sets $m^*=7$ on all 18 paths of this order (two models, three projections, three widths).

For human votes in grouped order, the median $m^*$ was 166.5, 335.5 and 670.5 on the 0.5B features and 171.5, 331.5 and 672.5 on the 1.5B features. The isotropic rule, the first prefix at which the forecast median of $T$ exceeds $d$, had median relative errors of 5.8\% to 10.0\% in grouped orders and 19\% to 24\% in random orders on human votes, and 19\% to 46\% on GPT-4 votes; it predicted an earlier first finite estimate on 665 of 720 test paths. A vote count calibrated separately for each kind of order gave errors of 4\% to 16\% on human votes and 7\% to 44\% on GPT-4 votes; with one constant for both kinds of order, the errors on human votes were 41\% to 92\% in random orders. A simulation of the covariance forecast does better: for each order, feature set and width, we drew 15 Gaussian projections of the fixed features and took the median of their first finite prefixes. On human votes it missed $m^*$ by 2.0\% to 4.1\% in grouped orders and by 3.5\% to 11.5\% in random orders. The isotropic rule thresholds prefixwise medians, whereas the simulation takes a median of first crossings.

%% file: app_human.tex
\section{Human preference data}\label{app:human}

This appendix describes the PRISM study of \S\ref{sec:human} in full. It asks whether the rank of a user's graph locates the loss peak of a personal head, whether the order cone forecasts the separability width of single choices, and how much a personal head learns once a ridge removes the peaks; Community Alignment repeats the last question with more comparisons per user.

\subsection{Personal heads on PRISM}\label{app:prism}

\paragraph{Graphs of individual users.}
A personal head with $r$ coefficients on a shared basis sees only the comparisons of its user, and the graph of these comparisons has a small rank $q_u$. Table~\ref{tab:users} counts the users whose rank lies within a factor of two of $r$. In PRISM \citep{kirk2024prism}, 95.0\% of the 1,396 participants satisfy $r/2\le q_u\le2r$ at $r=32$.

\begin{table}[htbp]
\centering
\caption{Users whose rank lies within a factor of two of the head width, $r/2\le q_u\le2r$. The median $q_u$ is 29 for PRISM and 166 for MultiPref \citep{miranda2025hybrid}.}
\label{tab:users}
\small
\begin{tabular}{@{}lrr@{}}
\toprule
Head width $r$ & PRISM (1,396 users) & MultiPref (227 users)\\
\midrule
8 & 72 (5.2\%) & 8 (3.5\%)\\
16 & 975 (69.8\%) & 27 (11.9\%)\\
32 & 1,326 (95.0\%) & 42 (18.5\%)\\
64 & 471 (33.7\%) & 65 (28.6\%)\\
\bottomrule
\end{tabular}
\end{table}

\paragraph{Design.}
We split the conversations of each user by time and reserved the last quarter, rounded up, for testing. Of the 128 test users, 111 had training ranks within a factor of two of 32. Thirty-two development users supplied calibration data, and the 128 other users form the evaluation. A test comparison pairs the chosen response of a test turn with one of its other responses, and it involves only responses that do not occur in training. Each user contributed between 3 and 19 test comparisons, with a median of 9. The test loss of a head is its mean cross-entropy on these comparisons, with the user's actual choice as the label. Each user's loss was averaged over two nested projection sequences at the widths $1,\dots,48,56,64,80,96$. The observed peak is the first width that attains the maximum on this grid, provided that it is interior and exceeds the losses at the widths near $0.7$ and $1.4$ times it by at least 0.02 nats/pair. A user's error is $|\hat d-d_{\rm obs}|/d_{\rm obs}$, counted as 100\% when the peak or the forecast is missing. Every forecast is reported as computed and after rescaling by the constant from $\{0.25,0.275,\dots,2\}$ that minimizes its own median error on the development users, with ties broken toward one, and rescaled forecasts are rounded to the nearest grid width. Intervals use 5,000 paired bootstrap draws over users.

\paragraph{Heads and targets.}
Pure heads fit only the user's own comparisons. Residual heads fit personal coefficients around a fixed offset from a 32-dimensional population head trained on development users. Rating targets are $\psi(\Delta/23)$ for every pair of rated responses in a turn, where $\Delta$ is the difference of the two ratings and 23 is the median nonzero absolute difference on development users. They are clipped to $[0.01,0.99]$ and fitted at zero ridge. Choice targets are single votes for the chosen response over each other response of a turn. On the resulting forests the zero-ridge estimate ceases to exist early: a linear program finds a recession direction at the rank for every user, and already at width 16 for all users but one. Choice heads are therefore fitted at $\lambda=10^{-4}$.

\paragraph{Forecasts.}
The rank, pair and node forecasts are the corresponding counts of the user's training graph. The Fisher forecast is the first width at which the score of \S\ref{app:bench-protocol} comes within a relative $10^{-8}$ of its maximum, with reference probabilities normalized within each turn. The tolerances $10^{-6}$ and $10^{-10}$ give identical forecasts for all 640 combinations of user, model size and target. Both the complete rating graph and the choice star connect all responses within each turn, so Proposition~\ref{prop:fisher} applies, the score is constant from the rank on, and the forecast equals $\rank(B\Phi)$ for the user's features. The largest score in floating-point arithmetic falls at a later width on this plateau for most users, and the caption of Table~\ref{tab:prismhard} gives the errors of that location. The separability forecast is the median of the law of Theorem~\ref{thm:hard} for the graph oriented by the user's training choices.

\paragraph{Results.}
Table~\ref{tab:prismhard} reports both heads and both kinds of targets. With rating targets, the rank of the user's graph located the peak exactly for 75 of the 128 users at 0.5B and for 84 at 1.5B, with mean errors of 5.0\% and 3.0\%. The Fisher forecast had the same error as the rank for 127 of the 128 users in every configuration.  With choice targets, the separability forecast has the smallest error as computed, and after rescaling every count-based forecast has a median error between 19\% and 22\%.

\begin{table*}[htbp]
\centering
\caption{PRISM forecasts for pure personal heads and for personal adjustments to a fixed population offset: median relative error (\%) over 128 test users. Each rescaled forecast uses its own constant chosen on 32 development users. \emph{Fisher, first maximum}: first width within a relative $10^{-8}$ of the maximal score. Taking instead the width of the largest computed score gives median errors of 18--38\% on ratings and 35--131\% on choices, because once the score is constant its maximum is set by rounding error (Proposition~\ref{prop:fisher}).}
\label{tab:prismhard}
\small
\begin{tabular}{@{}lrrrrrrrr@{}}
\toprule
& \multicolumn{4}{c}{Ratings (soft labels)} & \multicolumn{4}{c}{Choices (hard labels)} \\
\cmidrule(lr){2-5}\cmidrule(l){6-9}
& \multicolumn{2}{c}{0.5B} & \multicolumn{2}{c}{1.5B} & \multicolumn{2}{c}{0.5B} & \multicolumn{2}{c}{1.5B} \\
& Pure & Residual & Pure & Residual & Pure & Residual & Pure & Residual \\
\midrule
Users with peak & 128 & 128 & 128 & 128 & 128 & 127 & 124 & 127 \\
\midrule
\multicolumn{9}{l}{\emph{As computed}}\\
Graph rank & 0.0 & 0.0 & 0.0 & 0.0 & 69.2 & 66.7 & 66.7 & 66.7 \\
Fisher, first maximum & 0.0 & 0.0 & 0.0 & 0.0 & 69.2 & 66.7 & 66.7 & 66.7 \\
Pairs & 50.0 & 50.0 & 50.0 & 50.0 & 69.2 & 66.7 & 66.7 & 66.7 \\
Nodes & 65.2 & 65.2 & 64.7 & 64.7 & 182.8 & 171.4 & 166.7 & 166.7 \\
Separability width & -- & -- & -- & -- & 25.0 & 26.7 & 27.9 & 27.0 \\
\midrule
\multicolumn{9}{l}{\emph{Rescaled on development users}}\\
Graph rank & 0.0 & 0.0 & 0.0 & 0.0 & 19.4 & 20.7 & 19.4 & 21.8 \\
Fisher, first maximum & 0.0 & 0.0 & 0.0 & 0.0 & 19.4 & 20.7 & 19.4 & 21.8 \\
Pairs & 8.5 & 8.3 & 7.8 & 7.7 & 19.4 & 20.7 & 19.4 & 21.8 \\
Nodes & 8.7 & 5.6 & 4.8 & 4.8 & 19.1 & 20.0 & 21.1 & 22.2 \\
Separability width & -- & -- & -- & -- & 20.0 & 22.2 & 22.2 & 21.8 \\
\bottomrule
\end{tabular}
\end{table*}

\paragraph{The separability width and the peak.}
For choice targets we measured the separability width $T$ of every user and projection sequence by linear programming along the nested projections, 256 measurements per model size, and compared it with the forecasts and with the peak (Table~\ref{tab:prismsep}). Besides the forecast for isotropic features, we evaluated the law of Corollary~\ref{cor:aniso} with the covariance of the user's training features and the observed choices. The forecasts predict the measured width with median errors of 14\% to 16\%. They are as accurate as the rescaled counts and more accurate than a development constant or a logarithmic count rule, and the covariance correction lowers the median error at 1.5B from 16.0\% to 14.8\%. The peak at $\lambda=10^{-4}$ lies to the right of the measured width. At 0.5B, $T$ was smaller than the width of the peak in 202 of the 256 projections, equal to it in 42 and larger in 12. Proposition~\ref{prop:ridge} and the example after it show that a positive ridge can move the maximum of the null risk past $T$, and the shift shrinks with the ridge. At $\lambda=10^{-6}$ all 128 users had a peak at both model sizes. The median error from $T$ to the peak of the user's averaged curve was 9.5\% and 10.0\%, and pairing each projection's $T$ with the peak of its own curve gave a median error of zero, with exact coincidence in 156 of 254 and 152 of 256 curves. At $\lambda=10^{-2}$ the peaks moved further right, by a median of six and eight widths.

\begin{table}[htbp]
\centering
\caption{Single choices on PRISM: median relative error (\%) of forecasts of the measured separability width $T$ and of the peak at $\lambda=10^{-4}$, and of the measured $T$ as a forecast of the peak at three ridges. Counts and the constant are rescaled on development users.}
\label{tab:prismsep}
\small
\begin{tabular}{@{}lrrrr@{}}
\toprule
& \multicolumn{2}{c}{Error vs.\ measured $T$} & \multicolumn{2}{c}{Error vs.\ peak}\\
\cmidrule(lr){2-3}\cmidrule(l){4-5}
Forecast & 0.5B & 1.5B & 0.5B & 1.5B\\
\midrule
Separability, isotropic & 14.3 & 16.0 & 25.0 & 27.9\\
Separability, feature covariance & 14.3 & 14.8 & 25.8 & 29.0\\
Pairs, rescaled & 14.3 & 16.7 & 19.4 & 19.4\\
Nodes, rescaled & 14.3 & 16.7 & 19.1 & 21.1\\
Constant & 25.0 & 27.3 & 25.0 & 31.3\\
$c\log m$ & 23.1 & 20.0 & 21.1 & 22.9\\
\midrule
Measured $T$, $\lambda=10^{-6}$ & -- & -- & 9.5 & 10.0\\
Measured $T$, $\lambda=10^{-4}$ & -- & -- & 25.0 & 27.3\\
Measured $T$, $\lambda=10^{-2}$ & -- & -- & 68.6 & 66.7\\
\bottomrule
\end{tabular}
\end{table}

\paragraph{Peaks under randomized choices and stronger regularization.}
We refitted every test user of the pure 0.5B choice heads under five randomizations of its training votes, each vote flipped with probability $1/2$, and under a strong ridge, $\lambda=10$. With randomized votes, 635 of the 640 user-randomizations still had a peak ($99.2\pm0.3\%$), and with the strong ridge none of the 128 users had one. The peaks persist when the content of the votes is randomized and disappear under regularization, as separation predicts.

\paragraph{Learning with a tuned ridge.}
At width 32 and 0.5B, we compared personal heads with a single ridge chosen on development users, heads whose ridge each user selects by cross-validation over conversations, the population head, and the constant prediction $1/2$. Rating-trained pure heads with the global ridge improved on the constant by $0.0105\pm0.0034$ nats/pair and on accuracy by 3.5 points. Choice-trained heads improved by $0.0065\pm0.0050$. At width 32, the loss differences from the population head were within two standard errors of zero for both personal heads trained from scratch and personal adjustments, with either training target. Per-user cross-validation, which for 117 of the 128 users has four training conversations to split, was worse than the constant in mean loss. At each user's rank, the zero-ridge rating heads had a median test loss of 3.98 nats/pair and a mean of 51.9, against 0.684 and 0.683 for the global ridge. The choice heads at $\lambda=10^{-4}$ had 3.21 and 3.64, against 0.685 and 0.685. The signal in a single user's comparisons is small, and near the threshold the unregularized head converts it into a large loss.

\paragraph{Why personal heads gain little on PRISM.}
We attribute this result to how few comparisons each PRISM user supplies. A test user's training graph has median rank 19, so a personal head of width 32 has at least 13 directions that the user's comparisons leave undetermined. A ridge sets the head to zero along these directions, and the head can then depart from the population head only through about 19 independent score differences, each carrying the small signal of one user. On Community Alignment, where the median training rank is 168, personal adjustments improved on the population head (below), although the two datasets also differ in their source, their users and their splits. The forecasts of the thresholds do not depend on such a gain: the rank located the peaks of the PRISM rating heads with a median error of zero, and on MT-Bench, whose graphs contain directed cycles, the order cone forecast the separability width (\S\ref{sec:mtbench}).

\paragraph{Reward-model features.}
The frozen features of the language model may limit this signal. We repeated the study with the features of two reward models, Skywork-Reward-V2-Qwen3-1.7B and Skywork-Reward-V2-Llama-3.1-8B \citep{liu2025skyworkv2}, taking the final hidden state at the token that the score head reads. Users, splits, widths, projections, targets, ridges and forecasts were unchanged. Table~\ref{tab:prismrm} reports the rating targets at width 32 and the peak forecasts. With reward-model features the population head improves on the constant prediction by 0.057 to 0.060 nats/pair, against 0.022 with the language-model features, and its accuracy of 63\% exceeds the 59\% of the reward models' own scores. For rating targets, personal adjustments did not improve on the population head: the estimated gain was $-0.0012\pm0.0034$ nats/pair on the 8B model and $-0.025\pm0.011$ on the 1.7B model, where the ridge chosen on development users, $\lambda=0.1$, is too small for these adjustments; as the ridge grows, the adjusted head approaches the population head. The location of the peak is unaffected: the rank of the rating graph locates it exactly for 86 and 84 of the 128 users, against 75 with the language-model features. The training data of these reward models are not fully documented and may include PRISM. Such overlap could affect both the relative performance of the heads and the geometry of their features.

\begin{table*}[htbp]
\centering
\caption{PRISM with language-model and reward-model features, 128 test users. Learning rows: rating targets at width 32 with the global ridge, mean test loss (nats/pair) and accuracy against the users' choices. Forecast rows: pure heads, forecasts as computed.}
\label{tab:prismrm}
\small
\begin{tabular}{@{}lrrr@{}}
\toprule
Features & Qwen2.5-0.5B & RM Qwen3-1.7B & RM Llama-3.1-8B\\
\midrule
Population head & 0.671 / 55.4\% & 0.633 / 63.1\% & 0.636 / 63.0\%\\
Personal head & 0.683 / 53.5\% & 0.676 / 55.9\% & 0.664 / 58.8\%\\
Personal adjustment to population & 0.670 / 55.4\% & 0.658 / 59.9\% & 0.638 / 63.1\%\\
Adjustment gain over population & $+0.0009$ & $-0.0249$ & $-0.0012$\\
\quad Standard error & 0.0007 & 0.0109 & 0.0034\\
Reward-model score alone & -- & 0.659 / 59.2\% & 0.663 / 58.8\%\\
\midrule
Ratings: rank exact (of 128) & 75 & 86 & 84\\
Ratings: rank mean error & 5.0\% & 3.5\% & 5.7\%\\
Choices: separability median error & 25.0\% & 25.0\% & 33.3\%\\
\bottomrule
\end{tabular}
\end{table*}

Studies of personalized alignment on PRISM report the same pattern. Personalized reward models do not outperform a global reward model \citep{rezk2026selection}. Fine-tuning on an individual's preferences gives marginal gains over fine-tuning on pooled preferences \citep{kirk2026prismx}. Per-user reward directions add no reliable predictive benefit beyond a shared population direction \citep{eldagla2026rbd}, whose authors note that PRISM has an order of magnitude less data per user than their other dataset and that this may explain the null result.

\paragraph{Community Alignment.}
We repeated the learning comparison on Community Alignment \citep{zhang2026community}, in which 3,603 annotators each choose one of four responses per turn. The data contain no ratings, so only choice heads apply. Among annotators with at least 20 conversations, we chose 32 development users, 256 test users and a disjoint pool of 1,000 users for the population head. The data carry no timestamps, so each user's test quarter of conversations is chosen by a fixed hash. Features, width, projections, targets and the selection of the ridge on development users follow the PRISM study. The median rank of a test user's training graph is 168, against 19 on PRISM, so width 32 is well below the median training rank. The population head improves on the constant prediction by 0.034 nats/pair. Personal adjustments improve on the population head by $0.0036\pm0.0008$ nats/pair and on accuracy by 0.4 points, and pure personal heads fall short of it by $0.007\pm0.002$. One fifth of the test pairs also appear in the training data of the population pool, which favors the population head.

%% file: app_related.tex
\section{Further related work}\label{app:related}

\paragraph{Estimation from comparison graphs.}
For item scores without features, the Laplacian of the comparison graph controls the minimax error of estimation \citep{hajek2014minimax,shah2016topology}, asymptotically through the effective resistance between items \citep{hendrickx2019graph}, and its spectral gap governs spectral ranking \citep{negahban2017rank}. The existence of the estimate on a fixed graph is classical \citep{ford1957solution,hunter2004mm}, and \citet{bong2022existence} give conditions for its existence and consistency as the graph grows. \citet{li2026error} give design-dependent sample sizes for the existence of the Bradley--Terry estimate with parametric utilities. \citet{shao2026kappasharp} observe that a preferential Gaussian process has a likelihood Hessian of rank $n-c$, and Theorem~\ref{thm:soft} locates a generalization threshold at this count. \citet{pukdee2026preference} characterize what Bradley--Terry learning recovers from comparison data. These works fix the parametrization and study the graph. The rank of the graph does not summarize this estimation error: graphs of equal rank can differ in their Laplacian spectra and hence in the variance of the fit at a finite ridge. The rank enters our results as the location of the interpolation singularity. Our results vary the width of a linear head on a fixed graph and locate the widths at which the fit becomes singular.

\paragraph{Designing preference data and personal rewards.}
\citet{han2026whichpairs}, \citet{feng2025pilaf} and \citet{lin2026activedpo} choose which pairs to compare in order to estimate a reward or a policy, and \citet{shen2025active} apply Fisher-based selection to the final linear layer of a reward model. These methods select comparisons, and our results describe the threshold that a given selection induces for a linear head. Proposition~\ref{prop:fisher} connects the two: on graphs whose prompts are connected, the Fisher score of \citet{han2026whichpairs} saturates exactly at the graph rank. GraphDPO \citep{liu2026graphdpo} changes the training objective to exploit preference graphs, and we keep the pairwise loss and vary the incidence structure. Personalized reward models fit user-specific components on a shared representation, through latent user variables \citep{poddar2024vpl} or low-rank reward bases \citep{bose2025lore}. A personal component fitted to few comparisons is the regime in which the thresholds of this paper are reached.

\paragraph{Interpolation.}
The singularity of ridgeless regression at interpolation has a long history \citep{breiman1983many,belkin2020two,holzmuller2021universality,hastie2022surprises,bach2024high}, and \citet{atanasov2025correlated} analyze ridge regression with correlated samples. For $d\ge q$, Theorem~\ref{thm:soft} is an instance of these results once the fit is reduced to the system $Gw=a$, with $q$ effective samples. The features specific to comparisons are the graph optimum, which can vanish through cancellation around cycles, the law for $d<q$, where the restricted fit is nonlinear, and the decomposition of Appendix~\ref{app:teacher} into a part along the teacher and a remainder. \citet{saglietti2022distillation} separate the interpolation peak of soft outputs from the separability peak of nearly binary outputs in an i.i.d.\ model of distillation, and our two thresholds are the comparison-graph counterparts of these two peaks. The least-squares analogue of Theorem~\ref{thm:soft} for $d\ge q$, with row covariance $BB^\top$, is a single-component instance of the dependent model of \citet{huang2026zero}.

\paragraph{Separability.}
In binary classification, the logistic and max-margin regimes are characterized by \citet{deng2022double}, \citet{montanari2019generalization}, \citet{muthukumar2021classification} and \citet{kini2020analytic}. For independent Gaussian rows, the logistic estimate exists below a sharp threshold \citep{candes2020phase}. \citet{tang2020existence} extend this threshold to elliptical designs, \citet{han2022projections} derive approximate kinematic formulae for random projections of cones and phase transitions for cone-constrained estimates, and \citet{chardon2024finite} give non-asymptotic guarantees for the existence and the risk of the estimate. \citet{rotondo2020counting} count the separable labelings of data made of structured groups of points, and \citet{cover1965dichotomies,cover1967orderings} count the dichotomies and the orderings of points that linear functions induce. Conic intrinsic volumes and statistical dimension govern the phase transitions of convex programs with random data \citep{amelunxen2014edge,amelunxen2017cones}. \citet{kuchelmeister2024separability} uses them for the finite-sample probability of separation of Gaussian features whose labels depend on one direction, through a cone formed by that direction and the positive orthant. Theorem~\ref{thm:hard} and Corollary~\ref{cor:teacherlaw} are the counterparts for rows that share items. The order cone takes the place of the orthant, its faces are computed from the ties that the votes force, and Proposition~\ref{prop:fair} evaluates its averaged intrinsic volumes through the Tutte polynomial. Theorem~\ref{thm:motif} extends the threshold of \citet{candes2020phase} to repeated motifs, where the coefficient of the teacher is shared by all copies.

\paragraph{Open questions.}
Do the thresholds persist when the representation is trained together with the head? Gradient descent without a ridge converges in direction to a maximum-margin solution once the votes are separable \citep{soudry2018implicit}; does the separability width describe the long-run behavior of such heads? And can comparisons be chosen, for a fixed budget, so that a personal head stays away from its threshold?